\documentclass[10pt]{article} 
\usepackage[preprint]{tmlr}

\makeatletter\newif\ifanonymous\if@accepted\anonymousfalse\else\anonymoustrue\fi\makeatother

\usepackage{amsmath,amsfonts,bm}

\def\eqref#1{equation~\ref{#1}}

\def\1{\bm{1}}

\DeclareMathAlphabet{\mathsfit}{\encodingdefault}{\sfdefault}{m}{sl}
\SetMathAlphabet{\mathsfit}{bold}{\encodingdefault}{\sfdefault}{bx}{n}

\newcommand{\E}{\mathbb{E}}

\newcommand{\KL}{D_{\mathrm{KL}}}

\usepackage{xspace}
\usepackage[dvipsnames]{xcolor}
\usepackage{graphicx}
\usepackage{amsmath}
\usepackage{amssymb}
\usepackage{booktabs}
\usepackage{multirow}
\usepackage{makecell}
\usepackage[shortlabels,inline]{enumitem}
\usepackage[font=small]{caption}
\usepackage[font=footnotesize]{subcaption}
\usepackage[fixed]{fontawesome5}

\makeatletter
\DeclareRobustCommand\onedot{\futurelet\@let@token\@onedot}
\def\@onedot{\ifx\@let@token.\else.\null\fi\xspace}

\makeatother

\newcommand{\conceptbox}[3]{\fcolorbox{gray}{gray!8}{\parbox[c][#2][c]{\dimexpr#1-2\fboxsep-2\fboxrule}{\centering\small\color{gray!70!black}#3}}}
\newcommand{\conceptfig}[4]{%
  \IfFileExists{#1.pdf}{\includegraphics[width=#2]{#1.pdf}}{%
  \IfFileExists{#1.png}{\includegraphics[width=#2]{#1.png}}{%
  \IfFileExists{#1.jpg}{\includegraphics[width=#2]{#1.jpg}}{\conceptbox{#2}{#3}{#4}}}}}
\usepackage[section,above]{placeins}

\usepackage{amsthm}
\theoremstyle{plain}
\newtheorem{theorem}{Theorem}
\newtheorem{lemma}[theorem]{Lemma}

\newtheorem{corollary}[theorem]{Corollary}
\theoremstyle{definition}
\newtheorem{assumption}{Assumption}
\theoremstyle{remark}
\newtheorem*{remark}{Remark}
\providecommand{\norm}[1]{\lVert #1\rVert}
\providecommand{\ip}[2]{\langle #1,#2\rangle}
\providecommand{\snr}{\mathrm{SNR}}
\providecommand{\ueff}{u_{\mathrm{eff}}}
\newcommand{\reff}{\tilde r}

\usepackage{hyperref}
\usepackage{url}
\usepackage[capitalize]{cleveref}
\crefname{assumption}{Assumption}{Assumptions}

\title{STORK: STeps Or Reduced-precision Kernels?}

\author{\name Arnab Sanyal\thanks{\faEnvelope\texttt{Corresponding Author}\quad\href{https://arnabsanyal.com/preprint/stork.html}{\faGlobe \texttt{project page}}\quad\href{https://github.com/arnabsanyal/stork}{\faGithub \texttt{code}}},\quad Sandeep P. Chinchali \email \{\href{mailto:sanyal@utexas.edu}{sanyal}, \href{mailto:sandeepc@utexas.edu}{sandeepc}\}@utexas.edu \\
      \addr Cockrell School of Engineering\\
      The University of Texas at Austin}

\def\month{MM}  
\def\year{YYYY} 
\def\openreview{\url{https://openreview.net/forum?id=XXXX}} 

\begin{document}

\maketitle
\begin{abstract}
A deployed diffusion model is rarely the model that was trained. Its weights and activations are quantized, its
layers are pruned or its network is distilled, which makes it an \emph{approximate denoiser}, yet its sampling
schedule is still the one tuned for the full-precision (FP) model. We ask two questions about such denoisers.
First, does an approximate denoiser need its own sampling schedule? Second, at a fixed compute budget, should the
budget be spent on more denoising steps at reduced precision or on fewer steps at full precision? For the first
question, we show that the exact strided evidence lower bound (ELBO) of a diffusion sampler is separable across
steps, derive the exact change that a perturbation of the denoiser causes, and prove that, to leading order in the
number of steps, reusing the FP schedule multiplies the schedule-dependent part of the bound by
$1+\mathrm{CV}^2(\sqrt{\reff})$, where CV is the coefficient of variation and $\reff$ the slope-corrected ratio of the
perturbed to the FP error along the noise axis. The same law holds for masked diffusion language models. The effect on the bound is therefore
second order, and in pre-registered experiments on LLaDA-8B, PixArt-$\alpha$ and SDXL,
schedules tuned for the perturbed model, ELBO-optimal schedules, a trajectory-matching dynamic program (DP) and a
joint DP over step positions and per-step precision give no gain that a fixed hand-designed schedule does not
already provide. For the second question, we compare six text-to-image backbones at an equal modelled B200
cost. Spending the budget on more steps with 8-bit activations beats fewer FP16 steps in all 12
backbone--weight-width cases, decisively on both the kernel inception distance (KID) and PickScore, whereas 4-bit
MXFP4 activations lose on both 1024-pixel backbones, PixArt-$\alpha$ and SDXL. The 8-bit advantage holds for three different 8-bit
quantizers, at a smaller budget, under a second solver and under the Fr\'echet inception distance (FID) at
5{,}000 prompts. It narrows as the budget grows, so we state it for the few-step regime. Sampling-free predictors
built from forward-error tables do not anticipate these outcomes, and stock PyTorch kernels do not yet realize the modelled cost advantage in wall-clock time.
\end{abstract}

\section{Introduction}
\label{sec:intro}

Diffusion models~\citep{ho2020ddpm,song2021ddim} generate an image by applying a learned denoiser tens of times,
and the cost of each application has made them a prime target for compression. Weights and activations are
quantized by post-training quantization (PTQ)~\citep{li2023qdiffusion,shang2023ptq4dm,sanyal2026chameleon}, often
to the block-scaled microscaling (MX) formats that recent accelerators support~\citep{rouhani2023microscaling};
arithmetic moves to cheaper number systems such as the logarithmic domain~\citep{sanyal2020lns}; layers are
pruned; or the network is distilled. Every such model is an \emph{approximate denoiser}
$\hat x_0^q=\hat x_0^\theta+\Delta(x_t,t)$, the full-precision (FP) denoiser $\hat x_0^\theta$ plus an error
$\Delta$ that depends on the noisy input $x_t$ and the time $t$. The sampling schedule, which decides at which
noise levels the denoiser is evaluated, is nevertheless tuned for the FP model and reused unchanged.

This practice raises two questions. The first is whether an approximate denoiser needs its own schedule. A
quantized model is known to be damaged unevenly along the noise axis~\citep{li2023qdiffusion,shang2023ptq4dm},
so it is natural to expect that its optimal schedule differs from the FP one. The second is how a fixed compute
budget should be split between the number of steps and the precision of each step. The budget is most literally
fixed on edge devices, where a latency or energy target caps the number of denoiser calls and 8-bit integer
arithmetic is often the fast path. At an equal hardware cost, a
model with 8-bit activations can afford more steps than an FP16 model, and the question is whether the extra
steps outweigh the quantization error. Recent methods choose timesteps and per-step bit-widths
jointly~\citep{sun2024tmpqdm,amin2025diffpro,lewandowski2026tmpdiff,han2026tasq}, but they do not isolate which of
the two choices carries the effect.

\begin{figure}[t]
\centering
\includegraphics[width=\linewidth]{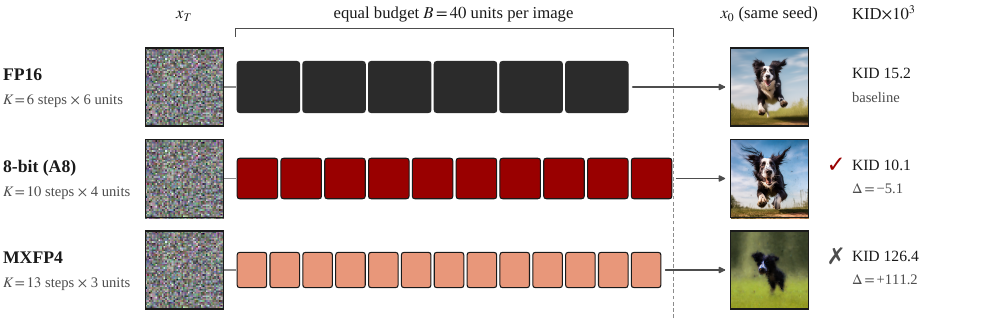}
\caption{\textbf{One budget, three ways to spend it.} At a budget of $B=40$ units, a PixArt-$\alpha$ model with
4-bit weights (W4) can run 6 FP16 steps, 10 steps with 8-bit activations, or 13 steps with MXFP4 activations.
The 8-bit chain wins on every backbone we tested (\cref{fig:map}), and the 4-bit chain loses on both
1024-pixel backbones (PixArt-$\alpha$ and SDXL). Block width is proportional to the per-step cost; the thumbnails share the seed and
the prompt (caption 1012), and KID$\times10^3$ is computed over 500 prompts.}
\label{fig:teaser}
\end{figure}

We answer both questions, the first with theory and pre-registered experiments and the second with an
equal-cost comparison across six text-to-image backbones. Our main finding is that \emph{schedules are second
order and precision is first order}: re-tuning the schedule for a perturbed denoiser changes the
schedule-dependent part of the sampler's bound by a factor whose excess over one is quadratic in the
\emph{variation} of the slope-corrected relative error. This excess is at most
$3\times10^{-2}$ for every LLaDA-8B and SDXL perturbation we measured and about $10^{-1}$ for the 8-bit
and 6-bit PixArt-$\alpha$ models; only PixArt-$\alpha$ with MXFP4 activations, whose images are already far
from the data manifold, exceeds one (\cref{tab:t17}). In contrast, the choice of activation precision at an equal cost
changes the kernel inception distance (KID)~\citep{binkowski2018kid} by up to 119 points ($\times10^{3}$) and
PickScore~\citep{kirstain2023pickscore} by up to 3.3. \Cref{fig:teaser} shows the trade on one backbone. The
title of the paper, \emph{STORK}, abbreviates the question we study: \emph{STeps Or Reduced-precision Kernels?}

\paragraph{Contributions.} Our contributions are as follows.
\begin{itemize}[leftmargin=1.2em,itemsep=2pt]
\item \textbf{Theory of schedules for approximate denoisers} (\cref{sec:theory}). We show that the exact strided
evidence lower bound (ELBO) of a diffusion sampler is separable, so the full table of edge costs needs only one
forward-error measurement per grid point; we derive the exact perturbation term and a schedule-stability
bound; and we use the square-root density law to price the reuse of an FP
schedule at a factor $1+\mathrm{CV}^2(\sqrt{\reff})$ on the schedule-dependent part of the bound.
The same results hold for masked diffusion language models. For the bound, joint allocation of steps and
precision is an exactly solvable shortest-path problem with a continuum solution.
\item \textbf{Pre-registered negative results on schedules} (\cref{sec:sched}). On LLaDA-8B the schedule optimized
for the perturbed model is identical to the FP schedule. On PixArt-$\alpha$, ELBO-optimal schedules lose to a
uniform log-SNR grid; a trajectory-matching DP that shrinks the quantization gap by 2--3$\times$ is matched by the
standard linear-in-$t$ spacing; and a joint step-and-precision DP ties plain FP16 at equal cost.
\item \textbf{An equal-cost map of bits versus steps} (\cref{sec:results}). Across six backbones, two weight widths
and three activation formats, more 8-bit steps beat fewer FP16 steps in all 12 cases, MXFP6 wins on five of the six
backbones, and MXFP4 loses on both 1024-pixel backbones. The 8-bit result survives three quantizers, three
budgets, two solvers, two schedules and two distribution metrics, and a style confound in KID makes PickScore a necessary
co-primary metric.
\item \textbf{Two cautions for practitioners} (\cref{sec:res-pred,sec:res-latency}). Sampling-free predictors built
from forward-error tables, including the ELBO itself, fail to anticipate the equal-cost winner, and with stock
PyTorch kernels the 8-bit path is not yet faster than FP16 in wall-clock time.
\end{itemize}

\section{Related work}
\label{sec:related}

\paragraph{Sampling schedules.} The variational diffusion model (VDM)~\citep{kingma2021vdm} expresses the
diffusion ELBO in terms of the signal-to-noise ratio (SNR), and \citet{kingma2023understanding} show that common
training objectives are weighted ELBOs. \citet{watson2021learning} choose timesteps by a dynamic program (DP) over
a table of ELBO edge costs and observe that ELBO-optimal schedules can give poor samples, which we confirm for
quantized models. Later work optimizes schedules for sample fidelity instead: optimal stepsize sampling
(OSS)~\citep{pei2025oss} runs a DP on teacher trajectories, and Align Your Steps~\citep{sabour2024ays},
GITS~\citep{chen2024gits}, LD3~\citep{tong2025ld3} and Bayesian-optimized samplers~\citep{zhang2026optimize}
search or learn the timesteps; the square-root law of \cref{thm:t17} is that of score-optimal
schedules~\citep{williams2024scoreoptimal}. These methods tune a schedule for one denoiser, and Q-Sched~\citep{frumkin2025qsched}
re-tunes a few-step sampler for a quantized one; we ask when a schedule must be re-tuned for a perturbed denoiser,
and \cref{thm:t17} answers this without sampling.
Caching schedules~\citep{lei2026budgetcache,aliev2026recache,zhao2026bag,wang2026golden} address a related trade, in which a step is skipped rather than made cheaper.

\paragraph{Quantization of diffusion models.} Q-Diffusion~\citep{li2023qdiffusion} and PTQ4DM~\citep{shang2023ptq4dm}
observed that activation statistics drift across timesteps and calibrated per timestep;
Chameleon~\citep{sanyal2026chameleon} selects the number format itself per layer and timestep bucket, and supplies
the quantized weights and the per-timestep 8-bit activations used here. The OCP microscaling (MX)
formats~\citep{rouhani2023microscaling} share one 8-bit scale per block of 32 elements and define MXFP8, MXFP6
and MXFP4. Closest to our second question are methods that couple the step count or the timesteps with the
bit-width: TMPQ-DM~\citep{sun2024tmpqdm} groups timesteps non-uniformly and searches layer-wise bit-widths with an
evolutionary algorithm; DiffPro~\citep{amin2025diffpro} prunes steps by teacher--student drift and searches
layer-wise precision; TMPDiff~\citep{lewandowski2026tmpdiff} sets per-timestep precision on a fixed schedule under
an additive-error assumption; and TASQ~\citep{han2026tasq} sparsifies bits over time. They report the combined
effect of both choices; we hold the cost fixed, separate them, and find that precision carries the effect.

\paragraph{Masked diffusion language models.} Masked diffusion~\citep{sahoo2024mdlm} corrupts tokens by masking
them, and LLaDA~\citep{nie2025llada} scales it to 8B parameters. Schedules for its sampler have been optimized for
tau-leaping~\citep{secchi2026tauleaping}, and its quantization has been made timestep-aware~\citep{avivi2026temporal}.
We extend our schedule theory to this family and test it on LLaDA-8B.

\paragraph{Efficiency beyond the denoiser.} When the workload is memory-bound, as in edge decoding of large
language models, entropy coding of weights pays
directly~\citep{sanyal2026entrollm,sanyal2026lazyweights,sanyal2026entromcu}. The diffusion denoisers studied here
are compute-bound under our cost model (\cref{app:cost}), so their bit-width pays only through the tensor-core
rate. \Cref{app:related} gives an extended discussion of related work.

\section{Preliminaries and problem setup}
\label{sec:prelim}

\paragraph{Diffusion and the approximate denoiser.} We consider Gaussian diffusion, a Markov process with Gaussian
transitions and marginals $x_t=\alpha_tx_0+\sigma_t\epsilon$ with $\epsilon\sim\mathcal N(0,I)$, signal-to-noise ratio
$\snr(t)=\alpha_t^2/\sigma_t^2$ and log-SNR $\lambda_t=\log(\alpha_t/\sigma_t)$. A denoiser $\hat x_0(x_t,t)$
predicts the clean sample, and its $\epsilon$-form is $\hat\epsilon=(x_t-\alpha_t\hat x_0)/\sigma_t$. The model
reverse kernel from $t$ to $s<t$ is the forward posterior $q(x_s\mid x_t,x_0)$ with the prediction substituted
for $x_0$ (\cref{eq:kernel} in \cref{sec:proofs-setting}). An \emph{approximate denoiser} is
$\hat x_0^{q}=\hat x_0^\theta+\Delta(x_t,t)$ for any square-integrable error $\Delta$, so quantization with any
format or calibration, pruning, low-rank compression and distillation are all instances, and none of our results
uses the origin of $\Delta$. We write $x_0^\star=\mathbb E[x_0\mid x_t]$ for the Bayes denoiser.

\paragraph{Schedules and the strided bound.} A schedule is a decreasing sequence of times
$\tau=(t_0>t_1>\dots>t_K)$, and $K$ is its number of steps. The negative ELBO of the resulting sampler is a prior
term, a decoder term and the sum of the edge costs
$\mathcal L(t_i,t_{i+1})=\mathbb E_q\,\mathrm{KL}\big(q(x_{t_{i+1}}\mid x_{t_i},x_0)\,\|\,p(x_{t_{i+1}}\mid x_{t_i})\big)$.
For fixed endpoints $t_0$ and $t_K$, only the edge costs depend on the schedule, and we write $J(\tau)$ for their
sum. We call the error profile of a
denoiser along the noise axis its \emph{forward table}: the mean squared error $M(t)=\mathbb E\lVert
x_0-\hat x_0(x_t,t)\rVert^2$, or its $\epsilon$-form $D(t)=\mathbb E\lVert\epsilon-\hat\epsilon(x_t,t)\rVert^2$,
measured on a grid of noise levels with one network evaluation per level and per sample and no sampling. The
\emph{raw error ratio} of a perturbed denoiser is the ratio $r_o(t)$ of its forward table to the FP one.

\paragraph{Equal-cost comparison.} Each precision option $o$ (FP16, or an activation format such as 8-bit, MXFP6
or MXFP4) has an integer cost $c_o$ per denoiser evaluation, and at a per-image budget $B$ it runs the largest
number of steps that fits, $K_o=\lfloor B/c_o\rfloor$. The costs come from a roofline model of an NVIDIA B200 GPU:
an evaluation takes the larger of its compute time and its memory time, a matrix multiplication runs at the
tensor-core rate of its wider operand (the operand rule $\max(w,a)$ for weight width $w$ and activation width $a$),
and the unit is a quarter of one 8-bit evaluation. All cases are compute-bound, so the cost of an option relative
to 8-bit reduces to $1+\phi$ for FP16, $1$ for 8-bit and MXFP6, and $1-\phi/2$ for MXFP4 with W4 weights, where
$\phi$ is the share of an 8-bit evaluation spent in quantized layers. \Cref{tab:costs} lists the resulting costs
and step counts, and \cref{app:cost} derives every entry.

\begin{table}[t]
\centering\small
\caption{Cost model and step counts at $B=40$. Costs are B200 roofline units per denoiser evaluation (FP16
activations with W4 weights are charged as FP16). DPM-Solver++(2M) uses one evaluation per step, so $K$ is the
same. \cref{app:cost} derives every entry.}
\label{tab:costs}
\resizebox{\linewidth}{!}{%
\begin{tabular}{@{}lccccc@{}}
\toprule
 & FP16 & A8 / MXFP8 / INT8 & MXFP6 & MXFP4 (W4) & MXFP4 (W8) \\
\midrule
PixArt-$\alpha$, SDXL: cost / $K$ & 6 / 6 & 4 / 10 & 4 / 10 & 3 / 13 & 4 / 10 \\
SD1.5, SD2.1-base, DreamShaper-8, RV-5.1: cost / $K$ & 7 / 5 & 4 / 10 & 4 / 10 & 3 / 13 & 4 / 10 \\
\bottomrule
\end{tabular}}
\end{table}

\section{Theory: schedules are second order, precision is first order}
\label{sec:theory}

This section states our results; \cref{sec:proofs} gives the proofs and numerical checks.

\subsection{The strided bound of an approximate denoiser}
Our first result extends the adjacent-step VDM identity~\citep{kingma2021vdm} to arbitrary strides.

\begin{theorem}[Separable strided edge cost]
\label{thm:t1}
For $0<s<t$,
$\mathcal L_\theta(t,s)=\tfrac12\big(\snr(s)-\snr(t)\big)\,M_\theta(t)$ with
$M_\theta(t)=\mathbb E\lVert x_0-\hat x_0^\theta(x_t,t)\rVert^2$. Equivalently,
$\mathcal L_\theta(t,s)=\tfrac12\big(e^{2h}-1\big)D_\theta(t)$ with $h=\lambda_s-\lambda_t>0$ and
$D_\theta(t)=\mathbb E\lVert\epsilon-\hat\epsilon_\theta(x_t,t)\rVert^2$.
\end{theorem}

Every edge leaving $t$ shares the scalar $M_\theta(t)$, so the full table of edge costs used by the DP
of~\citet{watson2021learning} needs only one forward-error measurement per grid point and no sampling.

\begin{theorem}[Exact perturbation term]
\label{thm:t2}
Let $Q(t,s)=\mathcal L_q(t,s)-\mathcal L_\theta(t,s)$, $w_{t,s}=\tfrac12(\snr(s)-\snr(t))>0$,
$E_\Delta(t)=\mathbb E\lVert\Delta\rVert^2$ and $E_m(t)=\mathbb E\lVert\hat x_0^\theta-x_0^\star\rVert^2$, the excess risk
of the reference denoiser. Then $Q(t,s)=w_{t,s}\big[E_\Delta(t)+2\,\mathbb E\langle\hat x_0^\theta-x_0^\star,\Delta\rangle\big]$,
and consequently (i) $Q\ge0$ whenever the reference denoiser is Bayes-optimal ($E_m=0$); (ii)
$|Q-w_{t,s}E_\Delta|\le2w_{t,s}\sqrt{E_\Delta E_m}$; (iii) $Q<0$ is possible: for $\Delta=-\eta(\hat x_0^\theta-x_0^\star)$ with
$\eta\in(0,2)$, $Q=w_{t,s}(\eta^2-2\eta)E_m<0$ whenever $E_m>0$; and (iv) the prior term is unchanged by the
perturbation.
\end{theorem}

\begin{theorem}[Schedule stability]
\label{thm:t3}
Fix a grid of admissible timesteps and let $J_\theta(\tau)=\sum_iw_{t_i,t_{i+1}}M_\theta(t_i)$. Suppose there are
$c>0$ and $\eta\in[0,1)$ with $c(1-\eta)M_\theta(t)\le M_q(t)\le c(1+\eta)M_\theta(t)$ at every grid point, and let
$\tau^\star_\theta,\tau^\star_q$ minimize $J_\theta,J_q$ over schedules with $K$ steps on the grid and common
endpoints. Then $J_q(\tau^\star_\theta)\le\frac{1+\eta}{1-\eta}\,J_q(\tau^\star_q)$. In particular, if the raw
error ratio is constant ($\eta=0$), the reference schedule is optimal for the approximate denoiser.
\end{theorem}

\subsection{The square-root density law and the price of reusing a schedule}
We now work in log-SNR with a weighting $\omega(\lambda)\ge0$ of the edge costs: $\omega\equiv1$ is the ELBO, and
the sigmoid weighting $\omega(\lambda)=\mathrm{sigmoid}(b-2\lambda)$ of \citet{kingma2023understanding}, with $b=2$
throughout, down-weights low noise. Let $u=\omega D$ and let $\ueff=u-\tfrac12u'$ be its slope-corrected profile. A schedule
$\lambda_0<\dots<\lambda_K$ with steps $h_i=\lambda_{i+1}-\lambda_i$ costs
$J(\tau)=\sum_i\tfrac12(e^{2h_i}-1)u(\lambda_i)$ by \cref{thm:t1}.

\begin{assumption}[Regular schedules]
\label{ass:density}
$u\in C^2[\lambda_0,\lambda_K]$, $\ueff:=u-\tfrac12u'>0$ on $[\lambda_0,\lambda_K]$, and the schedule is generated
by a density: $\lambda_i=\Lambda(i/K)$ for a $C^2$ bijection $\Lambda:[0,1]\to[\lambda_0,\lambda_K]$ with $\Lambda'>0$. Its
step density is $n(\lambda)=K/\Lambda'(\Lambda^{-1}(\lambda))$, so $\int n\,d\lambda=K$ and $h_i=1/n(\lambda_i)+O(K^{-2})$.
\end{assumption}

Each cell costs $\tfrac12(e^{2h_i}-1)u(\lambda_i)=\int_{\lambda_i}^{\lambda_{i+1}}u\,d\lambda+h_i^2\ueff(\lambda_i)+O(h_i^3)$:
the factor $e^{2h_i}$ adds $h_i^2u$, and evaluating $u$ at the noisy end of the cell misses $\tfrac12h_i^2u'$. Summing
the cells under \cref{ass:density} (\cref{lem:expansion}) gives $J(\tau)=\int u\,d\lambda+\int\ueff/n\,d\lambda+O(K^{-2})$;
only the second term depends on the schedule.

\begin{theorem}[Square-root density law, cf.~\citealp{williams2024scoreoptimal}; reuse regret]
\label{thm:t17}
Under \cref{ass:density}, the schedule-sensitive term $S(n)=\int\ueff/n\,d\lambda$ satisfies, over densities with
$\int n=K$, $S(n)\ge S^\star=\frac1K\big(\int\sqrt{\ueff}\,d\lambda\big)^2$, with equality iff
$n=n^\star:=K\sqrt{\ueff}/\!\int\!\sqrt{\ueff}$. Let an approximate denoiser have
$u_{{\rm eff},q}=\reff\,u_{{\rm eff},\theta}$ for a positive function $\reff(\lambda)$, its \emph{effective}
(slope-corrected) error ratio, and let $\mu$ be the probability measure with density
$\propto\sqrt{u_{{\rm eff},\theta}}$. Using the reference-optimal density for the approximate denoiser costs
\begin{equation}
\frac{S_q(n^\star_\theta)}{S_q(n^\star_q)}=\frac{\mathbb E_\mu[\reff]}{\big(\mathbb E_\mu\sqrt{\reff}\big)^2}
=1+\frac{\mathrm{Var}_\mu(\sqrt{\reff})}{(\mathbb E_\mu\sqrt{\reff})^2}=1+\mathrm{CV}^2_\mu(\sqrt{\reff}),
\label{eq:t17}
\end{equation}
which equals 1 iff $\reff$ is constant $\mu$-almost everywhere. The optimal densities satisfy
$n^\star_q/n^\star_\theta\propto\sqrt{\reff}$.
\end{theorem}

\begin{corollary}[Size of the own-schedule effect]
\label[corollary]{cor:second-order}
If $\reff=\bar r(1+\varepsilon g)$ with $g$ bounded, $\mathbb E_\mu g=0$ and $\mathbb E_\mu g^2=1$, the reuse regret is
$1+\tfrac14\varepsilon^2+O(\varepsilon^3)$: second order in the \emph{variation} of $\reff$, and
independent of its \emph{level} $\bar r$.
\end{corollary}

The optimal schedule moves steps toward the noise levels where $\reff$ is large. With a common weighting,
$u_q=r\,u_\theta$ for the raw ratio $r=D_q/D_\theta$, and $\reff=r-r'u_\theta/(2u_{{\rm eff},\theta})$: the two agree
when $r$ is constant, but $\reff$ can be far larger where $u_{{\rm eff},\theta}\ll u_\theta$, and a varying $r$
alone need not move the optimal schedule: with ELBO weights, adding a constant to $M_\theta$ shifts the bound of
every schedule equally (\cref{sec:proofs-t17}). \Cref{thm:t17} is leading order in $1/K$: on the
measured PixArt-$\alpha$ 8-bit table with ELBO weights it gives a regret of $1.031$, while the exact DP gives $1.52/1.26/1.18/1.03$ at
$K=10/20/40/60$, because at few steps the error spike at the noisiest grid points sits inside one cell; on the
whole bound $J=\int u+S$ these regrets shrink to $1.21/1.06/1.02/1.002$. We therefore use \cref{thm:t17} for
direction and ranking and the exact DP for allocation. The same structure holds for masked diffusion, where a
sequence is corrupted by masking each token independently with probability $\beta_t$, the posterior reveals a
masked token with probability $\rho(t,s)=(\beta_t-\beta_s)/\beta_t$, and the denoiser never predicts
the mask token.

\begin{theorem}[Masked diffusion]
\label{thm:t18}
(i) For $0\le s<t$, $\mathcal L_\theta(t,s)=\rho(t,s)\,C_\theta(t)$, where
$C_\theta(t)=\mathbb E\sum_{i:\,x_{t,i}=\mathtt m}-\log p_\theta(x_{0,i}\mid x_t)_i$ is the summed
cross-entropy over masked tokens, and the prior edge is zero. (ii) For an approximate denoiser $p_q$,
$Q(t,s)=\rho(t,s)[C_q(t)-C_\theta(t)]$ with
$C_q-C_\theta=\mathbb E\sum_{i:\,x_{t,i}=\mathtt m}\big[\mathrm{KL}(p^\star_i\|p_{q,i})-\mathrm{KL}(p^\star_i\|p_{\theta,i})\big]$, where
$p^\star_i$ is the true posterior of masked token $i$, and \cref{thm:t3} holds with $M$ replaced by $C$. (iii) Let
$f(\beta)=C(\beta)/\beta$, extended continuously to $\beta=0$, be $C^2$. For $\beta_0>\dots>\beta_K$ with
$\Delta_i=\beta_i-\beta_{i+1}$, $J(\tau)=\int_{\beta_K}^{\beta_0}f\,d\beta+\tfrac12\sum_i\Delta_i^2f'(\beta_i)
+O(\sum_i\Delta_i^3)$. If $f'>0$ and \cref{ass:density} holds in $\beta$, the optimal density is $n^\star\propto\sqrt{f'}$ and the reuse regret is \cref{eq:t17} with $\ueff$ replaced by $f'$, so
$\reff=f'_q/f'_\theta$.
\end{theorem}

For masked diffusion the schedule depends on the \emph{slope} of the per-token loss in the mask rate, so a
perturbation that raises the loss by the same factor at every $\beta$ leaves the optimal schedule unchanged.

\subsection{Joint allocation of steps and precision}
Let $\mathcal O$ be a finite set of evaluation options (FP16, 8-bit, MXFP6, \dots), option $o$ having positive integer
cost $c_o$ and forward error $M_o(t)$. A \emph{plan} is a schedule on a grid $\mathcal G$ of $N$ points together with
an option for each step; its cost is $\sum_ic_{o_i}$ and its bound is $J=\sum_iw_{t_i,t_{i+1}}M_{o_i}(t_i)$.

\begin{theorem}[Joint allocation, exact form]
\label{thm:t19}
Let $V(g,b)$ be the minimum of $\sum_iw_{t_i,t_{i+1}}M_{o_i}(t_i)$ over partial plans that start at the noisiest
grid point $g_0$, end at grid point $g$ and spend exactly $b$ units. Then $V(g_0,0)=0$, $V(g_0,b)=\infty$ for
$b>0$, and $V(g,b)=\min_{g'\succ g,\ o\in\mathcal O,\ c_o\le b}\{V(g',b-c_o)+w_{g',g}\,M_o(g')\}$ with
$\min\emptyset=\infty$, where $g'\succ g$ means $g'$ is noisier than $g$. The optimal plan within budget $B$ has
value $\min_{b\le B}V(g_{\rm end},b)$, and the recursion costs $O(N^2|\mathcal O|\,B)$ operations after
$N|\mathcal O|$ forward-error measurements, with no sampling. The schedule-only DP of \citet{watson2021learning}
is the case $|\mathcal O|=1$.
\end{theorem}

In the continuum limit, a cell $[\lambda,\lambda+h]$ evaluated with option $o$ contributes
$\int_\lambda^{\lambda+h}u_o+h^2u_{{\rm eff},o}(\lambda)+O(h^3)$ (\cref{lem:expansion}), so a step density $n$ and
a cellwise constant option field $o(\lambda)$ have cost
$\mathcal J[n,o]=\int[u_o+u_{{\rm eff},o}/n]\,d\lambda$ and budget $\mathcal B[n,o]=\int c_o\,n\,d\lambda$.
Unlike in \cref{thm:t17}, the first term now depends on the option field.

\begin{theorem}[Joint allocation, continuum form]
\label{thm:t19c}
Assume $u_{{\rm eff},o}>0$ for every $o$. For $\nu>0$ define
\begin{equation}
n_\nu(\lambda)=\sqrt{\frac{u_{{\rm eff},o_\nu(\lambda)}(\lambda)}{\nu\,c_{o_\nu(\lambda)}}},\qquad
o_\nu(\lambda)\in\arg\min_{o\in\mathcal O}\Big[u_o(\lambda)+2\sqrt{\nu\,c_o\,u_{{\rm eff},o}(\lambda)}\Big].
\label{eq:t19}
\end{equation}
If $\nu>0$ is such that $\mathcal B[n_\nu,o_\nu]=B$, then $(n_\nu,o_\nu)$ minimizes $\mathcal J$ over all densities
$n>0$ and option fields $o$ with $\mathcal B[n,o]\le B$.
\end{theorem}

\begin{corollary}[Where the expensive option goes]
\label[corollary]{cor:t19}
(i) With a loose budget ($\nu\to0$), $o_\nu(\lambda)\to\arg\min_ou_o(\lambda)$, the most accurate option. (ii) With
a tight budget ($\nu\to\infty$), $o_\nu(\lambda)\to\arg\min_oc_o\,u_{{\rm eff},o}(\lambda)$, the smallest
cost--distortion product; writing $u_{{\rm eff},o}=\reff_o\,u_{{\rm eff},{\rm fp}}$, FP16 is chosen at a $\lambda$
without ties iff $c_o\,\reff_o(\lambda)>c_{\rm fp}$ for every other option $o$. (iii) For FP16 with profile $u$ and
a cheaper option with $u_o=r_ou$, both slowly varying ($u_{{\rm eff},o}\approx u_o$), the cheap option wins at
$\lambda$ iff $(r_o-1)\sqrt{u(\lambda)}<2\sqrt\nu\,\big(\sqrt{c_{\rm fp}}-\sqrt{c_or_o}\big)$, so FP16 goes where $r_o$
and $u$ are both large, and never where $r_o<1$.
\end{corollary}

Limit (ii) is one of the continuum surrogate, whose step density $n_\nu$ vanishes as $\nu\to\infty$, outside the
regime of \cref{lem:expansion}; it indicates a trend for few-step samplers, not a guarantee.

\paragraph{Why precision is first order and the schedule second order.} Re-tuning the schedule for a fixed option
gains a factor $1+\mathrm{CV}^2_\mu(\sqrt{\reff})$ on the $O(1/K)$ term (\cref{cor:second-order}), which vanishes when
$\reff$ is constant. Changing the option changes the $O(1)$ term $\int u_o$ and, at a fixed budget, the attainable
step density through $c_o$ (\cref{thm:t19c}): effects first order in the \emph{level} of $r_o$ relative to the cost
ratio, present even when $r_o$ is constant. The bound is not sample quality, so the experiments test it on sample
quality directly: \cref{tab:t17} for the schedule and \cref{fig:teaser,fig:map} for precision.

\paragraph{Predictions for the experiments.} Own-schedule gains are governed by $\mathrm{CV}^2(\sqrt{\reff})$,
which is close to $\mathrm{CV}^2(\sqrt r)$, and small, when the raw ratio $r$ varies slowly, except where
$u_{{\rm eff},\theta}\ll u_\theta$. On PixArt-$\alpha$ with 8-bit activations and ELBO weights, $r$ is 11 at the noisiest grid point and about 1 for
$\lambda>0$, but $\reff$ is 131 there because $u_{{\rm eff},\theta}$ nearly cancels, so the predicted shift is
toward high noise, about $11\times$ the FP density there.
ELBO-optimal schedules place few steps at high noise for $\epsilon$-prediction, because $D\to0$ there, which is the
failure mode that \citet{watson2021learning} report for sample quality; a sigmoid weighting partly restores those
steps. Finally, \cref{thm:t17} does not use where the second denoiser comes from: for any two denoisers, $\reff$
measured from their forward tables gives a sampling-free test of whether a model change (compression, fine-tuning,
a guidance scale or a resolution) warrants re-tuning the schedule, which we evaluate in \cref{sec:sched}.

\section{Experimental setup}
\label{sec:setup}

\paragraph{Models and quantizers.} We use six text-to-image backbones: two at 1024 pixels, the diffusion transformer
PixArt-$\alpha$ XL-2 1024~\citep{chen2023pixart} and SDXL base~\citep{podell2023sdxl}, a UNet with transformer blocks;
and four 512-pixel latent-diffusion UNets~\citep{rombach2022ldm}, SD1.5, SD2.1-base, DreamShaper-8 and
Realistic-Vision-5.1 (RV-5.1), which we call the UNets. Weights are
post-training quantized by Chameleon~\citep{sanyal2026chameleon} to 4 bits (W4) or 8 bits (W8), calibrated on 128
prompts. The activation options are FP16; Chameleon's per-timestep 8-bit activations (A8); MXFP8, MXFP6 and
MXFP4, emulated in PyTorch~\citep{rouhani2023microscaling}; and a naive static per-tensor INT8. For language we use
LLaDA-8B-Base~\citep{nie2025llada} with 4-bit group-wise weights (W4g128), 4-bit and 6-bit MX activations (A4-MX,
A6-MX) and 50\% magnitude pruning.

\paragraph{Sampling and prompts.} Images are sampled with deterministic DDIM~\citep{song2021ddim} and, as a second
solver, DPM-Solver++(2M)~\citep{lu2022dpmsolverpp}, with each backbone's classifier-free guidance (CFG). Unless
stated otherwise, the equal-cost arms use linear-in-$t$ timesteps, $t_k=999(1-k/K)$, the DDIM default. Prompts are
COCO captions~\citep{lin2014coco}. Every experiment draws its evaluation prompts from a pool that no earlier choice
has used: indices 0--499 for the pilots, 500--999 for the confirmation run, 1000--1499 for the equal-cost map and
the joint DP, 1000--5999 for the 5{,}000-prompt check, and 6000--6499 for the SDXL own-schedule test. Schedules are chosen on disjoint search and validation
pools of 8--12 prompts. Seeds are tied to prompts, so all arms of a comparison are paired.

\paragraph{Metrics and statistics.} The primary image metric is the kernel inception distance (KID, reported
$\times10^3$)~\citep{binkowski2018kid} against the Inception features~\citep{parmar2022cleanfid} of COCO val2014,
because the Fr\'echet inception distance (FID)~\citep{heusel2017fid} is biased at $n=500$. PickScore is co-primary
for the equal-cost map, for the reason given in \cref{sec:res-confound}. We also report the CLIP
score~\citep{radford2021clip,hessel2021clipscore} and the same-seed learned perceptual image patch similarity
(LPIPS)~\citep{zhang2018lpips} to the FP image. Confidence intervals (CIs) are 95\% intervals from a paired
bootstrap over prompts with 500 resamples, in which all arms of a cell are resampled jointly. A contrast is
\emph{decisive} when its CI excludes 0.

\paragraph{Pre-registration.} Every hypothesis in this paper was written down, with its decision rule, before
the images that test it were generated, and each later experiment uses fresh prompts (the quadratic-spacing re-runs
of \cref{sec:exp-quad} reuse their originals' prompts). A hypothesis about signs
holds iff every decisive case has the predicted sign and none has the opposite sign. The equal-cost hypotheses
are: A8 wins (H1), MXFP4 loses (H2) and MXFP6 wins on the UNets (H3), all frozen before the four UNets were
generated; MXFP8 beats FP16 (H4); static INT8 does \emph{not} beat FP16 on PixArt-$\alpha$ (H5); the $B=40$ signs
hold at $B=28$ (H6); they hold under DPM-Solver++ (H7); and FID at 5{,}000 prompts picks the same winner as KID
(H8). \Cref{app:design,sec:exp-b,sec:exp-a1,sec:exp-o1,sec:exp-conf,sec:exp-joint,sec:exp-predA,sec:exp-quad} give the full protocols, and \cref{stat:repro} the scripts and result files.

\section{Do approximate denoisers need their own schedules?}
\label{sec:sched}

We tested the own-schedule hypothesis four times, each time with a pre-registered decision rule and fresh prompts,
and then tested a joint step-and-precision DP. \Cref{tab:sched-summary} lists each test with its pre-registered
claim, the deciding contrasts and the verdict; \cref{sec:exp-b,sec:exp-a1,sec:exp-o1,sec:exp-conf,sec:exp-joint}
give the full protocols and tables. In a ``2$\times$2'' cell, the effect of re-tuning is the difference between a
quantized option $O$ on its own schedule and $O$ on the FP-chosen schedule; the interaction subtracts the change
that the same swap of schedules makes for FP16.

\begin{table}[t]
\centering\small
\caption{\textbf{Every tuned-schedule test, with its pre-registered claim and outcome.} Contrasts are KID$\times10^3$ (FID
where marked; bits per token for LLaDA) with 95\% paired-bootstrap CIs on held-out data ($n=500$ prompts never used for any choice; 64 C4 blocks for LLaDA).
P1 $=$ gap$_{\rm dp}-$gap$_{\rm uni}$ and P2 $=$ dp$_q-$lin$_q$, where gap is the quantization gap on a schedule.}
\label{tab:sched-summary}
\resizebox{\linewidth}{!}{%
\begin{tabular}{@{}p{3.0cm}p{4.3cm}p{7.6cm}l@{}}
\toprule
Test & Pre-registered claim & Deciding result & Verdict \\
\midrule
LLaDA-8B, own DP schedule (\cref{tab:route-b}) & Own schedule beats the FP-optimal one for the perturbed model &
DP paths identical to FP for W4g128, A4-MX, A6-MX at every $K$; 50\% pruning: regret $\le0.005$ bits/token, CIs
contain 0 & Not supported \\
PixArt-$\alpha$ W8, ELBO-DP (\cref{tab:a1}) & Own ELBO schedule is the right schedule for the quantized model &
Rescues A8/MXFP6 from the FP-ELBO schedule (FID interaction $-189$/$-205$ at $K=10$) but loses to uniform log-SNR
(FID $+135$/$+50$ at $K=10$, $+4$/$+21$ at $K=20$; all CIs exclude 0) & Not supported \\
PixArt-$\alpha$ W8, trajectory DP (\cref{sec:exp-o1}) & Own DP beats the FP-chosen DP, $K=10$ &
A8 $-1.41$ [$-2.01,-0.69$] but the same schedule helps FP more ($-3.84$); MXFP6 $+0.74$ [$+0.15,+1.36$]; MXFP4 $-3.49$
[$-9.60,+2.09$]. Post hoc: DP shrinks the MXFP6 gap vs uniform by $-15.7$ [$-17.9,-13.8$] & Not supported \\
Confirmation, fresh prompts (\cref{tab:conf}) & PixArt-$\alpha$ $K=10$: P1 $<0$ and P2 $<0$ &
P1: MXFP6 $-12.5$ [$-14.6,-10.6$], MXFP4 $-17.4$ [$-24.5,-9.9$]. P2: MXFP6 $-0.5$ [$-1.4,+0.4$], MXFP4 $+10.6$
[$+3.5,+16.8$]. SDXL P1: $-0.2$ and $+0.6$, CIs contain 0 & Not confirmed \\
Joint DP, W4, $B=40$ (\cref{tab:joint}) & Joint beats every generated baseline (PixArt-$\alpha$; SDXL for generality) &
PixArt-$\alpha$: 14.41 vs 16.61--24.42, all CIs exclude 0. SDXL: $+1.43$ [$+0.55,+2.20$] vs MXFP6. Post hoc vs FP16
on linear-$t$: $-0.79$ [$-1.55,+0.02$] & Not supported \\
\bottomrule
\end{tabular}}
\end{table}

\paragraph{Masked diffusion language model.} On LLaDA-8B-Base, the forward tables of per-token cross-entropy on C4
blocks~\citep{raffel2020c4} at 32 mask rates show that the perturbations raise the loss almost uniformly in
$\beta$. The DP of \cref{thm:t18} therefore returns the FP path for every perturbation, as \cref{thm:t18}(iii) predicts
from $\mathrm{CV}^2(\sqrt{\reff})$ of $4\times10^{-5}$, $3\times10^{-4}$ and $7\times10^{-3}$. The DP still beats the
linear schedule by $0.30/0.18/0.06$ bits per token at $K=4/8/16$, but this gain is not specific to the perturbation.

\paragraph{ELBO-optimal schedules.} With a sigmoid-weighted ELBO DP on PixArt-$\alpha$, the quantized model's own
schedule rescues it from the FP-ELBO schedule, on which A8 produces pure noise at $K=10$, but every ELBO schedule
loses to the uniform log-SNR grid. As \citet{watson2021learning} observed,
ELBO-optimal schedules are bad for sample quality.

\paragraph{Trajectory-matching DP.} We therefore optimized a sample-fidelity cost with a DP in the style of
OSS~\citep{pei2025oss}, which keeps, at every grid node, the student state reached in exactly $k$ DDIM jumps that is
closest to a dense FP teacher. The own schedule did not beat the FP-chosen one, but the quantization gap depended
strongly on the schedule \emph{family}: the DP schedule shrank it by 2--3$\times$ relative to the uniform grid. The
confirmation run replicated this shrinkage on PixArt-$\alpha$ but found that the standard linear-in-$t$ spacing
matches or beats the DP schedule, and SDXL shows no schedule dependence at all. The robust finding is therefore
narrower: on PixArt-$\alpha$ the uniform log-SNR grid inflates the quantization gap at few steps, and linear-$t$
does not.

\paragraph{Joint step-and-precision DP.} \Cref{thm:t19} suggests that precision, unlike the schedule, can matter at
first order, so we extended the trajectory DP to states (node, budget spent) in which each edge also chooses FP16,
MXFP6 or MXFP4 at its B200 cost (\cref{fig:concept-dp}). The primary PixArt-$\alpha$ cell was confirmed and the SDXL
generality cell failed. The chosen plans follow \cref{cor:t19}, with FP16 at high noise, the cheaper option at low
noise and MXFP4 never chosen. A post-hoc check that also generated the baselines left out by the pre-registered
selection showed that plain FP16 on linear-$t$ ties the joint DP at equal cost, so the joint DP is not a contribution. What it found
is a bits-or-steps statement: on PixArt-$\alpha$ W4, fewer FP16 steps beat more MXFP6 or MXFP4 steps at equal cost.
\Cref{sec:results} maps this trade.

\begin{table}[t]
\centering\small
\caption{\textbf{Theory versus observation.} Predicted reuse regret from the forward tables (no sampling): the
closed form $\mathrm{CV}^2(\sqrt{\reff_o})$ of \cref{thm:t17} (asymptotic; regret $=1+\mathrm{CV}^2$; LLaDA: slope ratio of \cref{thm:t18}(iii)) and the exact $K{=}10$ DP regret (ratio of the schedule-dependent excess $J-\int u$ on the FP-chosen and own DP
schedules) on the 100-point grid (the step-averaged sigmoid weighting of the ELBO-DP test, for which $\ueff=\omega(D-\tfrac12D')$,
\cref{sec:proofs-t17}). Observed: the gain from re-tuning
the schedule for the perturbed model (own minus FP-chosen; negative means that re-tuning helps). The FP and own DP
paths are identical for LLaDA W4g128 and A4-MX and for SDXL MXFP6 at $K=10$.}
\label{tab:t17}
\resizebox{\linewidth}{!}{%
\begin{tabular}{@{}llccc@{}}
\toprule
Model & Perturbation & $\mathrm{CV}^2(\sqrt{\reff_o})$ (\cref{thm:t17}) & DP regret, $K{=}10$ & Observed own-vs-FP schedule gain \\
\midrule
LLaDA-8B & W4g128 / A4-MX / prune 50\% & $4{\times}10^{-5}$ / $3{\times}10^{-4}$ / $7{\times}10^{-3}$ & 1 / 1 / -- & 0 / 0 / $\le0.005$ bits/token \\
PixArt-$\alpha$ W8, ELBO-DP & A8 / MXFP6 & $9{\times}10^{-2}$ / $1{\times}10^{-1}$ & 1.72 / 1.78 & KID $-416$ / $-351$ ($K=10$); $-259$ / $-24$ ($K=20$) \\
PixArt-$\alpha$ W8, pilot & A8 / MXFP6 / MXFP4 & $9{\times}10^{-2}$ / $1{\times}10^{-1}$ / $2.54$ & 1.72 / 1.78 / 14.79 & KID $-1.4$ / $+0.7$ / $-3.5$ (n.s.) ($K=10$) \\
SDXL W8, ELBO-DP & A8 / MXFP6 / MXFP4 & $2{\times}10^{-3}$ / $1{\times}10^{-4}$ / $3{\times}10^{-2}$ & 1.01 / 1.00 / 1.09 & KID $-66$ / 0 / $-258$ ($K=10$) \\
\bottomrule
\end{tabular}}
\end{table}

\paragraph{Theory versus observation.} \Cref{tab:t17} checks the size prediction of \cref{thm:t17} case by case.
On PixArt-$\alpha$ it predicts that re-tuning
matters ($\mathrm{CV}^2\approx0.1$, exact regret 1.7--1.8 at $K=10$), and the ELBO-DP test confirms it: on the
FP-chosen ELBO schedule the 8-bit model gives noise, and its own schedule recovers it. On LLaDA it predicts no
effect, and none is seen. On SDXL it also predicts almost none, yet a pre-registered ELBO-DP test finds gains of 22--258 KID for A8
and MXFP4 (\cref{tab:sdxl-own}): the own and FP-chosen schedules differ in the first step, where the quantization
error concentrates but the weighted bound puts almost no mass (\cref{sec:res-pred}). Post hoc, neither beats
linear-$t$. The prediction does not carry over to the
trajectory-matching pilot either: it predicts a large regret for
MXFP4 ($15\times$), but the pilot's own schedule does not help decisively. MXFP4 images are far from the
data manifold (LPIPS above 0.4 to the FP image on 99\% of prompts), which the ELBO does not measure.

\section{Bits or steps: the equal-cost map}
\label{sec:results}

We now hold the per-image cost fixed and ask whether a quantized activation option $o$ at more steps beats FP16
at fewer steps. At $B=40$, FP16 runs 6 steps (5 on the UNets) against 10 for 8-bit and MXFP6 and 13 for MXFP4 with W4
weights (\cref{tab:costs}). All arms use linear-$t$, and
each outcome is the paired difference $\Delta\mathrm{KID}=\mathrm{KID}(o)-\mathrm{KID}(\mathrm{FP16})$ (lower is
better) and $\Delta\mathrm{Pick}=\mathrm{PickScore}(o)-\mathrm{PickScore}(\mathrm{FP16})$ (higher is better) on
the same 500 prompts (indices 1000--1499, never used for any choice); $^\ast$ marks a decisive contrast.

\subsection{Precision decides the equal-cost winner}
\label{sec:res-map}

\begin{figure}[t]
\centering
\includegraphics[width=\linewidth]{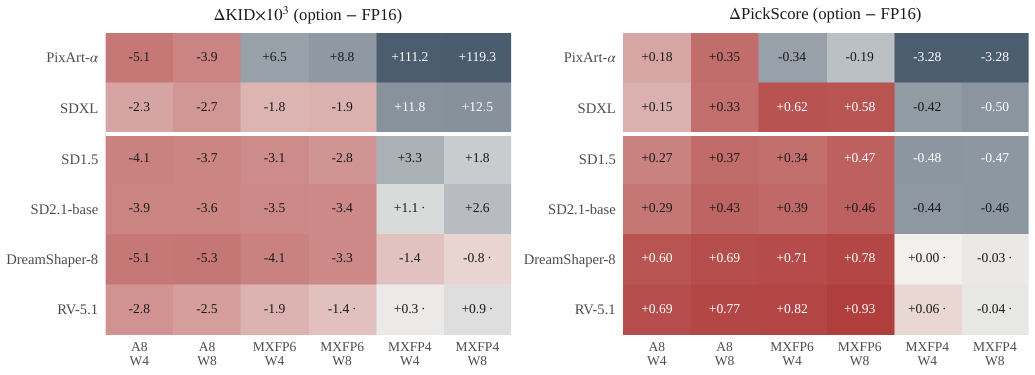}
\caption{\textbf{Bits or steps on six backbones~\citep{chen2023pixart,podell2023sdxl,rombach2022ldm} at $B=40$.} Each
cell is option minus FP16 at equal cost. Colour encodes the winner (crimson: the quantized option at more steps;
slate: FP16 at fewer steps; symmetric-log scale), and a dot after a number marks a CI that contains 0. 8-bit
activations (A8) win in all 12 cases on both metrics. MXFP6 wins on SDXL and the four UNets and loses on
PixArt-$\alpha$. KID and PickScore never disagree in sign where both are decisive.}
\label{fig:map}
\end{figure}

\begin{table}[t]
\centering\small
\caption{Equal-cost map at $B=40$ (the numbers behind \cref{fig:map}). The FP16 KID is the reference arm
($K_{\rm fp}=6$ for PixArt-$\alpha$ and SDXL, $5$ for the UNets), and $\Delta$Pick is in PickScore units. The
PixArt-$\alpha$ and SDXL rows were the evidence of the predictor study (\cref{sec:exp-predA}); the four UNet
backbones were held out and their sign pattern frozen in advance (H1--H3).}
\label{tab:map}
\resizebox{\linewidth}{!}{
\begin{tabular}{@{}llr rr rr rr@{}}
\toprule
 & & FP16 & \multicolumn{2}{c}{A8, $K{=}10$} & \multicolumn{2}{c}{MXFP6, $K{=}10$} & \multicolumn{2}{c}{MXFP4, $K{=}13/10$} \\
\cmidrule(lr){4-5}\cmidrule(lr){6-7}\cmidrule(lr){8-9}
Backbone & $W$ & KID & $\Delta$KID & $\Delta$Pick & $\Delta$KID & $\Delta$Pick & $\Delta$KID & $\Delta$Pick \\
\midrule
PixArt-$\alpha$ & W4 & 15.20 & $-$5.11$^\ast$ & $+$0.18$^\ast$ & $+$6.48$^\ast$ & $-$0.34$^\ast$ & $+$111.25$^\ast$ & $-$3.28$^\ast$ \\
 & W8 & 15.20 & $-$3.94$^\ast$ & $+$0.35$^\ast$ & $+$8.76$^\ast$ & $-$0.19$^\ast$ & $+$119.30$^\ast$ & $-$3.28$^\ast$ \\
SDXL & W4 & 7.06 & $-$2.30$^\ast$ & $+$0.15$^\ast$ & $-$1.82$^\ast$ & $+$0.62$^\ast$ & $+$11.76$^\ast$ & $-$0.42$^\ast$ \\
 & W8 & 7.06 & $-$2.73$^\ast$ & $+$0.33$^\ast$ & $-$1.91$^\ast$ & $+$0.58$^\ast$ & $+$12.51$^\ast$ & $-$0.50$^\ast$ \\
\midrule
SD1.5 & W4 & 8.12 & $-$4.07$^\ast$ & $+$0.27$^\ast$ & $-$3.14$^\ast$ & $+$0.34$^\ast$ & $+$3.26$^\ast$ & $-$0.48$^\ast$ \\
 & W8 & 8.12 & $-$3.67$^\ast$ & $+$0.37$^\ast$ & $-$2.80$^\ast$ & $+$0.47$^\ast$ & $+$1.79$^\ast$ & $-$0.47$^\ast$ \\
SD2.1-base & W4 & 9.42 & $-$3.92$^\ast$ & $+$0.29$^\ast$ & $-$3.52$^\ast$ & $+$0.39$^\ast$ & $+$1.14 & $-$0.44$^\ast$ \\
 & W8 & 9.42 & $-$3.64$^\ast$ & $+$0.43$^\ast$ & $-$3.36$^\ast$ & $+$0.46$^\ast$ & $+$2.55$^\ast$ & $-$0.46$^\ast$ \\
DreamShaper-8 & W4 & 10.66 & $-$5.09$^\ast$ & $+$0.60$^\ast$ & $-$4.06$^\ast$ & $+$0.71$^\ast$ & $-$1.40$^\ast$ & $+$0.00 \\
 & W8 & 10.66 & $-$5.33$^\ast$ & $+$0.69$^\ast$ & $-$3.30$^\ast$ & $+$0.78$^\ast$ & $-$0.84 & $-$0.03 \\
RV-5.1 & W4 & 9.27 & $-$2.84$^\ast$ & $+$0.69$^\ast$ & $-$1.86$^\ast$ & $+$0.82$^\ast$ & $+$0.30 & $+$0.06 \\
 & W8 & 9.27 & $-$2.50$^\ast$ & $+$0.77$^\ast$ & $-$1.45 & $+$0.93$^\ast$ & $+$0.86 & $-$0.04 \\
\bottomrule
\end{tabular}
}
\end{table}

\Cref{fig:map,tab:map} show the map. Across 36 cases the sign of the equal-cost comparison is set by the
activation format and the backbone, not by a schedule that suits both arms (\cref{sec:exp-quad}). 8-bit activations always
pay for their extra steps. The held-out UNets confirm H1 (8/8 decisive cases correct) and H3 (7/7). H2 is not
confirmed: it is right in 3 of 4 decisive cases, but DreamShaper-8 W4 MXFP4 wins ($-1.40^\ast$ KID). Pooled, the
frozen pattern is correct in 18 of 19 decisive cases, which confirms it. MXFP4 breaks even only when the
backbone's quantization damage is small: on the UNets its error ratio at the noisiest step is 1.46--1.62 and
$|\Delta\mathrm{KID}|\le3.3$, whereas it loses by
$+111$ on PixArt-$\alpha$ and $+12$ on SDXL. The 6-bit outcome is backbone-dependent, which is exactly where a
predictor would be useful and where ours fail (\cref{sec:res-pred}).

\subsection{Robustness: other 8-bit quantizers, other budgets and another solver}
\label{sec:res-robust}
The 8-bit result does not depend on Chameleon's per-timestep calibration. MXFP8 beats FP16 at $B=40$ in all four
PixArt-$\alpha$ and SDXL cases (H4 holds), and so does a naive static per-tensor INT8 that fits one range for all
steps, on PixArt-$\alpha$ with an even lower KID than Chameleon A8 ($-7.18$ against $-5.11$ at W4), so H5 fails
(\cref{fig:robust8,fig:concept-calib}). Across budgets
(\cref{fig:budget,tab:robust}), the $B=40$ signs hold at $B=28$ (H6 holds),
and the 8-bit gain shrinks as the budget grows, because extra steps help FP16 more once it has enough of them:
PixArt-$\alpha$ A8 goes from $-14.2$ at $B=28$ to $-5.1$ at $B=40$ and $-3.0$ at $B=60$, where SDXL MXFP6 becomes a
tie. With DPM-Solver++(2M)~\citep{lu2022dpmsolverpp} at the same $K$ and schedule
(rows $40^\dagger$ of \cref{tab:robust}), no sign flips (H7 holds); the stronger solver helps few-step FP16 most (SDXL FP16 KID
$7.06\to5.36$), which turns SDXL's A8 margin into a tie.

\begin{table}[t]
\centering\small
\caption{Robustness runs (pre-registered). H4: MXFP8 beats FP16 at $B=40$
(holds, 4/4). H5: static INT8 does not beat FP16 on PixArt-$\alpha$ (fails). H6: the $B=40$ signs hold at $B=28$
(holds; PixArt-$\alpha$ MXFP6 is a KID tie). $^\dagger$H7: DPM-Solver++(2M) at the same $K$ and schedule (holds).
$B=60$: exploratory.}
\label{tab:robust}
\resizebox{\linewidth}{!}{
\begin{tabular}{@{}rll ll ll@{}}
\toprule
 & & & \multicolumn{2}{c}{PixArt-$\alpha$} & \multicolumn{2}{c}{SDXL} \\
\cmidrule(lr){4-5}\cmidrule(lr){6-7}
$B$ & Option & $W$ & $\Delta$KID [95\% CI] & $\Delta$Pick & $\Delta$KID [95\% CI] & $\Delta$Pick \\
\midrule
40 & A8 (Chameleon) & W4 & $-$5.11 [$-$6.28, $-$3.98] & $+$0.18$^\ast$ & $-$2.30 [$-$3.23, $-$1.39] & $+$0.15$^\ast$ \\
40 & A8 (Chameleon) & W8 & $-$3.94 [$-$5.06, $-$2.67] & $+$0.35$^\ast$ & $-$2.73 [$-$3.61, $-$1.71] & $+$0.33$^\ast$ \\
40 & MXFP8 & W4 & $-$5.42 [$-$6.37, $-$4.36] & $+$0.37$^\ast$ & $-$1.69 [$-$2.84, $-$0.40] & $+$0.57$^\ast$ \\
40 & MXFP8 & W8 & $-$3.38 [$-$4.22, $-$2.50] & $+$0.48$^\ast$ & $-$1.53 [$-$2.68, $-$0.17] & $+$0.60$^\ast$ \\
40 & INT8 (static) & W4 & $-$7.18 [$-$8.52, $-$5.70] & $+$0.33$^\ast$ & $-$1.76 [$-$2.76, $-$0.61] & $+$0.59$^\ast$ \\
40 & INT8 (static) & W8 & $-$6.46 [$-$7.62, $-$5.00] & $+$0.64$^\ast$ & $-$2.24 [$-$3.38, $-$1.02] & $+$0.60$^\ast$ \\
\midrule
40$^\dagger$ & A8 (Chameleon) & W4 & $-$6.44 [$-$7.60, $-$5.29] & $+$0.27$^\ast$ & $+$0.21 [$-$0.66, $+$1.19] & $-$0.04 \\
40$^\dagger$ & MXFP4 & W4 & $+$110.18 [$+$103.70, $+$116.45] & $-$2.98$^\ast$ & $+$11.08 [$+$9.14, $+$13.38] & $-$0.45$^\ast$ \\
\midrule
28 & A8 (Chameleon) & W4 & $-$14.21 [$-$16.40, $-$12.28] & $+$0.74$^\ast$ & $-$4.33 [$-$6.72, $-$1.50] & $+$0.21$^\ast$ \\
28 & MXFP6 & W4 & $+$0.39 [$-$1.99, $+$2.28] & $+$0.16$^\ast$ & $-$11.99 [$-$13.96, $-$10.19] & $+$1.08$^\ast$ \\
28 & MXFP4 & W4 & $+$105.46 [$+$99.84, $+$111.17] & $-$2.56$^\ast$ & $+$8.40 [$+$5.58, $+$11.11] & $+$0.16$^\ast$ \\
\midrule
60 & A8 (Chameleon) & W4 & $-$3.01 [$-$3.95, $-$2.20] & $-$0.09$^\ast$ & $-$1.56 [$-$2.53, $-$0.64] & $-$0.10$^\ast$ \\
60 & MXFP6 & W4 & $+$6.29 [$+$5.22, $+$7.29] & $-$0.48$^\ast$ & $-$0.79 [$-$1.64, $+$0.16] & $+$0.16$^\ast$ \\
60 & MXFP4 & W4 & $+$106.44 [$+$100.05, $+$111.78] & $-$3.62$^\ast$ & $+$8.97 [$+$7.10, $+$11.27] & $-$0.88$^\ast$ \\
\bottomrule
\end{tabular}
}
\end{table}

\paragraph{Where the metrics disagree.} At $B=60$ KID still favours A8 ($-3.0$, $-1.6$) while PickScore favours
FP16 ($-0.09$, $-0.10$, both decisive), and at $B=28$ SDXL MXFP4 loses on KID ($+8.4$) but wins narrowly on
PickScore ($+0.16$). We read these cases as the crossover region: the 8-bit advantage is a few-step effect, and it
is gone by the time FP16 gets $K=10$. We therefore state the result for $B\lesssim40$.

\subsection{A metric confound, and why PickScore is co-primary}
\label{sec:res-confound}

\begin{figure}[t]
\centering
\begin{minipage}[c]{0.56\linewidth}
\includegraphics[width=\linewidth]{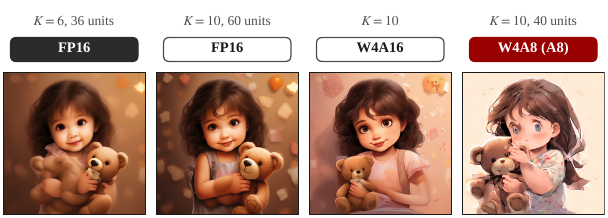}
\end{minipage}\hfill
\begin{minipage}[c]{0.41\linewidth}
\caption{\textbf{The style shift behind the KID confound} (PixArt-$\alpha$, prompt 1001, same seed). FP16 keeps
its look from 6 to 10 steps; W4 weights and then 8-bit activations move the image toward a flat, illustrated
style, which KID rewards and PickScore does not (\cref{tab:confound}).}
\label{fig:style}
\end{minipage}
\end{figure}

On one PixArt-$\alpha$ seed (prompt 1001), both 8-bit arms at $K=10$ took on a flat, illustrated style that FP16
at $K=6$ did not have. Two diagnostic arms at $K=10$, full FP16 (cost 60, not equal-cost) and W4 weights with FP16
activations, separate the causes (\cref{fig:style,tab:confound}). FP16 at $K=10$ keeps the FP16 style, so the
shift comes from quantization, first from the W4 weights and more with 8-bit activations, and not from the extra
steps. KID rewards this shift: it ranks every 8-bit arm at $K=10$ above FP16 at $K=10$ (A8 10.1, MXFP8 9.8,
static INT8 8.0 against 12.2), whereas PickScore ranks them in the opposite order (FP16 at $K=10$ $+0.51$ over FP16
at $K=6$, the 8-bit arms $+0.18$ to $+0.38$). Of A8's KID gain of $-5.1$, the steps account for about $-3.0$, the
W4 weights for $-1.8$ and the A8 activations for $-0.4$. The equal-cost \emph{winner} is unchanged under
PickScore: every 8-bit arm still beats FP16 at $K=6$ decisively, MXFP6 and MXFP4 still lose on PixArt-$\alpha$, and
on SDXL W4 PickScore agrees in sign with KID for every option. We therefore treat PickScore as co-primary, and KID magnitudes carry this caveat.

\paragraph{FID at 5{,}000 prompts (H8).} FID is biased at $n=500$, so the headline uses KID. To check that this
choice does not decide the winner, we regenerated the six $B=40$ W4 PixArt-$\alpha$ and SDXL contrasts on 5{,}000
fresh prompts (\cref{tab:fid5k}). FID picks the same winner as KID in all six (H8 holds), and all twelve CIs
exclude 0. The KID deltas reproduce the $n=500$ ones within $0.6$ (for example, PixArt-$\alpha$ A8
$-5.1\to-5.7$ and SDXL MXFP6 $-1.8\to-2.4$). FID and KID share Inception features, so this rules out small-$n$
bias but not the style confound; that is what PickScore is for.

\subsection{Why error-based predictors fail}
\label{sec:res-pred}

\begin{figure}[t]
\centering
\includegraphics[width=\linewidth]{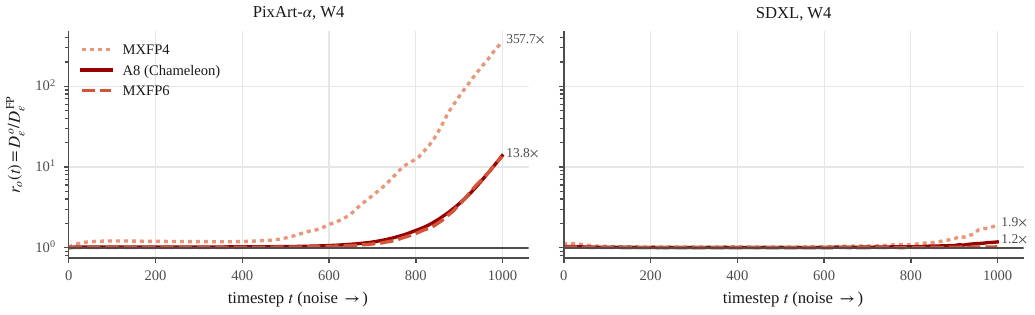}
\caption{\textbf{Raw forward-table error ratio} $r_o(t)$ of each option to FP16 (W4, 128 calibration prompts, no CFG).
On PixArt-$\alpha$ the damage concentrates at the noisiest step, where A8 and MXFP6 have the \emph{same} ratio
($13.8\times$ against $13.5\times$) yet opposite equal-cost outcomes (\cref{tab:map}). On SDXL every option stays within
$2\times$. ELBO weightings put almost no mass at $t_{\max}$, so the predictors P1 and P2 see neither effect.}
\label{fig:error-ratio}
\end{figure}

A sampling-free predictor of the equal-cost winner would make the map unnecessary, so we pre-registered one
before computing any predictor value (\cref{sec:exp-predA}). P1 is the exact strided ELBO (\cref{thm:t1}) of each
linear-$t$ schedule on the option's forward table, and it predicts that $o$ beats FP16 iff its bound is lower; P2
is the same with a sigmoid weighting ($b=2$); and P3, the held-out trajectory distance to an FP teacher, was not
reached. P1 and P2 were killed at the sanity step: both predict that the quantized option wins in all 12
PixArt-$\alpha$ and SDXL cases ($\Delta J/J$ from $-0.38$ to $-0.81$), which misorders PixArt-$\alpha$ W4 MXFP6,
where FP16 wins by 6.5 KID. The cause is visible in \cref{fig:error-ratio}: the quantization damage sits at the
noisiest step (MXFP6/FP ratio at $t=999$ of $13.5\times$ on PixArt-$\alpha$ and $1.025\times$ on SDXL), where both
weightings put almost no mass, so the bound difference is dominated by the discretization term.

A post-hoc predictor P4, defined after the sanity step and frozen before any outcome, is a heuristic inspired by
the tight-budget rule of \cref{cor:t19}: FP16 wins iff $c_o\,r_o(t_{\max})>c_{\rm fp}$, with the raw ratio at the
noisiest grid point in place of $\reff_o$. P4 scores 9 of 12
on PixArt-$\alpha$ and SDXL (75\%, below the pre-registered 80\% bar) and P1 and P2 score 6 of 12, so the predictor
study failed (\cref{tab:predictors}). P4 is wrong on PixArt-$\alpha$ A8, which wins at W4 and W8 although its
ratio at $t=999$ ($13.8\times$) matches MXFP6's, and on SDXL W4 MXFP4, which loses at a score of $0.96$; the
forward-table error at the noisiest step does not predict sample quality for Chameleon A8, whose activations are
calibrated per timestep (\cref{fig:concept-pred}). On the held-out UNets P4 scores 16 of 19 decisive cases (84\%),
but it predicted the quantized option in all 24 cases and is therefore the uninformative rule ``UNet implies
option''.

\subsection{Measured latency}
\label{sec:res-latency}

\paragraph{The equal-cost result is a roofline claim, not a wall-clock one.} We measured the 8-bit to FP16 time
ratio with real general matrix multiplication (GEMM) kernels on NVIDIA H100 SXM, GH200 and GB200 GPUs
(\cref{tab:latency}). The isolated 8-bit GEMMs reach the modelled ratio only for FP8 on PixArt-$\alpha$
(0.63--0.69); elsewhere they run at 0.74--1.26 of FP16. End to end, 8-bit is \emph{slower} than FP16 in 15 of 18
cells (1.13--1.39); the exceptions are SD1.5 INT8 on GB200 (0.77) and PixArt-$\alpha$ FP8 on GH200 and H100 (0.97,
0.98). We attribute this to the per-layer dynamic activation quantization and the casts around each GEMM, which
\texttt{torch.compile} does not fuse away (we did not profile this separately). With stock PyTorch kernels,
spending the budget on 8-bit steps therefore does not buy wall-clock time.

\section{Limitations and conclusion}
\label{sec:conclusion}

\paragraph{Limitations.} Our comparisons use a modelled B200 cost, and with stock PyTorch kernels the 8-bit path is
not yet faster in wall-clock time (\cref{sec:res-latency}); the conclusions apply to the cost that fused
low-precision kernels aim for. On an edge accelerator, the 8-bit/FP16 step-cost ratio, and whether software
realizes it, must be measured for that device. The MX formats are emulated in FP16. The 8-bit advantage is a few-step effect that
narrows with the budget, and at $B=60$ PickScore already prefers FP16. KID rewards a quantization-induced style
shift, so its magnitudes overstate the 8-bit gain on PixArt-$\alpha$, although the winner is unchanged under
PickScore. The forward tables omit classifier-free guidance. Our schedule theory bounds the stochastic sampler whose
reverse kernel is the forward posterior, not the deterministic DDIM and DPM-Solver++ samplers we run, and concerns
the bound rather than sample quality, which is why the ELBO-based predictors fail. Finally, feature caching makes the error depend on the
previous evaluation, a second-order DP to which \cref{thm:t17} does not apply, and step-distilled students and
guidance-scale changes, where the theory predicts a larger effect, remain untested (\cref{app:status}).

\paragraph{Conclusion.} Re-tuning the sampling schedule for an approximate denoiser is a second-order effect,
priced at a factor $1+\mathrm{CV}^2(\sqrt{\reff})$ on the schedule-dependent part of the bound, and pre-registered experiments on a masked diffusion language model and two
text-to-image backbones, PixArt-$\alpha$ and SDXL, confirm that schedules tuned for the perturbed model, whether by the ELBO, by trajectory
matching or jointly with precision, give no gain that a fixed hand-designed schedule does not already provide.
Precision is a first-order choice: at an equal modelled cost, more 8-bit steps beat fewer FP16 steps on all six
backbones and both weight widths, while MXFP4 loses wherever the quantization damage is large. In the few-step regime, our answer to \emph{STeps Or
Reduced-precision Kernels?} is to keep the standard schedule, spend the budget on 8-bit steps, and check the
wall-clock cost on the target kernels.

\newpage

\bibliography{main}
\bibliographystyle{tmlr}

\newpage

\appendix
\section*{Supplementary Materials}
\label{app:toc}

\noindent\textbf{Table of Contents}
\medskip

\newcommand{\tocrow}[2]{\ref{#2} & #1 \dotfill & \pageref{#2} \\}
\begingroup
\renewcommand{\arraystretch}{1.15}
\noindent\begin{tabular}{@{}p{0.05\linewidth}p{0.84\linewidth}r@{}}
\multicolumn{3}{@{}l}{\textbf{Appendix}} \\[0.5ex]
\tocrow{Extended Related Work}{app:related}
\tocrow{Proofs for Section~\ref*{sec:theory}}{sec:proofs}
\tocrow{Cost Model Derivation}{app:cost}
\tocrow{Experimental Design of the Schedule Experiments}{app:design}
\tocrow{Own Schedules for a Masked Diffusion Language Model}{sec:exp-b}
\tocrow{ELBO-DP Schedules on PixArt-$\alpha$ and SDXL}{sec:exp-a1}
\tocrow{Trajectory-Matching DP Pilot}{sec:exp-o1}
\tocrow{Confirmation Run for the Trajectory DP}{sec:exp-conf}
\tocrow{Joint Time--Precision DP}{sec:exp-joint}
\tocrow{Sampling-Free Predictor Study and Equal-Cost Records}{sec:exp-predA}
\tocrow{Quadratic Spacing in Every Setting}{sec:exp-quad}
\tocrow{Equal-Cost Samples}{app:samples}
\tocrow{The Earlier Bits-or-Steps Allocator and Lessons}{sec:exp-bos}
\tocrow{Extended Discussion and Open Directions}{app:status}
\multicolumn{3}{c}{} \\[-1ex]
\multicolumn{3}{@{}l}{\textbf{Statements}} \\[0.5ex]
\tocrow{AI Use Statement}{stat:ai}
\tocrow{Ethics Statement}{stat:ethics}
\tocrow{Reproducibility Statement}{stat:repro}
\ifanonymous\else\tocrow{Acknowledgments}{stat:ack}\fi
\end{tabular}
\endgroup

\newpage

\section{Appendix}
\label{app:main}

\subsection{Extended Related Work}
\label{app:related}

\paragraph{Timestep selection by DP or search.} Choosing timesteps by a DP or a search, for a single denoiser, is a
crowded area. \citet{watson2021learning} run a DP over ELBO edge costs, which \cref{thm:t1} makes computable from
one forward-error table; OSS~\citep{pei2025oss} runs a DP on teacher trajectories, which our trajectory-matching DP
follows (\cref{sec:exp-o1}); and Bayesian-optimized samplers~\citep{zhang2026optimize},
GITS~\citep{chen2024gits}, Align Your Steps~\citep{sabour2024ays} and LD3~\citep{tong2025ld3} search or learn
the timesteps directly. Score-optimal schedules~\citep{williams2024scoreoptimal} minimize a score-based transport
cost and space the steps at a density proportional to the square root of its local rate; \cref{thm:t17} states the
same law for the ELBO. None of these asks whether a schedule tuned for one denoiser must be re-tuned for a
perturbed one, which is the question that \cref{thm:t17} answers without sampling. Q-Sched~\citep{frumkin2025qsched}
comes closest: for quantized, step-distilled few-step models it re-tunes two coefficients of the sampler by a grid
search against a reference-free quality score, and it reports a lower FID than the FP16 few-step model. It changes
the update rule rather than the timesteps; we re-tune the timesteps of undistilled models and find no gain over a
fixed hand-designed schedule (\cref{sec:sched}).

\paragraph{Joint timestep and precision selection.} TMPQ-DM~\citep{sun2024tmpqdm} combines non-uniform timestep
grouping with layer-wise bit-widths found by evolutionary search. DiffPro~\citep{amin2025diffpro} prunes steps by
the top-$K$ teacher--student drift, uses evolutionary layer-wise precision and dynamic activation quantization, and
measures INT8 latency. TMPDiff~\citep{lewandowski2026tmpdiff} sets per-timestep precision on a \emph{fixed} schedule,
assuming additive errors, with adaptive bisection. TASQ~\citep{han2026tasq} uses temporal bit sparsification. When
we began the joint DP of \cref{sec:exp-joint}, what remained open was a search that jointly chooses step
positions and per-step precision under a hardware cost budget, propagates the real student trajectory without an
additivity assumption, and uses \cref{thm:t17,thm:t19c} to predict where precision goes. That search was built and
tested. Unlike the exact DP of \cref{thm:t19}, it is approximate, because its state pruning is not guaranteed optimal
for the trajectory cost (\cref{sec:exp-o1}), and it ties plain FP16 on linear-$t$ at equal cost (\cref{tab:joint}).

\paragraph{Caching schedules and masked language models.} Budget-constrained \emph{caching} schedules are also
crowded: step-level caching under a budget~\citep{lei2026budgetcache}, ReCache~\citep{aliev2026recache},
BAG~\citep{zhao2026bag} and the Golden Path Hypothesis on reusable caching schedules~\citep{wang2026golden}. For
masked diffusion language models, schedules have been optimized for tau-leaping~\citep{secchi2026tauleaping}, and
quantization has been made timestep-aware~\citep{avivi2026temporal}. The unmasking-schedule DP of \cref{thm:t18}
gave $-0.30/-0.18/-0.06$ bits per token over the linear schedule at $K=4/8/16$ (\cref{sec:exp-b}); this gain is real
but not specific to the perturbation, and the area has prior work, so we do not claim it.

\paragraph{Number formats and arithmetic.} Beyond integer and MX formats~\citep{rouhani2023microscaling}, training
and inference can be carried out in other number systems, such as approximate logarithmic
arithmetic~\citep{sanyal2020lns}; every such change of arithmetic yields an approximate denoiser in our sense.
Format selection per layer and timestep for diffusion PTQ is studied by Chameleon~\citep{sanyal2026chameleon},
whose W4/W8 weights and per-timestep A8 activations we use throughout.

\subsection{Proofs for Section~\ref*{sec:theory}}
\label{sec:proofs}

This appendix proves the results of \cref{sec:theory}: \cref{thm:t1,thm:t2,thm:t3,thm:t17,thm:t18}, and the exact
and continuum forms of the joint allocation (\cref{thm:t19,thm:t19c}). \texttt{verify.py}, listed in \cref{stat:repro}, checks \cref{thm:t1,thm:t17,thm:t19}
numerically (\cref{sec:proofs-checks}).

\subsubsection{Setting}
\label{sec:proofs-setting}
\paragraph{Forward process.} $x_t=\alpha_tx_0+\sigma_t\epsilon$, $\epsilon\sim\mathcal N(0,I_d)$, $t\in(0,1]$, with
$\snr(t)=\alpha_t^2/\sigma_t^2$ strictly decreasing and log-SNR $\lambda_t=\tfrac12\log\snr(t)=\log(\alpha_t/\sigma_t)$.
For $s<t$ write $\alpha_{t|s}=\alpha_t/\alpha_s$ and $\sigma^2_{t|s}=\sigma_t^2-\alpha_{t|s}^2\sigma_s^2$. The process is
Markov with Gaussian transitions $q(x_t\mid x_s)=\mathcal N(\alpha_{t|s}x_s,\sigma^2_{t|s}I_d)$, which have these
marginals; $\sigma^2_{t|s}>0$ because $\snr$ is strictly decreasing.

\paragraph{Denoisers.} A denoiser is a measurable map $\hat x_0(x_t,t)$; its $\epsilon$-form is
$\hat\epsilon=(x_t-\alpha_t\hat x_0)/\sigma_t$. The reference (full-precision) denoiser is $\hat x_0^\theta$. An
\emph{approximate denoiser} is $\hat x_0^{q}=\hat x_0^\theta+\Delta(x_t,t)$ with $\Delta$ measurable;
quantization with any format or calibration, pruning, low-rank compression and
distillation are all instances, and nothing below uses the origin of $\Delta$. We assume that $x_0$, $\hat x_0^\theta$ and $\Delta$ are
square-integrable, so every error below is finite. We write
$x_0^\star(x_t)=\E[x_0\mid x_t]$ for the Bayes denoiser. For a text-conditional model, every expectation
and the Bayes denoiser also condition on the prompt, and the proofs are unchanged.

\paragraph{Sampler and bound.} The model reverse kernel from $t$ to $s<t$ is the forward posterior with the
prediction substituted for $x_0$,
\begin{equation}
p(x_s\mid x_t)=\mathcal N\big(A_{t,s}x_t+B_{t,s}\hat x_0(x_t,t),\ \tilde\sigma^2_{t,s}I\big),\quad
A_{t,s}=\frac{\alpha_{t|s}\sigma_s^2}{\sigma_t^2},\ B_{t,s}=\frac{\alpha_s\sigma^2_{t|s}}{\sigma_t^2},\
\tilde\sigma^2_{t,s}=\frac{\sigma^2_{t|s}\sigma_s^2}{\sigma_t^2}.
\label{eq:kernel}
\end{equation}
A schedule is $\tau=(t_0>t_1>\dots>t_K)$. Its negative ELBO is the prior term, the decoder term at $t_K$, and the
sum of the edge costs $\mathcal L(t_i,t_{i+1})=\E_q\,\KL\big(q(x_{t_{i+1}}\mid x_{t_i},x_0)\,\|\,p(x_{t_{i+1}}\mid
x_{t_i})\big)$. For fixed endpoints $t_0$ and $t_K$, only the edge costs depend on the schedule; we write $J(\tau)$ for their sum.

\subsubsection{Proof of Theorem~\ref*{thm:t1} (separable strided edge cost)}
\begin{proof}
The forward posterior is $q(x_s\mid x_t,x_0)=\mathcal N(A_{t,s}x_t+B_{t,s}x_0,\tilde\sigma^2_{t,s}I)$, the standard
Gaussian conditioning identity for the forward process. The model kernel \eqref{eq:kernel} has the same covariance,
and the KL between two Gaussians with equal isotropic covariance $\tilde\sigma^2I$ is
$\norm{\mu_1-\mu_2}^2/(2\tilde\sigma^2)$. The means differ by $B_{t,s}(x_0-\hat x_0^\theta)$, so the KL equals
$\frac{B_{t,s}^2}{2\tilde\sigma^2_{t,s}}\norm{x_0-\hat x_0^\theta}^2$. Next,
\[
\frac{B_{t,s}^2}{\tilde\sigma^2_{t,s}}
=\frac{\alpha_s^2\sigma^4_{t|s}}{\sigma_t^4}\cdot\frac{\sigma_t^2}{\sigma^2_{t|s}\sigma_s^2}
=\frac{\alpha_s^2}{\sigma_s^2}\cdot\frac{\sigma_t^2-\alpha_t^2\sigma_s^2/\alpha_s^2}{\sigma_t^2}
=\snr(s)-\snr(t).
\]
Taking expectations gives the first form. For the second, $x_0-\hat x_0=-(\sigma_t/\alpha_t)(\epsilon-\hat\epsilon)$,
so $M_\theta(t)=D_\theta(t)/\snr(t)$, and $\snr(s)/\snr(t)=e^{2h}$.
\end{proof}

\begin{remark}
Every edge leaving $t$ shares the scalar $M_\theta(t)$, so the full $T\times T$ table of edge costs used by
\citet{watson2021learning} needs only $T$ forward-error measurements, one per grid point, and no
sampling. For adjacent steps \cref{thm:t1} reduces to the VDM identity~\citep{kingma2021vdm}.
\end{remark}

\subsubsection{Proof of Theorem~\ref*{thm:t2} (exact perturbation term)}
\begin{proof}
By \cref{thm:t1} applied to both denoisers,
$Q=w_{t,s}\E\big[\norm{x_0-\hat x_0^\theta-\Delta}^2-\norm{x_0-\hat x_0^\theta}^2\big]
=w_{t,s}\E\big[\norm\Delta^2+2\ip{\hat x_0^\theta-x_0}{\Delta}\big]$.
Both $\Delta$ and $\hat x_0^\theta$ are functions of $x_t$, so by the tower property
$\E\ip{\hat x_0^\theta-x_0}{\Delta}=\E\ip{\hat x_0^\theta-\E[x_0\mid x_t]}{\Delta}=\E\ip{\hat x_0^\theta-x_0^\star}{\Delta}$.
(i) is immediate. (ii) is Cauchy--Schwarz on the cross term. (iii) follows by substitution. (iv): the prior
$p(x_1)=\mathcal N(0,I)$ has no parameters, so $\KL(q(x_1\mid x_0)\,\|\,p(x_1))$ does not involve the denoiser.
The decoder term at $t_K$ can change with the perturbation but does not depend on the schedule.
\end{proof}

\subsubsection{Proof of Theorem~\ref*{thm:t3} (schedule stability)}
\begin{proof}
All weights $w_{t,s}$ are positive, so multiplying the hypothesis by them and summing gives
$c(1-\eta)J_\theta(\tau)\le J_q(\tau)\le c(1+\eta)J_\theta(\tau)$ for every
$\tau$. Hence
$J_q(\tau^\star_\theta)\le c(1+\eta)J_\theta(\tau^\star_\theta)\le c(1+\eta)J_\theta(\tau^\star_q)
\le\frac{1+\eta}{1-\eta}J_q(\tau^\star_q)$, where the middle inequality is the optimality of $\tau^\star_\theta$.
\end{proof}

\subsubsection{Proof of Theorem~\ref*{thm:t17} and Corollary~\ref*{cor:second-order} (square-root density law)}
\label{sec:proofs-t17}
Work in log-SNR. Let $\omega(\lambda)\ge0$ be a weighting of the edge costs~\citep{kingma2023understanding}
($\omega\equiv1$ is the ELBO), $D(\lambda)$ the $\epsilon$-form forward error and $u=\omega D$. A schedule
$\lambda_0<\lambda_1<\dots<\lambda_K$ (noise to data) with steps $h_i=\lambda_{i+1}-\lambda_i$ costs, by
\cref{thm:t1},
\begin{equation}
J(\tau)=\sum_{i=0}^{K-1}\tfrac12\big(e^{2h_i}-1\big)\,u(\lambda_i).
\label{eq:Jlambda}
\end{equation}

We work under \cref{ass:density}, stated in \cref{sec:theory}.

\begin{lemma}[Cost expansion]
\label[lemma]{lem:expansion}
Under \cref{ass:density}, as $K\to\infty$,
\[
J(\tau)=\int_{\lambda_0}^{\lambda_K}u\,d\lambda+\sum_ih_i^2\,\ueff(\lambda_i)+O(K^{-2})
=\int u\,d\lambda+\int\frac{\ueff}{n}\,d\lambda+O(K^{-2}).
\]
\end{lemma}
\begin{proof}
On each cell Taylor's theorem gives $\int_{\lambda_i}^{\lambda_i+h_i}u=h_iu(\lambda_i)+\tfrac12h_i^2u'(\lambda_i)+O(h_i^3)$
and $\tfrac12(e^{2h}-1)=h+h^2+O(h^3)$. Hence
$\tfrac12(e^{2h_i}-1)u(\lambda_i)=\int_{\rm cell}u+h_i^2\big(u-\tfrac12u'\big)(\lambda_i)+O(h_i^3)$. The cells tile
$[\lambda_0,\lambda_K]$; summing and using $h_i=O(1/K)$ gives the first equality with remainder
$O(\sum_ih_i^3)=O(K^{-2})$. For the second, substitute $\lambda=\Lambda(s)$: then
$\int\ueff/n\,d\lambda=K^{-1}\int_0^1F\,ds$ with $F=(\ueff\circ\Lambda)\,\Lambda'^2$, which is $C^1$ because $\ueff\in C^1$
and $\Lambda\in C^2$. Since $h_i=\Lambda'(i/K)/K+O(K^{-2})$, $\sum_ih_i^2\ueff(\lambda_i)=K^{-2}\sum_iF(i/K)+O(K^{-2})$,
and $K^{-1}\sum_iF(i/K)$ is a left Riemann sum of $\int_0^1F$ with error $O(K^{-1})$, so the two sides differ by
$O(K^{-2})$.
\end{proof}

\begin{proof}[Proof of \cref{thm:t17}]
By Cauchy--Schwarz,
$\big(\int\sqrt{\ueff}\big)^2=\big(\int\sqrt{\ueff/n}\cdot\sqrt n\big)^2\le\int\frac{\ueff}{n}\cdot\int n=K\,S(n)$,
with equality iff $\sqrt{\ueff/n}\propto\sqrt n$, i.e.\ $n\propto\sqrt{\ueff}$; normalizing $\int n=K$ gives
$n^\star$. For the regret, write $v=u_{{\rm eff},\theta}$ and $Z=\int\sqrt v$. Then
$S_q(n^\star_\theta)=\int\frac{\reff v}{K\sqrt v/Z}=\frac ZK\int\reff\sqrt v=\frac{Z^2}{K}\E_\mu[\reff]$, and
$S_q(n^\star_q)=\frac1K\big(\int\sqrt{\reff v}\big)^2=\frac{Z^2}{K}\big(\E_\mu\sqrt{\reff}\big)^2$. Dividing gives the
ratio, and $\E_\mu[\reff]=(\E_\mu\sqrt{\reff})^2+\mathrm{Var}_\mu(\sqrt{\reff})$ gives the second form. The ratio is at
least 1 by Jensen, with equality iff $\sqrt{\reff}$ is $\mu$-a.e.\ constant. Finally
$n^\star_q/n^\star_\theta=\sqrt{\reff v}/\sqrt v\cdot Z/\int\sqrt{\reff v}\propto\sqrt{\reff}$.
\end{proof}

The first part is the constant-speed schedule of \citet{williams2024scoreoptimal} for the cost $\ueff$, and the
regret is the algebra of Neyman's optimal allocation in stratified sampling~\citep{neyman1934}: with $\mu$ as the
stratum weights and $\sqrt{\reff}$ as the stratum standard deviations, reusing $n^\star_\theta$ is proportional
allocation, whose variance exceeds that of the optimal allocation by the same factor
$1+\mathrm{CV}^2_\mu(\sqrt{\reff})$~\citep[ch.~5]{cochran1977}.

\begin{proof}[Proof of \cref{cor:second-order}]
For bounded $g$, $\sqrt{\reff}=\sqrt{\bar r}\,(1+\tfrac12\varepsilon g+O(\varepsilon^2))$, so
$\mathrm{Var}_\mu(\sqrt{\reff})=\tfrac14\bar r\varepsilon^2+O(\varepsilon^3)$ and $(\E_\mu\sqrt{\reff})^2=\bar r+O(\varepsilon^2)$.
The factor $\bar r$ cancels.
\end{proof}

\begin{remark}[Raw versus effective error ratio]
With a common weighting $\omega$, $u_q=r\,u_\theta$ for the raw ratio $r=D_q/D_\theta=M_q/M_\theta$ of \cref{sec:prelim},
and differentiating the product gives $\reff=u_{{\rm eff},q}/u_{{\rm eff},\theta}=r-r'u_\theta/(2u_{{\rm eff},\theta})$.
The two agree when $r$ is constant, the case $\eta=0$ of \cref{thm:t3}. A varying $r$ does not by itself move the
optimal schedule: with ELBO weights, the perturbation $M_q=M_\theta+a$ with a constant $a>0$ has the varying raw
ratio $r=1+a/M_\theta$, but because the weights $w_{t,s}$ telescope it adds $\tfrac a2(\snr(t_K)-\snr(t_0))$ to the
edge sum of every schedule with these endpoints, so both denoisers rank all schedules identically; accordingly
$\reff\equiv1$. Conversely, where $u_{{\rm eff},\theta}\ll u_\theta$ a slowly varying $r$ can give a large $\reff$: on
PixArt-$\alpha$ A8 the raw ratio at the noisiest grid point is 11 and $\reff$ is 131. Predictor P4 and
\cref{fig:error-ratio} use the raw ratio; \cref{eq:t17} and \cref{tab:t17} use the effective one.
Finally, since $D=e^{2\lambda}M$, $\ueff=-\tfrac12e^{2\lambda}(\omega M)'$: the positivity in \cref{ass:density} says
that the weighted $x_0$-error $\omega M$ decreases toward the data. With ELBO weights it holds for a Bayes-optimal
denoiser, whose error decreases with SNR, but a perturbation whose raw ratio rises steeply toward the data can
violate it ($\reff\le0$). It holds at every grid point of the tables behind \cref{tab:t17}.
\end{remark}

\begin{remark}[Step-averaged weights]
The ELBO-DP of \cref{sec:exp-a1} weights each edge by the average $\bar\omega_i$ of $\omega$ over the step instead
of by $\omega(\lambda_i)$. Since $\bar\omega_i=\omega(\lambda_i)+\tfrac12h_i\omega'(\lambda_i)+O(h_i^2)$, the cell
expansion in the proof of \cref{lem:expansion} becomes
$\tfrac12(e^{2h_i}-1)\bar\omega_iD(\lambda_i)=\int_{\rm cell}\omega D+h_i^2\,\omega\big(D-\tfrac12D'\big)(\lambda_i)+O(h_i^3)$,
so \cref{lem:expansion,thm:t17} hold with $\ueff=\omega(D-\tfrac12D')$. The weighting then enters the regret only
through $\mu$, and $\reff=(D_q-\tfrac12D_q')/(D_\theta-\tfrac12D_\theta')$ is the ELBO's effective ratio.
\Cref{tab:t17} uses this form, with the DP's edge costs, for its sigmoid-weighted rows.
\end{remark}

\begin{remark}[Whole bound and finite $K$]
The regret in \cref{thm:t17} is a ratio of the schedule-dependent parts $S$. Writing $S^\star_q$ for the minimum of
$S_q$ and $\delta=\mathrm{CV}^2_\mu(\sqrt{\reff})$, \cref{lem:expansion} gives for the whole bound
$J_q(\tau^\star_\theta)/J_q(\tau^\star_q)=1+\delta\,S^\star_q/(\int u_q+S^\star_q)+o(K^{-1})$, which tends to 1 as
$K\to\infty$. \Cref{thm:t17} is also leading order in $1/K$. On the measured PixArt-$\alpha$ A8 table ($G=100$, ELBO
weights) the closed form gives $1.031$, while the exact DP regret, the ratio of $J-\int u$ on the FP-chosen and on
the own DP schedule, is $1.52/1.26/1.18/1.03$ at $K=10/20/40/60$ ($1.21/1.06/1.02/1.002$ for the whole edge sum
$J$): the raw error ratio falls from 11 to 5 across the six noisiest grid points ($\reff$ from 131 to 41), so at few
steps the spike sits inside one cell. On a finite grid the regret need not be quadratic in $\varepsilon$ either:
with a unique reference optimum it is exactly 1 until the optimal path switches, and where two reference paths tie
it can be first order. We use \cref{thm:t17} for direction and ranking and the exact DP (\cref{thm:t19}) for
allocation.
\end{remark}

\subsubsection{Proof of Theorem~\ref*{thm:t18} (masked diffusion)}
\label{sec:proofs-t18}
A sequence $x_0\in\mathcal V^L$ is corrupted by masking each token independently with probability $\beta_t$
($\beta_0=0$, $\beta_1=1$, increasing). For $s<t$ the posterior $q(x_s\mid x_t,x_0)$ keeps unmasked tokens and
reveals each masked token as $x_{0,i}$ with probability $\rho(t,s)=(\beta_t-\beta_s)/\beta_t$. The model kernel
replaces $x_{0,i}$ with a draw from $p_\theta(\cdot\mid x_t)_i$, factorized over positions, where
$p_\theta(\cdot\mid x_t)_i$ is a distribution over the vocabulary without the mask token, as in the substitution
parameterization of~\citet{sahoo2024mdlm}.
\begin{proof}
(i) Both kernels factorize over positions given $x_t$. An unmasked position is copied by both and contributes zero.
A masked position has $q$-law $(1-\rho)\delta_{\mathtt m}+\rho\,\delta_{x_{0,i}}$ and $p$-law
$(1-\rho)\delta_{\mathtt m}+\rho\,p_\theta(\cdot\mid x_t)_i$; the masked atom contributes
$(1-\rho)\log\frac{1-\rho}{1-\rho}=0$ and the revealed atom $\rho\log\frac{\rho}{\rho\,p_\theta(x_{0,i}\mid x_t)_i}$.
Summing over positions and taking expectations gives (i). At $t=1$ both $q$ and $p$ put all mass on the all-mask
sequence, so the prior KL is zero.
(ii) Subtract two instances of (i). Conditioned on $x_t$, for each masked position
$\E[-\log p(x_{0,i}\mid x_t)_i\mid x_t]=H(p^\star_i)+\KL(p^\star_i\|p_i)$, and the entropy cancels. The proof of
\cref{thm:t3} uses only that the edge cost is a positive weight times a per-node scalar, which (i) provides.
(iii) Exactly, $\rho(t_i,t_{i+1})C(\beta_i)=\frac{\Delta_i}{\beta_i}C(\beta_i)=\Delta_if(\beta_i)$. Taylor's theorem
on the cell $[\beta_{i+1},\beta_i]$ gives $\int f=\Delta_if(\beta_i)-\tfrac12\Delta_i^2f'(\beta_i)+O(\Delta_i^3)$.
Summing over the cells, which tile $[\beta_K,\beta_0]$, gives the expansion; under the analogue of
\cref{ass:density} in $\beta$, the density statements follow exactly as in \cref{thm:t17} with $\ueff\to\tfrac12f'$
(the constant factor does not change the optimizer or the regret). The ratio
in \cref{eq:t17} is therefore the slope ratio $\reff=f'_q/f'_\theta$, not $C_q/C_\theta$: adding a constant $c$ to $f$
adds $c(\beta_0-\beta_K)$ to the cost of every schedule.
\end{proof}

\begin{remark}
The schedule-sensitive weight in (iii) is the \emph{slope} $f'$ of the per-token loss in the mask rate. A
perturbation that raises the loss by the same factor at every $\beta$ rescales $f'$ by a constant, so by
\cref{thm:t17} it leaves the optimal schedule unchanged. This is what we observe on LLaDA-8B (\cref{tab:route-b}).
\end{remark}

\subsubsection{Proofs of Theorems~\ref*{thm:t19} and~\ref*{thm:t19c} and Corollary~\ref*{cor:t19} (joint allocation)}
\label{sec:proofs-t19}
Let $\mathcal O$ be a finite set of evaluation options (FP16, A8, MXFP6, \dots), option $o$ having integer cost
$c_o>0$ per network evaluation and forward error $M_o(t)$ (each option is an approximate denoiser). A
\emph{plan} is a schedule $t_0>\dots>t_K$ on a grid $\mathcal G$ of $N$ points together with options
$o_0,\dots,o_{K-1}$, the evaluation at $t_i$ using $o_i$. Its cost is $\sum_ic_{o_i}$ and, by \cref{thm:t1}
applied to each option's denoiser, its bound is $J=\sum_iw_{t_i,t_{i+1}}M_{o_i}(t_i)$.

\begin{proof}[Proof of \cref{thm:t19}]
Build the DAG whose vertices are pairs $(g,b)$ and whose edges $(g',b')\to(g,b'+c_o)$, for $g'\succ g$ and
$o\in\mathcal O$, carry weight $w_{g',g}M_o(g')\ge0$. Plans within budget are exactly the paths from $(g_0,0)$ to
$\{(g_{\rm end},b):b\le B\}$, and the plan's bound is the path length, because the bound is a sum of
per-edge terms each depending only on the edge's endpoints and option (\cref{thm:t1}; for an approximate
denoiser \cref{thm:t2} only changes the scalar $M_o$). The graph is acyclic because $g$ strictly decreases in
noise along every edge. Bellman's principle on a DAG therefore holds: the last edge of an optimal path into
$(g,b)$ is some $(g',b-c_o)\to(g,b)$, and its prefix must be optimal into $(g',b-c_o)$, or replacing it would give
a shorter path. Evaluating $V$ in order of decreasing noise gives the recursion. There are $N(B+1)$ states, each
minimizing over at most $N|\mathcal O|$ predecessors. The edge weights need $M_o$ at each grid point for each
option, i.e.\ $N|\mathcal O|$ forward-error estimates.
\end{proof}

For the continuum form, on a cell $[\lambda,\lambda+h]$ evaluated with option $o$, the proof of \cref{lem:expansion}
gives the contribution
$\tfrac12(e^{2h}-1)u_o(\lambda)=\int_\lambda^{\lambda+h}u_o\,dz+h^2u_{{\rm eff},o}(\lambda)+O(h^3)$, where
$u_o=\omega D_o$. With a step density $n$ and an option field $o(\lambda)$ that is constant on each cell, the cells tile
the interval and, as in \cref{lem:expansion}, the leading-order cost and budget are
\begin{equation}
\mathcal J[n,o]=\int\Big[u_{o(\lambda)}(\lambda)+\frac{u_{{\rm eff},o(\lambda)}(\lambda)}{n(\lambda)}\Big]d\lambda,
\qquad \mathcal B[n,o]=\int c_{o(\lambda)}\,n(\lambda)\,d\lambda .
\label{eq:joint-cont}
\end{equation}

\begin{proof}[Proof of \cref{thm:t19c}]
For any $(n,o)$ define the Lagrangian $\mathcal L_\nu[n,o]=\mathcal J[n,o]+\nu(\mathcal B[n,o]-B)
=\int\big[u_o+u_{{\rm eff},o}/n+\nu c_on\big]d\lambda-\nu B$. The integrand can be minimized pointwise. For fixed
$\lambda$ and $o$, the function $n\mapsto u_{{\rm eff},o}/n+\nu c_on$ on $n>0$ is strictly convex with minimizer
$n=\sqrt{u_{{\rm eff},o}/(\nu c_o)}$ and minimum value $2\sqrt{\nu c_ou_{{\rm eff},o}}$ (AM--GM). Minimizing next over
the finite set $\mathcal O$ gives $o_\nu$, so $\mathcal L_\nu[n,o]\ge\mathcal L_\nu[n_\nu,o_\nu]$ for every $(n,o)$.
Now let $(n,o)$ be feasible. Since $\nu>0$ and $\mathcal B[n,o]\le B$,
\[
\mathcal J[n,o]\ \ge\ \mathcal J[n,o]+\nu(\mathcal B[n,o]-B)=\mathcal L_\nu[n,o]\ \ge\ \mathcal L_\nu[n_\nu,o_\nu]=\mathcal J[n_\nu,o_\nu],
\]
where the last equality uses $\mathcal B[n_\nu,o_\nu]=B$. (Lagrangian sufficiency; no convexity in $o$ is needed.)
\end{proof}

\begin{remark}[Existence of the multiplier]
The budget $\mathcal B[n_\nu,o_\nu]$ is nonincreasing in $\nu$ (add the optimality inequalities of the minimizers
at two multipliers), tends to $\infty$ as $\nu\to0$ and to $0$ as $\nu\to\infty$, and is continuous in $\nu$ except
where two options tie on a set of positive measure. Without such ties, a $\nu$ with $\mathcal B[n_\nu,o_\nu]=B$
exists for every $B>0$. At a tie, every measurable split of the tie set between the tied options also minimizes
$\mathcal L_\nu$ and moves the budget continuously across the jump, so the argument above still gives an optimum.
For example, with constant profiles on an interval of unit length, costs $2$ and $1$ and $u=\ueff=1$ and $1.5$,
the two options tie everywhere at $\nu\approx1.74$, and budgets between $0.93$ and $1.07$ are reached only by
splitting.
\end{remark}

\begin{proof}[Proof of \cref{cor:t19}]
(i) and (ii): divide the objective defining $o_\nu$ by $1$ and by $2\sqrt\nu$ respectively and let $\nu\to0$ or
$\nu\to\infty$; the minimizer of a finite family converges to the minimizer of the limiting family (ties aside).
In (ii), $c_{\rm fp}u_{{\rm eff},{\rm fp}}<c_o\reff_ou_{{\rm eff},{\rm fp}}$ iff $c_{\rm fp}<c_o\reff_o$. Predictor P4 of
\cref{sec:exp-predA} is a heuristic inspired by this rule: it evaluates it at $t_{\max}$ with the raw ratio $r_o$
in place of $\reff_o$. The limit in (ii) is one of the continuum surrogate: $n_\nu\propto\nu^{-1/2}\to0$, so the
steps become few and wide and leave the regime in which \cref{lem:expansion} holds, and (ii) indicates a trend for
few-step samplers rather than a guarantee. (iii): compare
$r_ou+2\sqrt{\nu c_or_ou}$ with $u+2\sqrt{\nu c_{\rm fp}u}$, move terms, and divide by $\sqrt u>0$. If $r_o<1$, the left side is negative and the right side positive,
because $c_or_o<c_o<c_{\rm fp}$.
\end{proof}

\begin{figure}[ht]
\centering
\includegraphics[width=\linewidth]{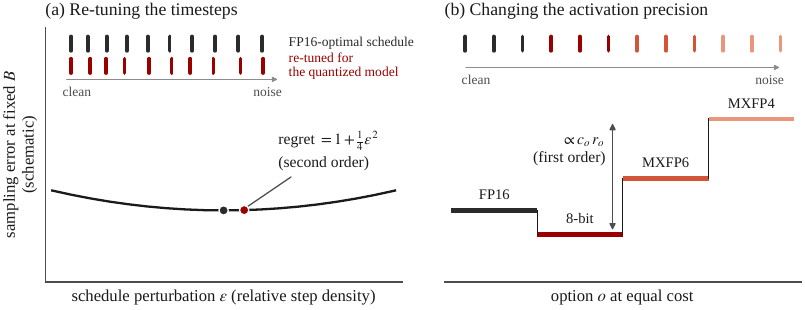}
\caption{\textbf{Schedules are second order, precision is first order.} Left: re-tuning the timesteps for a
perturbed denoiser changes the schedule-dependent part of the bound by the factor $1+\mathrm{CV}^2(\sqrt{\reff})$
(\cref{thm:t17}), whose excess over one is at most
$3\times10^{-2}$ for every LLaDA-8B and SDXL perturbation and about $10^{-1}$ for the 8-bit and 6-bit
PixArt-$\alpha$ models (\cref{tab:t17}). Right: at equal cost the choice of activation precision changes KID by up to
$+119$ and PickScore by up to $3.3$ (\cref{tab:map}).}
\label{fig:concept-order}
\end{figure}

\begin{remark}[Why precision is first order and the schedule second order]
Compare \cref{cor:second-order} with \cref{thm:t19c}. Re-tuning the schedule for a fixed option gains a factor
$1+\mathrm{CV}^2_\mu(\sqrt{\reff})$ on the $O(1/K)$ term, which vanishes when $\reff$ is constant and is quadratic in
its variation. Changing the option changes the $O(1)$ term $\int u_o$ and, at a fixed budget, the attainable density
through $c_o$; both effects are first order in the \emph{level} of $r_o$ relative to the cost ratio and are
present even when $r_o$ is constant. This is the theoretical form of the STORK claim. The experiments test its
consequences on sample quality, which the bound does not measure (\cref{sec:exp-a1,sec:res-pred}).
\end{remark}

\begin{remark}[Why joint allocation can matter when own schedules do not]
The own-schedule gain depends only on the \emph{variation} of $\reff$ and is second order ($\mathrm{CV}^2(\sqrt{\reff})$,
\cref{thm:t17}). The option choice in \cref{eq:t19} depends on the \emph{level} of $r_o$ relative to the cost
ratio, a first-order effect. This is the hypothesis tested in \cref{sec:exp-joint}. Because sample quality is not
the ELBO (\cref{sec:exp-a1}), those experiments use the non-separable trajectory cost, and \cref{eq:t19} is used
only to predict structure, namely where the FP steps go. With a loose budget ($\nu\to0$) the most accurate option
is chosen everywhere; with a tight budget the choice minimizes the cost--distortion product $c_ou_{{\rm eff},o}$.
\end{remark}

\subsubsection{Numerical checks}
\label{sec:proofs-checks}
\texttt{verify.py} checks the statements numerically. For \cref{thm:t1}, the direct strided Gaussian KL is
$3.696915599926283$ against $3.696915599926284$ from the formula (VP cosine schedule). For \cref{thm:t17}, the
closed-form regret and node positions agree with the exact DP within $O(1/K)$ on smooth synthetic profiles. For the
joint allocation (checked 2026-11-22 with \texttt{verify.py check\_T19}), on a synthetic two-option instance (costs
$2{:}1$, the cheap option $5\times$ worse at high noise, budget 60 units, 47 steps) the exact joint DP cost is
13.247 against 13.157 from \cref{eq:joint-cont} (0.7\%), and the option map of \cref{thm:t19c} agrees with the DP's
choice on 99.7\% of the $\lambda$ range; the FP steps go to the high-noise end, as \cref{eq:t19} predicts.

\subsection{Cost Model Derivation}
\label{app:cost}

The budget unit in \cref{tab:costs} is a modelled B200 cost, not a measured time (\texttt{bos/cost},
\texttt{scripts/cost\_table.py}). One unit is a quarter of one A8 denoiser evaluation, where an evaluation is the
classifier-free-guidance pair (batch 2, one weight read).

\paragraph{Roofline time per evaluation.} For option $o$ at weight width $w$,
\begin{equation}
t_o=\max\!\big(t_{\rm comp},\,t_{\rm mem}\big),\qquad
t_{\rm comp}=\frac{q}{P_{\max(w,a_o)}}+\frac{f}{P_{16}},\qquad
t_{\rm mem}=\frac{\text{weight}+\text{activation bytes}}{8\ \text{TB/s}},
\end{equation}
where $q$ is the FLOPs of the quantized linear/conv layers, $f$ the FLOPs that stay in FP16 in every arm (attention
BMMs, unquantized layers), $a_o$ the activation width, and $P_b$ the B200 dense tensor-core rate for width class $b$:
$P_{16}=2250$, $P_8=P_6=4500$, $P_4=9000$ TFLOP/s (FP6 has no faster path than FP8). A GEMM runs at the rate of its
wider operand, since both operands must be in one format class; this is why W4A16 is charged as FP16 and W8A4 as
8-bit. MX activations carry one 8-bit scale per 32 elements in $t_{\rm mem}$.

\paragraph{Closed form.} In every case $t_{\rm comp}$ exceeds $t_{\rm mem}$ by $3$--$14\times$ (\cref{tab:cost-math}),
so the max is the compute term. Let $\phi=(q/P_8)/(q/P_8+f/P_{16})$ be the share of an A8 evaluation spent in
quantized GEMMs. Since $P_{16}=P_8/2$ and $P_4=2P_8$,
\begin{equation}
\frac{t_{\rm FP16}}{t_{\rm A8}}=1+\phi,\qquad
\frac{t_{\rm MXFP6}}{t_{\rm A8}}=\frac{t_{\rm MXFP4,W8}}{t_{\rm A8}}=1,\qquad
\frac{t_{\rm MXFP4,W4}}{t_{\rm A8}}=1-\frac{\phi}{2}.
\end{equation}
The integer cost is $c_o=\mathrm{round}(4\,t_o/t_{\rm A8})$ and the step count is $K_o=\lfloor B/c_o\rfloor$ at
$B=40$. If all FLOPs were quantized ($\phi=1$), FP16 would cost 8 units and MXFP4 2. The FP16 attention FLOPs
($\phi\approx0.5$--$0.63$) pull these to 6--7 and 3.

\begin{table}[!t]
\centering\small
\caption{Cost-model arithmetic behind \cref{tab:costs} (B200, per CFG pair at the paper's resolution).
$q$: quantized GEMM FLOPs; $f$: FLOPs kept in FP16; $\phi$: quantized share of an A8 evaluation. The cost/A8 column
equals the closed form $1+\phi$, $1$, $1-\phi/2$ exactly. $^\dagger$SD2.1-base, DreamShaper-8 and RV-5.1 share the
SD1.5 UNet shape and give the same units ($\phi=0.632$--$0.633$).}
\label{tab:cost-math}
\resizebox{\linewidth}{!}{%
\begin{tabular}{@{}lllrrrrrrr@{}}
\toprule
 & Option & Weights/acts & \makecell{GEMM\\class} & \makecell{$P$\\(TFLOP/s)} & \makecell{$t_{\rm comp}$\\(ms)} & \makecell{$t_{\rm mem}$\\(ms)} & \makecell{cost /\\A8} & \makecell{$\times4$ $\to$\\units $c$} & \makecell{$K$\\$=\lfloor 40/c\rfloor$} \\
\midrule
\multicolumn{10}{@{}l}{\textit{PixArt-$\alpha$}: $q=8.562$ TFLOP, $f=4.457$ TFLOP per CFG pair, $\phi=0.490$} \\
 & FP16 & W4A16 & 16 & 2250 & 5.79 & 0.77 & 1.490 & 5.96 $\to$ \textbf{6} & 6 \\
 & A8 & W4A8 & 8 & 4500 & 3.88 & 0.40 & 1.000 & 4.00 $\to$ \textbf{4} & 10 \\
 & MXFP6 & W4A6 & 6 & 4500 & 3.88 & 0.32 & 1.000 & 4.00 $\to$ \textbf{4} & 10 \\
 & MXFP4 & W4A4 & 4 & 9000 & 2.93 & 0.23 & 0.755 & 3.02 $\to$ \textbf{3} & 13 \\
 & MXFP4 & W8A4 & 8 & 4500 & 3.88 & 0.27 & 1.000 & 4.00 $\to$ \textbf{4} & 10 \\
\midrule
\multicolumn{10}{@{}l}{\textit{SDXL}: $q=9.969$ TFLOP, $f=3.553$ TFLOP per CFG pair, $\phi=0.584$} \\
 & FP16 & W4A16 & 16 & 2250 & 6.01 & 0.66 & 1.584 & 6.34 $\to$ \textbf{6} & 6 \\
 & A8 & W4A8 & 8 & 4500 & 3.79 & 0.41 & 1.000 & 4.00 $\to$ \textbf{4} & 10 \\
 & MXFP6 & W4A6 & 6 & 4500 & 3.79 & 0.35 & 1.000 & 4.00 $\to$ \textbf{4} & 10 \\
 & MXFP4 & W4A4 & 4 & 9000 & 2.69 & 0.29 & 0.708 & 2.83 $\to$ \textbf{3} & 13 \\
 & MXFP4 & W8A4 & 8 & 4500 & 3.79 & 0.45 & 1.000 & 4.00 $\to$ \textbf{4} & 10 \\
\midrule
\multicolumn{10}{@{}l}{\textit{SD1.5$^\dagger$}: $q=1.246$ TFLOP, $f=0.361$ TFLOP per CFG pair, $\phi=0.633$} \\
 & FP16 & W4A16 & 16 & 2250 & 0.71 & 0.13 & 1.633 & 6.53 $\to$ \textbf{7} & 5 \\
 & A8 & W4A8 & 8 & 4500 & 0.44 & 0.09 & 1.000 & 4.00 $\to$ \textbf{4} & 10 \\
 & MXFP6 & W4A6 & 6 & 4500 & 0.44 & 0.08 & 1.000 & 4.00 $\to$ \textbf{4} & 10 \\
 & MXFP4 & W4A4 & 4 & 9000 & 0.30 & 0.07 & 0.683 & 2.73 $\to$ \textbf{3} & 13 \\
 & MXFP4 & W8A4 & 8 & 4500 & 0.44 & 0.13 & 1.000 & 4.00 $\to$ \textbf{4} & 10 \\
\bottomrule
\end{tabular}
}
\end{table}

\paragraph{Rounding.} The unit grid is coarse. SDXL FP16 is $6.34\to6$ (rounding in FP16's favour) and MXFP4
$2.83\to3$ (against MXFP4). The UNets' FP16 is $6.53\to7$ (against FP16). PixArt-$\alpha$ is within $0.04$ of an
integer for every option. A finer grid changes $K$ by at most one step in these cases.

\paragraph{Compute-bound, not memory-bound.} Because $t_{\rm comp}$ dominates, fewer weight bytes do not lower
the cost here: W4 and W8 give the same units for FP16, A8 and MXFP6, and only the GEMM rate class matters. Edge LLM
decoding is the opposite regime. There each token reads every weight once, $t_{\rm mem}$ dominates, and
entropy-coding the weights pays directly~\citep{sanyal2026entrollm,sanyal2026lazyweights,sanyal2026entromcu}.
A diffusion denoiser applies each weight to thousands of latent positions per call (4096 tokens for
PixArt-$\alpha$ at $1024^2$), so its bit-width pays only through the tensor-core rate.

\paragraph{Scope.} This is the cost fused kernels aim for. \Cref{tab:latency} measures what current INT8/FP8 kernels
deliver on Hopper and Blackwell. It mostly does not reach these ratios. The roofline also takes one maximum over
the whole evaluation. Since $\max(\sum_\ell a_\ell,\sum_\ell b_\ell)\le\sum_\ell\max(a_\ell,b_\ell)$ over layers $\ell$, it is
optimistic when some layers, such as elementwise operations, normalizations or unfused casts, are memory-bound;
the measured latencies include them.

\begin{table}[ht]
\centering\small
\caption{\textbf{Measured 8-bit/FP16 time ratios} (4 images, CFG batch 8; real INT8 \texttt{torch.\_int\_mm} and FP8
\texttt{torch.\_scaled\_mm} GEMMs; INT8 per-token activations and per-channel weights, FP8 per-tensor, both dynamic; torch 2.11). GEMM-only replays the
model's linear layers in isolation; end-to-end is one \texttt{torch.compile}d denoiser call. Below 1 means that 8-bit is
faster. The cost model assumes 0.67 (0.57 for SD1.5).}
\label{tab:latency}
\begin{tabular}{@{}llccccc@{}}
\toprule
 & & \multicolumn{2}{c}{GEMM-only} & \multicolumn{2}{c}{End-to-end (compiled)} & \\
\cmidrule(lr){3-4}\cmidrule(lr){5-6}
GPU & Backbone & INT8 & FP8 & INT8 & FP8 & model \\
\midrule
\multirow{3}{*}{H100 SXM} & PixArt-$\alpha$ & 1.17 & 0.63 & 1.29 & 0.98 & 0.67 \\
 & SDXL & 1.18 & 0.75 & 1.26 & 1.24 & 0.67 \\
 & SD1.5 & 1.19 & 0.92 & 1.26 & 1.13 & 0.57 \\
\midrule
\multirow{3}{*}{GH200} & PixArt-$\alpha$ & 1.10 & 0.69 & 1.29 & 0.97 & 0.67 \\
 & SDXL & 1.15 & 0.86 & 1.25 & 1.17 & 0.67 \\
 & SD1.5 & 1.01 & 1.06 & 1.23 & 1.25 & 0.57 \\
\midrule
\multirow{3}{*}{GB200} & PixArt-$\alpha$ & 0.74 & 0.65 & 1.29 & 1.21 & 0.67 \\
 & SDXL & 0.89 & 0.83 & 1.24 & 1.39 & 0.67 \\
 & SD1.5 & 1.04 & 1.26 & 0.77 & 1.15 & 0.57 \\
\bottomrule
\end{tabular}

\end{table}

\subsection{Experimental Design of the Schedule Experiments}
\label{app:design}
The schedule experiments (\cref{sec:sched}) share the following setup, which differs from the equal-cost map in
its weights and step counts.
\begin{itemize}[leftmargin=1.2em,itemsep=1pt]
\item \textbf{Backbones.} PixArt-$\alpha$ XL-2 1024~\citep{chen2023pixart} and SDXL base~\citep{podell2023sdxl},
both with Chameleon~\citep{sanyal2026chameleon} W8 post-training-quantized weights. The activation options are
\texttt{chameleon\_a8} (A8), MXFP6 and MXFP4 (emulated; \citealp{rouhani2023microscaling}), and FP.
\item \textbf{Sampler.} DDIM~\citep{song2021ddim} (deterministic) at $K\in\{10,16,20\}$ steps, with the
classifier-free guidance of each backbone.
\item \textbf{Prompts.} COCO captions. The \texttt{eval} pool uses indices 0--499 for the pilots and 500--999
for the confirmation. Schedules are chosen on disjoint \texttt{search} (12 prompts) and \texttt{validate}
(12 prompts) pools. Seeds are tied to prompts, so all arms are paired.
\item \textbf{Metrics.} FID and KID ($\times10^3$, primary, because FID is biased at $n=500$) against COCO
val2014 Inception features; also the CLIP score, PickScore and same-seed LPIPS to the FP image. CIs come from a
paired bootstrap over prompts (500 resamples, all arms of a cell resampled jointly).
\item \textbf{Design.} A ``2$\times$2'' cell for option $O$ at $K$ steps has four arms: Qf = $O$ on the
FP-chosen schedule; Qq = $O$ on its own schedule; Ff = FP on the FP-chosen schedule; Fq = FP on $O$'s schedule.
Uq and Uf are $O$ and FP on the uniform log-SNR grid. Contrasts: sched\_Q = Qq$-$Qf; sched\_FP = Fq$-$Ff;
interaction = (Qq$-$Fq)$-$(Qf$-$Ff); vs\_uniform = Qq$-$Uq; quantization gap on a schedule $S$:
gap$_S$ = $S$q$-$$S$f.
\end{itemize}

\subsection{Own Schedules for a Masked Diffusion Language Model}
\label{sec:exp-b}
\paragraph{Setup.} LLaDA-8B-Base~\citep{nie2025llada}; C4~\citep{raffel2020c4} English validation packed into blocks
of 1024 tokens, with 64 \texttt{select} and 64 \texttt{eval} blocks (a quick run; the full run planned 256+256);
32 mask rates. Options: FP, W4g128, A4-MX, A6-MX and 50\% magnitude pruning (\texttt{bos.perturb}). Masks are
seeded per (split, block, $\beta$), so all options see the same masks. The DP over the $C_o(\beta)$ tables
(\cref{thm:t18}) picks the linear, FP-optimal and own-optimal $K$-step schedules on \texttt{select}. The held-out
$K$-step bound is reported on \texttt{eval} in bits per token.

\paragraph{Forward tables.} \Cref{tab:route-b-fwd} gives the per-token cross-entropy (nats) on the select split.
The perturbations raise the loss almost uniformly in $\beta$.

\begin{table}[ht]
\centering\small
\caption{LLaDA-8B forward tables: per-token cross-entropy (nats) on the select split.}
\label{tab:route-b-fwd}
\begin{tabular}{@{}lcccc@{}}
\toprule
option & $\beta{=}.25$ & $.5$ & $.75$ & $1$ \\
\midrule
FP & 1.235 & 2.162 & 4.111 & 8.457 \\
W4g128 & 1.260 & 2.205 & 4.160 & 8.481 \\
A4-MX & 1.306 & 2.280 & 4.254 & 8.509 \\
A6-MX & 1.239 & 2.164 & 4.120 & 8.463 \\
prune0.5 & 1.561 & 2.688 & 4.757 & 8.573 \\
\bottomrule
\end{tabular}
\end{table}

\begin{table}[ht]
\centering\small
\caption{Masked diffusion language model, held-out bound (bits per token). regret$_{\rm FP}$ = (FP-optimal schedule)
$-$ (own schedule) for the perturbed model.}
\label{tab:route-b}
\begin{tabular}{@{}llcccc@{}}
\toprule
$K$ & option & linear & DP$_{\rm FP}$ & DP$_{\rm own}$ & regret$_{\rm FP}$ \\
\midrule
4 & W4g128 & 5.748 & 5.425 & 5.425 & 0 \\
4 & A4-MX & 5.824 & 5.522 & 5.522 & 0 \\
4 & prune0.5 & 6.271 & 6.052 & 6.052 & $+$0.0003 [$-$.061, $+$.061] \\
8 & prune0.5 & 5.427 & 5.310 & 5.313 & $-$0.0027 [$-$.041, $+$.035] \\
16 & prune0.5 & 5.021 & 4.981 & 4.986 & $-$0.0047 [$-$.031, $+$.021] \\
32 & all & \multicolumn{3}{c}{all three identical} & 0 \\
\bottomrule
\end{tabular}
\end{table}

\paragraph{Result.} The DP paths for W4g128, A4-MX and A6-MX are identical to the FP path at every $K$, and for
prune0.5 the regret is at most 0.005 bits per token with CIs containing 0 (\cref{tab:route-b}). This matches
\cref{thm:t18}(iii): with the slope ratio $\reff=f'_q/f'_\theta$ on the smoothed \texttt{select} table (polynomial
degree 5, as in the DP; $f'>0$ on the whole grid; \texttt{scripts/mdlm\_cv2.py}), $\mathrm{CV}^2(\sqrt{\reff})$ is
$4\times10^{-5}$, $3\times10^{-4}$ and $7\times10^{-3}$ (A6-MX: $2\times10^{-6}$). The usual
DP-versus-linear gain is present ($-0.30/-0.18/-0.06$ bits per token at $K=4/8/16$), but it is not specific to the
perturbation. Verdict: no-go for own schedules on masked language models.

\subsection{ELBO-DP Schedules on PixArt-\texorpdfstring{$\alpha$}{alpha} and SDXL}
\label{sec:exp-a1}
\paragraph{Setup.} A Watson-style ELBO DP from per-option forward tables (\cref{thm:t1}), each edge weighted by the
average over the step of $\omega(\lambda)=\mathrm{sigmoid}(b-2\lambda)$ with $b=2$ (the weighting
of~\citet{kingma2023understanding}, whose log-SNR is $2\lambda$). FP-chosen against own schedule for A8 and MXFP6; $K\in\{10,20\}$; 500 prompts (eval 0--499).

\begin{table}[ht]
\centering\small
\caption{ELBO-DP schedules ($b{=}2$) on PixArt-$\alpha$ W8, FID / KID$\times10^3$.}
\label{tab:a1}
\begin{tabular}{@{}lcccccc@{}}
\toprule
cell & Qf & Qq & Ff & Fq & Uq & Uf \\
\midrule
A8 $K$10 & 475/553 & 229/137 & 156/52 & 99/16 & 94/12 & 94/13 \\
MXFP6 $K$10 & 429/424 & 168/73 & 156/52 & 101/17 & 119/34 & 94/13 \\
A8 $K$20 & 341/270 & 94/11 & 102/16 & 89/10 & 90/11 & 90/11 \\
MXFP6 $K$20 & 154/60 & 124/36 & 102/16 & 89/10 & 103/21 & 90/11 \\
\bottomrule
\end{tabular}
\end{table}

\paragraph{Result} (\cref{tab:a1}). The interaction is large and negative (FID: $-189$ A8 $K$10, $-205$ MXFP6
$K$10, $-234$ A8 $K$20, $-18$ MXFP6 $K$20). The own schedule rescues the quantized model from the FP-ELBO
schedule, on which A8 produces pure noise at $K=10$. But every own-ELBO schedule loses to the uniform log-SNR
grid: vs\_uniform FID $+135$/$+50$ at $K=10$ (A8/MXFP6) and $+4$/$+21$ at $K=20$, all CIs excluding 0. The
FP-ELBO schedule is itself poor (Fq $<$ Ff). ELBO-optimal schedules are bad for sample quality, consistent with
the critique of~\citet{watson2021learning}. Verdict: no-go.

\paragraph{SDXL (pre-registered 2026-11-29, code-repository commit c7c9898).} \Cref{tab:t17} predicts that
re-tuning gains almost nothing on SDXL W8 (exact DP regret 1.008/1.000/1.091 for A8/MXFP6/MXFP4 at $K=10$). We
pre-registered the same $2\times2$ design with $b=2$ on fresh prompts (eval 6000--6499, $n=500$): A8 and MXFP4 at
$K=10$, where MXFP6's own path equals the FP path, and all three formats at $K=20$. The prediction holds iff no cell
shows a decisive own-schedule KID gain. It fails (\cref{tab:sdxl-own}): the own schedule wins in every cell, and
mostly for the quantized model (interaction $-52$ and $-235$ KID for A8 and MXFP4 at $K=10$). The FP-chosen
schedule steps from $t=999$ to 627 at $K=10$, and the own schedules shorten this first step, where the
quantization error concentrates and the weighted bound puts almost no mass. Verdict: the prediction is not
supported for sample quality.

\paragraph{Post hoc: against linear-$t$ (not pre-registered).} Decided after reading the result above
(\texttt{docs/posthoc\_sdxl\_own\_schedule.md}), we generated the hand-designed linear-$t$ schedule on the same
prompts. Neither ELBO schedule beats it: the own schedule is worse on KID by $+118$/$+44$ for A8/MXFP4 at $K=10$
and by $+19$/$+2.1$ at $K=20$, ties for MXFP6 at $K=20$ ($-0.6$ [$-2.0,+1.0$]), and is worse on PickScore in every
cell; FP16 on the FP-chosen ELBO schedule is also worse than on linear-$t$ ($+28$ KID at $K=10$). As on
PixArt-$\alpha$, re-tuning rescues the quantized model from a poor ELBO schedule but does not beat a fixed
hand-designed one.

\begin{table}[ht]
\centering\small
\caption{SDXL W8 ELBO-DP schedules ($b{=}2$), KID$\times10^3$, $n=500$ fresh prompts, 95\% paired-bootstrap CIs.
Qf/Qq: the option on the FP-chosen/own schedule; Ff/Fq: FP16 on the same two schedules. Linear-$t$ columns are
post hoc. MXFP6 at $K=10$ is omitted because its own path equals the FP path.}
\label{tab:sdxl-own}
\resizebox{\linewidth}{!}{%
\begin{tabular}{@{}lcccccccc@{}}
\toprule
cell & Qf & Qq & Ff & Fq & own$-$FP-chosen & interaction & linear-$t$ & own$-$linear-$t$ \\
\midrule
A8 $K$10 & 188.8 & 122.8 & 34.4 & 20.0 & $-65.9$ [$-74.9,-56.4$] & $-51.5$ [$-60.5,-42.3$] & 4.9 & $+118.0$ [$+106.6,+129.0$] \\
MXFP4 $K$10 & 320.1 & 62.2 & 34.4 & 11.9 & $-257.9$ [$-267.4,-247.3$] & $-235.4$ [$-245.7,-225.3$] & 18.7 & $+43.5$ [$+39.1,+49.0$] \\
A8 $K$20 & 45.8 & 24.1 & 8.8 & 7.4 & $-21.7$ [$-26.5,-17.3$] & $-20.3$ [$-25.1,-15.9$] & 5.4 & $+18.6$ [$+14.6,+23.6$] \\
MXFP6 $K$20 & 6.2 & 5.4 & 8.8 & 8.2 & $-0.8$ [$-1.4,-0.3$] & $-0.1$ [$-0.8,+0.6$] & 6.0 & $-0.6$ [$-2.0,+1.0$] \\
MXFP4 $K$20 & 53.3 & 15.0 & 8.8 & 7.3 & $-38.3$ [$-44.4,-33.2$] & $-36.7$ [$-43.3,-31.5$] & 12.9 & $+2.1$ [$+1.0,+3.4$] \\
\bottomrule
\end{tabular}}
\end{table}

\subsection{Trajectory-Matching DP Pilot}
\label{sec:exp-o1}
\paragraph{Method} (\texttt{scripts/oss\_dp.py}, after OSS, \citealp{pei2025oss}). The teacher is the FP model with a
dense DDIM trajectory (6 substeps per interval of a 32-point uniform log-SNR grid). For each student option
and each $k\le K_{\max}=20$, the DP keeps at every grid node the student state reached in exactly $k$ DDIM
jumps that is closest to the teacher state (mean squared latent $L_2$ over 12 search prompts). One student
evaluation at $(k{-}1,i)$ serves every jump $i\to j$, about $K_{\max}G$ evaluations per prompt. The cost
targets sample fidelity, not the ELBO. Unlike the ELBO DP of \cref{thm:t19}, whose edge costs are additive, this
pruning is approximate: the distance to the teacher at a node does not determine the best continuation, so a
discarded state can lead to a closer final sample, and the search is not guaranteed to find the schedule that is
optimal for its own cost.

\paragraph{Schedules found ($K=10$, tail).} FP: $\dots,569,396,164,$ clean. A8: $\dots,164,65,16$. MXFP6:
$\dots,272,47$. MXFP4: $\dots,214,33$. FP-chosen $K$10: [999, 935, 867, 793, 753, 711, 666, 569, 396, 164,
clean], so 8 of 10 steps are at $t\ge396$. Uniform log-SNR $K$10: [999, 886, 757, 603, 410, 202, 73, 22, 5, 0,
clean], so 5 of 10 are at $t\le73$. Held-out latent $L_2$, own against uniform at $K=10$: FP 0.161 vs 0.260; A8
0.281 vs 0.375; MXFP6 0.305 vs 0.424; MXFP4 0.727 vs 0.847.

\paragraph{Pre-registered result} (own DP beats the FP-chosen DP for the quantized model), KID:
A8 $K$10 sched\_Q $-1.41$ [$-2.01,-0.69$], but sched\_FP $-3.84$ and interaction $+2.43$, so the A8 schedule
helps FP more; MXFP6 $K$10 $+0.74$ [$+0.15,+1.36$], worse; MXFP4 $K$10 $-3.49$ [$-9.60,+2.09$] (it was $-6.12$ at
$n=262$); at $K=20$, A8 and MXFP6 $\approx0$ and MXFP4 $+5.01$ [$+0.69,+9.59$], worse. Verdict: no-go.

\paragraph{Post-hoc finding.} The quantization gap depends strongly on the schedule \emph{family}. MXFP6 $K$10:
gap$_{\rm uni}$ $+21.4$ KID against gap$_{\rm DP}$ $+5.7$, a difference of $-15.7$ [$-17.9,-13.8$] (FID gap
$+25\to+7$). MXFP4 $K$10: $146.2\to121.9$, $-24.3$ [$-31.5,-16.8$]; MXFP4 $K$20: $98.8\to91.9$, $-6.9$
[$-11.7,-1.8$]. MXFP6 $K$20: $9.3\to7.5$, $-1.9$ [$-2.6,-0.9$]. A8 $K$10: $-2.8$. The best schedule flips with
precision: MXFP6 KID goes from 33.9 (uniform) to 22.3 (DP), while FP goes from 12.6 to 16.6. A candidate mechanism
is that quantization damage concentrates and saturates at high noise (Q3 of the earlier bits-or-steps project,
\cref{sec:exp-bos}), so schedules that are dense at high noise protect the quantized model. LPIPS to FP (fraction
above 0.4) at $K$10: A8 Qf 0.124 / Qq 0.118; MXFP6 0.152 / 0.186; MXFP4 0.990 / 0.990. All MXFP4 cells are at
$n=500$ (refreshed 2026-11-24 from the earlier $n=262$ report; \texttt{results/chi\_report\_oss.json}). Across the
pilot, the DP schedule shrinks the quantization gap by 2--3$\times$ relative to the uniform log-SNR grid.

\subsection{Confirmation Run for the Trajectory DP}
\label{sec:exp-conf}
\paragraph{Pre-registration} (written 2026-11-21 before any image was generated). Fresh prompts (eval 500--999,
$n=500$). Three fixed schedules: \textbf{dp} = trajectory DP chosen with the FP model; \textbf{uni} = uniform
log-SNR; \textbf{lin} = linear in $t$, $t_k=999(1-k/K)$ (the DDIM default, a hand baseline that is dense at high
noise). Each cell (backbone, $K$, $O\in\{$MXFP6, MXFP4$\}$) has $O$ and FP on each schedule (6 arms). Primary
(PixArt-$\alpha$ $K$=10, both formats): confirmed iff (P1) gap$_{\rm dp}-$gap$_{\rm uni}<0$ and (P2)
dp$_q-$lin$_q<0$, both on KID with CIs excluding 0. P1 true but P2 false means ``use a schedule that is dense at
high noise; the DP is not needed''. Generality: the same rule on SDXL $K$=10. Trend ($K$=16): reported only.

\paragraph{DP schedules} (FP student, \texttt{--tag c}). PixArt-$\alpha$ $K$16: [999, 935, 867, 831, 793, 753, 711,
666, 619, 569, 515, 396, 272, 164, 90, 33, clean]. SDXL $K$16: [999, 965, 930, 892, 852, 810, 718, 558, 438, 317,
208, 123, 47, 10, 2, 0, clean]. Held-out $L_2$, dp against uni: PixArt-$\alpha$ $K$10 0.161 vs 0.260, $K$16 0.129
vs 0.155; SDXL $K$10 0.180 vs 0.301, $K$16 0.170 vs 0.240.

\begin{table*}[ht]
\centering\small
\caption{Confirmation run, KID$\times10^3$ (FID in parentheses), $n=500$ fresh prompts. Contrasts are KID with
95\% paired-bootstrap CIs. P1 = gap$_{\rm dp}-$gap$_{\rm uni}$; P2 = dp$_q-$lin$_q$.}
\label{tab:conf}
\resizebox{\textwidth}{!}{%
\begin{tabular}{@{}lcccccccc@{}}
\toprule
cell & dp$_q$ & uni$_q$ & lin$_q$ & dp$_f$ & uni$_f$ & lin$_f$ & P1 & P2 \\
\midrule
PixArt $K$10 MXFP6 & 22.6 (107) & 31.7 (118) & 23.1 (107) & 16.5 (99) & 13.0 (95) & 13.2 (94) &
$-12.5$ [$-14.6,-10.6$] & $-0.5$ [$-1.4,+0.4$] \\
PixArt $K$10 MXFP4 & 138.4 (240) & 152.3 (248) & 127.8 (232) & 16.5 & 13.0 & 13.2 &
$-17.4$ [$-24.5,-9.9$] & $+10.6$ [$+3.5,+16.8$] \\
SDXL $K$10 MXFP6 & 5.4 (83.5) & 5.7 (84.2) & 4.7 (82.6) & 6.6 (84.5) & 6.7 (84.8) & 5.6 (83.3) &
$-0.2$ [$-0.9,+0.6$] & $+0.7$ [$+0.2,+1.2$] \\
SDXL $K$10 MXFP4 & 19.3 (112) & 18.7 (110) & 18.5 (109) & 6.6 & 6.7 & 5.6 &
$+0.6$ [$-1.4,+2.7$] & $+0.8$ [$-0.8,+2.4$] \\
\midrule
PixArt $K$16 MXFP6 & 20.2 (102) & 22.3 (106) & 20.6 (103) & 12.7 (94) & 11.3 (91) & 12.5 (93) &
$-3.5$ [$-4.5,-2.6$] & $-0.3$ [$-1.1,+0.3$] \\
PixArt $K$16 MXFP4 & 112.6 (217) & 119.5 (223) & 119.0 (223) & 12.7 & 11.3 & 12.5 &
$-8.3$ [$-13.8,-2.9$] & $-6.4$ [$-11.8,-0.5$] \\
SDXL $K$16 MXFP6 & 5.1 (81.3) & 5.3 (82.4) & 4.8 (81.7) & 6.2 (82.7) & 5.9 (82.7) & 6.0 (83.0) &
$-0.4$ [$-1.3,+0.4$] & $+0.4$ [$-0.4,+1.0$] \\
SDXL $K$16 MXFP4 & 10.1 (95.6) & 9.6 (93.5) & 13.9 (102) & 6.2 & 5.9 & 6.0 &
$+0.2$ [$-0.8,+1.2$] & $-3.8$ [$-5.1,-2.6$] \\
\bottomrule
\end{tabular}}
\end{table*}

\paragraph{Result} (\cref{tab:conf}).
\begin{itemize}[leftmargin=1.2em,itemsep=1pt]
\item PixArt-$\alpha$ $K$10: P1 holds for both formats, so the pilot replicates on fresh prompts. P2 fails: MXFP6
ties, and for MXFP4 lin is better than dp. On FP, linear-$t$ costs nothing relative to uniform
($+0.19$ [$-0.46,+0.85$]), while dp costs FP $+3.5$ [$+2.6,+4.3$].
\item SDXL $K$10: P1 fails; the gap does not depend on the schedule. Linear-$t$ is best for FP and for both
formats. MXFP6 is slightly \emph{better} than FP on every schedule (gap $\approx-1$ KID, CI excludes 0), a
direction consistent with case (iii) of \cref{thm:t2} ($Q<0$: a perturbation can help).
\item PixArt-$\alpha$ $K$16 (trend only): for MXFP4, dp beats both lin and uni; MXFP6 ties lin.
\item SDXL $K$16 (trend only; arms completed and evaluated 2026-11-24): P1 fails again (the gap does not depend on
the schedule for either format). For MXFP4, dp beats lin ($-3.8$ [$-5.1,-2.6$]) but ties uni; MXFP6 ties on
every contrast. As at $K$10, MXFP6 has lower KID than FP on every schedule (point estimates).
\end{itemize}
Verdict: not confirmed as a DP contribution. The robust finding is narrower: on PixArt-$\alpha$, the uniform
log-SNR grid inflates the quantization gap at few steps, and the standard linear-$t$ spacing does not.

\subsection{Joint Time--Precision DP}
\label{sec:exp-joint}
\paragraph{Method} (\texttt{scripts/joint\_dp.py}, started 2026-11-22). The DP state is (node, spent), with
Pareto-pruned expansion; one evaluation per (state, option) serves every jump, and the cost is the trajectory
distance to the dense FP teacher (as in \cref{sec:exp-o1}); like that search, it keeps only the state closest to
the teacher per (node, spent) and is therefore approximate. B200 roofline costs (operand rule $\max(w,a)$) for
PixArt-$\alpha$ W4 in A8 units are FP16 1.49, MXFP6 1.00 and MXFP4 0.755, or 6/4/3 integer units at resolution 4
(\cref{app:cost}). A8 is dominated by MXFP6 (same cost, lower error) and left out. With W8 weights all MX options
cost 1.0, so there is no trade; hence W4. Budgets are 28/40/60 units (40 is ten MXFP6 steps). Search pool 8 prompts,
validation pool 12, grid $G=32$. Prior art is discussed in \cref{app:related}.

\begin{figure}[ht]
\centering
\includegraphics[width=0.86\linewidth]{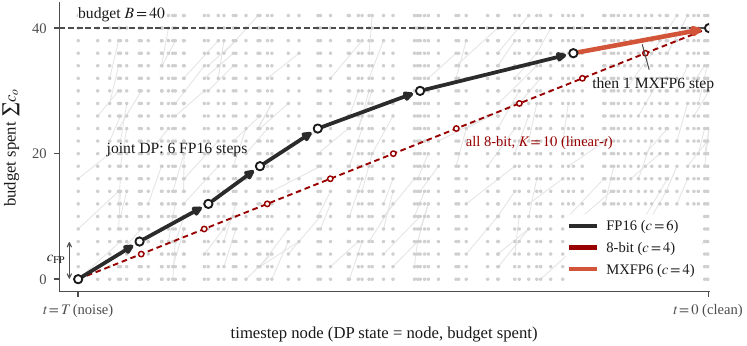}
\caption{\textbf{Joint step-and-precision allocation as a DP} over (node, budget spent). Edges jump forward in
$t$ and pay their option's cost; the path must stay under the budget. At PixArt-$\alpha$ $B=40$ the DP picks six
FP16 steps then one MXFP6 step, and ties plain FP16 on linear-$t$ (\cref{tab:joint}).}
\label{fig:concept-dp}
\end{figure}

\paragraph{Baselines at each budget.} A single option on linear-$t$ with the largest $K$ that fits
(\texttt{lin\_o}); FP for the first $m$ steps then MXFP4, with $m$ tuned on the search prompts (\texttt{linfp}, a
heuristic in the style of TMPDiff and DiffPro); and a time-only DP per single option (\texttt{dpT\_o}).

\paragraph{Pre-registration (2026-11-22, before any image).} Eval prompts 1000--1499 (fresh), $n=500$, KID primary.
For each budget, generate \texttt{joint} plus the two baselines with the lowest held-out trajectory $L_2$, plus
\texttt{lin\_mxfp6} (the default deployment). Primary: PixArt-$\alpha$ W4, $B=40$. Confirmed iff \texttt{joint}
beats every generated baseline on KID with the 95\% CI excluding 0. Generality: SDXL W4, $B=40$, same rule.
Budgets 28 and 60 (PixArt-$\alpha$): reported, with no decision attached. Structural check of \cref{thm:t19c}: FP
steps should sit where $r_o$ and $u$ are both large (high noise on PixArt-$\alpha$).

\paragraph{Results (2026-11-22, prompts 1000--1499, $n=500$; \texttt{results/joint\_report.json}).}
The primary cell, PixArt-$\alpha$ $B=40$, is confirmed: joint beats every generated baseline on KID, with CIs
excluding 0. The generality cell, SDXL $B=40$, is not confirmed: joint loses to single-format MXFP6.
\Cref{tab:joint} reports KID$\times10^3$ (lower is better) and the contrast joint $-$ baseline with a paired
bootstrap 95\% CI (500 resamples).
\begin{table}[ht]
\centering\small
\caption{Joint time--precision DP against pre-registered baselines (W4, B200 costs FP16/MXFP6/MXFP4 = 6/4/3 units).}
\label{tab:joint}
\resizebox{\columnwidth}{!}{%
\begin{tabular}{llrrl}
\toprule
Cell & Baseline & KID base & joint$-$base & Held-out $L_2$ (joint / base)\\
\midrule
PixArt $B{=}40$ (joint 14.41) & lin\_mxfp6 & 21.68 & $-7.27$ [$-8.49,-6.10$] & 0.232 / 0.477\\
 & dpT\_fp & 16.61 & $-2.19$ [$-3.00,-1.43$] & 0.232 / 0.306\\
 & linfp ($m{=}6$) & 24.42 & $-10.01$ [$-12.40,-8.17$] & 0.232 / 0.408\\
\midrule
SDXL $B{=}40$ (joint 6.66) & lin\_mxfp6 & 5.24 & $+1.43$ [$+0.55,+2.20$] & 0.217 / 0.297\\
 & dpT\_mxfp6 & 5.81 & $+0.85$ [$+0.11,+1.57$] & 0.217 / 0.254\\
 & dpT\_fp & 9.27 & $-2.61$ [$-3.68,-1.52$] & 0.217 / 0.259\\
\midrule
PixArt $B{=}28$ (joint 20.17) & lin\_mxfp6 & 25.56 & $-5.39$ [$-7.21,-3.65$] & 0.332 / 0.576\\
 & dpT\_fp & 27.00 & $-6.83$ [$-8.33,-5.64$] & 0.332 / 0.437\\
 & dpT\_mxfp6 & 23.34 & $-3.17$ [$-4.42,-1.75$] & 0.332 / 0.465\\
\midrule
PixArt $B{=}60$ (joint 13.15) & lin\_mxfp6 & 18.59 & $-5.44$ [$-6.25,-4.25$] & 0.200 / 0.419\\
 & dpT\_fp & 16.76 & $-3.61$ [$-4.33,-2.71$] & 0.200 / 0.204\\
 & lin\_fp & 12.31 & $+0.84$ [$+0.23,+1.49$] & 0.200 / 0.209\\
\bottomrule
\end{tabular}}
\end{table}

\paragraph{Secondary metrics.} PixArt-$\alpha$ $B=40$: FID agrees (joint 98.6 against 100.5/106.3/117.0, all CIs
exclude 0); PickScore favours joint over all three (for example $+0.057$ [$+0.019,+0.093$] against dpT\_fp); CLIP
ties dpT\_fp. SDXL $B=40$: FID and PickScore also favour single-format MXFP6 over joint; CLIP favours joint.

\paragraph{Plans chosen} (search pool, 8 prompts). PixArt-$\alpha$ $B=40$: $t=[999,902,793,711,619,457,214]$, six
FP steps then one MXFP6 (7 steps against 10 for lin\_mxfp6). $B=28$: four FP then one MXFP6. $B=60$: FP early,
MXFP6 at $t\le569$. SDXL $B=40$: $t=[999,965,930,852,766,668,438,123]$, four FP then four MXFP6. MXFP4 is never
chosen at any budget on either backbone. The structural prediction of \cref{thm:t19c} holds: FP sits at high noise,
the cheaper option at low noise.

\paragraph{Reading.}
\begin{itemize}[leftmargin=1.2em,itemsep=1pt]
\item The PixArt-$\alpha$ win is not simply ``use FP'': joint beats the time-only FP DP at every PixArt-$\alpha$
budget ($-2.2$ to $-6.8$ KID), and beats the tuned FP-first/MXFP4 heuristic by $-10.0$.
\item But a plain FP linear-$t$ schedule (lin\_fp) beats joint at $B=60$, and lin\_fp at $B=40$ was not
generated (held-out $L_2$ 0.411 ranked it out). The trajectory-$L_2$ selection rule mis-ranks lin\_fp
against joint at $B=60$ (0.209 vs 0.200, KID reversed), so the PixArt-$\alpha$ $B=40$ confirmation is conditional
on the pre-registered arm set.
\item \textbf{Post-hoc robustness (2026-11-22, not pre-registered;} \texttt{results/joint\_report\_robust.json}).
PixArt-$\alpha$ $B=40$, same prompts, adding the two baselines that held-out $L_2$ ranked out. KID: lin\_fp 15.20,
dpT\_mxfp6 20.20 (joint 14.41). joint$-$lin\_fp $=-0.79$ [$-1.55,+0.02$] KID, $+0.84$ [$-1.43,+2.83$] FID,
$+0.02$ CLIP, $+0.036$ [$-0.015,+0.088$] PickScore: no detectable difference. joint$-$dpT\_mxfp6 $=-5.78$
[$-6.72,-4.78$] KID. Against \emph{all} baselines the joint DP therefore does not win: plain FP16 on linear-$t$ with
$K=6$ matches it at equal B200 cost. The PixArt-$\alpha$ gain over the default deployment (lin\_mxfp6) comes from
spending the budget on fewer FP steps, which a one-line rule also achieves; the per-step precision search adds
nothing measurable here. With $B=60$ (lin\_fp better) and SDXL (MXFP6 better), the overall verdict is that the
joint DP is not supported as a contribution; the robust finding is that under W4 on PixArt-$\alpha$, fewer FP16
steps beat more MXFP6/MXFP4 steps at equal cost, a bits-or-steps statement.
\item SDXL: the MXFP6 quantization damage is small (confirmation run: KID gap below 1 at $K=10$), so spending
budget on FP steps buys less than extra MXFP6 steps; the trajectory objective still prefers FP (lower $L_2$),
again a mismatch between the proxy and the metric. This is consistent with \cref{thm:t19c} if SDXL's
$r_{\rm mxfp6}-1$ is small.
\end{itemize}

\subsection{Sampling-Free Predictor Study and Equal-Cost Records}
\label{sec:exp-predA}
\paragraph{Question.} At equal B200 cost, does a quantized activation option $o$ at more steps beat FP16 at fewer
steps, and can the forward tables (no sampling) predict which? The motivation was the joint-DP finding that at
$B=40$ PixArt-$\alpha$ W4 prefers six FP16 steps over ten MXFP6 steps ($-6.5$ KID), while SDXL W4 prefers MXFP6
(\cref{sec:exp-joint}).

\paragraph{Pre-registration} (code-repository commit 3369919, written 2026-11-23 before any predictor value was
computed). Cases: $\{$PixArt-$\alpha$, SDXL$\}\times\{$W4, W8$\}\times o\in\{$A8, MXFP6, MXFP4$\}$, 12 in all.
Budget 40 units: FP16 costs 6 units at every $W$ ($K=6$); A8 and MXFP6 cost 4 ($K=10$); MXFP4 costs 3 at W4
($K=13$) and 4 at W8 ($K=10$). All arms on linear-$t$, prompts 1000--1499, $n=500$. Outcome
$\Delta\mathrm{KID}_o=\mathrm{KID}(o,K_o)-\mathrm{KID}(\mathrm{FP16},6)$ with a paired bootstrap CI.
\begin{itemize}[leftmargin=1.2em,itemsep=1pt]
\item \textbf{P1 (primary):} $\Delta J_o$, the exact strided ELBO (\cref{thm:t1}) of each linear-$t$ schedule on the
forward-table $D_\epsilon$ of that option. Predict ``$o$ beats FP'' iff $\Delta J_o<0$.
\item \textbf{P2:} the same with sigmoid weighting, $b=2$. \textbf{P3:} held-out trajectory $L_2$ to a dense FP
teacher (12 prompts; needs a few rollouts, not image sampling at scale).
\item \textbf{Step 1 (sanity, not evidence):} the two known W4 MXFP6 outcomes (PixArt-$\alpha$: FP wins; SDXL: MXFP6
wins). A predictor that misorders them is killed. If P1 is killed and P2 survives, P2 continues, labelled post hoc.
\item \textbf{Step 2 (evidence):} the other 10 cases. A decisive case has a CI that excludes 0. Success iff at
least 6 decisive cases and at least 80\% of them have the predicted sign; otherwise the predictor study fails and
the material folds into a descriptive map.
\item Caveats fixed in advance: the tables use the conditional output without CFG, and there are only two
backbones. New backbones only if step 2 succeeds.
\end{itemize}

\paragraph{Step 1 result (2026-11-23): P1 and P2 killed.} Both predict that the quantized option at more steps
wins in all 12 cases ($\Delta J/J$ from $-0.38$ to $-0.81$), which misorders PixArt-$\alpha$ W4 MXFP6 (FP wins by 6.5
KID). Cause: the quantization damage sits at the noisiest step ($D_\epsilon$ ratio MXFP6/FP at $t=999$:
PixArt-$\alpha$ $13.5\times$, SDXL $1.025\times$), where both weightings put almost no mass, so the ELBO
difference is dominated by the discretization term. This is the lesson of the ELBO-DP test again: the ELBO does not
see what sample quality sees.

\paragraph{Post-hoc P4} (defined after step 1, frozen before any step-2 outcome): a heuristic version of the
tight-budget rule of \cref{cor:t19}, FP wins iff $c_o\,r_o(t_{\max})>c_{\rm fp}$, with the raw ratio at the noisiest
grid point in place of the slope-corrected $\reff_o$ (\cref{sec:proofs-t17}). It orders the two known
cases correctly and predicts FP for all six PixArt-$\alpha$ cases and the option for SDXL, except W8 MXFP4 (score
1.25). SDXL W4 MXFP4 sits near the threshold (0.96). P4 agrees with ``backbone identity'' in 11 of 12 cases, so
step 2 on these two backbones cannot discriminate it; that needs more backbones. We then paused the study to
decide how to proceed.

\paragraph{More backbones (2026-11-23).} We chose to add backbones. SD1.5, SD2.1-base, DreamShaper-8 and
Realistic-Vision-5.1 were calibrated with Chameleon (W4/W8, 128 prompts) and given forward tables. At $B=40$ their
FP16 arm gets $K=5$. P4 was frozen for these 24 cases before any generation. It predicts the option in all 24
(scores $0.58$--$0.91$, $r_o(t_{\max})=1.01$--$1.62$), as do the dead P1 and P2. These cases can therefore falsify
P4 but cannot separate it from P1/P2 or from the rule ``UNet implies option''.

\paragraph{Step 2 result (2026-11-24): the predictor study fails.} All 12 PixArt-$\alpha$/SDXL cases are decisive
($n=500$, KID CI excludes 0); \cref{tab:predA-step2} lists dKID $=$ KID(option) $-$ KID(FP16 $K=6$). P1/P2 get
6/12 right. P4 gets 9/12 (75\%, below the 80\% bar). It is wrong on PixArt-$\alpha$ A8, which wins at W4 and W8
although its $t{=}999$ ratio ($13.8\times$) matches MXFP6's, and on SDXL W4 MXFP4, which loses at a score of
$0.96$. The forward-table error at the noisiest step does not predict sample quality for Chameleon A8, whose
activation look-up table is calibrated per timestep. By the pre-registered rule we moved to a descriptive map. Pattern (post hoc): MXFP4 never pays at $B=40$; A8 always pays (4/4); MXFP6 pays
only on SDXL. The SD-family arms were generated as descriptive data for the map.

\begin{table}[ht]
\centering\small
\caption{Predictor study, step 2: dKID $=$ KID(option) $-$ KID(FP16 $K=6$) on PixArt-$\alpha$ and SDXL at $B=40$;
all 12 cases are decisive.}
\label{tab:predA-step2}
\begin{tabular}{lrrr}
\toprule
 & A8 ($K=10$) & MXFP6 ($K=10$) & MXFP4 ($K=13$ W4 / $10$ W8) \\
\midrule
PixArt W4 & $-5.11$ & $+6.48$ & $+111.3$ \\
PixArt W8 & $-3.94$ & $+8.76$ & $+119.3$ \\
SDXL W4 & $-2.30$ & $-1.82$ & $+11.76$ \\
SDXL W8 & $-2.73$ & $-1.91$ & $+12.51$ \\
\bottomrule
\end{tabular}
\end{table}

\paragraph{SD-family held-out result (2026-11-24).} The 24 SD-family cases ($K_{\rm fp}=5$, $B=40$) were generated
(\texttt{results/bvs\_report\_sd.json}). FP16 KID: SD1.5 8.12,
SD2.1-base 9.42, DreamShaper-8 10.66, Realistic-Vision-5.1 9.27. \Cref{tab:predA-sd} gives dKID
($^\ast$ = CI excludes 0). Frozen pattern: H1 (A8 wins) 8/8 decisive correct, confirmed. H3 (MXFP6 wins on UNets)
7/7, confirmed. H2 (MXFP4 loses) 3/4 (DreamShaper W4 MXFP4 wins), not confirmed. Pooled 18/19, confirmed. P4 scores
16/19 (84\%), a nominal success. But P4 predicted the option in all 24 cases, so it is the trivial rule ``UNet
implies option'' and carries no extra information. All three misses are MXFP4, which is near break-even on these
UNets ($|{\rm dKID}|\le3.3$), unlike PixArt-$\alpha$ ($+111$) and SDXL ($+12$).

\begin{table}[ht]
\centering\small
\caption{SD-family held-out cases at $B=40$ ($K_{\rm fp}=5$): dKID, with $^\ast$ marking a CI that excludes 0.}
\label{tab:predA-sd}
\begin{tabular}{lrrrrrr}
\toprule
 & A8 W4 & A8 W8 & MXFP6 W4 & MXFP6 W8 & MXFP4 W4 & MXFP4 W8 \\
\midrule
SD1.5 & $-4.07^\ast$ & $-3.67^\ast$ & $-3.14^\ast$ & $-2.80^\ast$ & $+3.26^\ast$ & $+1.79^\ast$ \\
SD2.1-base & $-3.92^\ast$ & $-3.64^\ast$ & $-3.52^\ast$ & $-3.36^\ast$ & $+1.14$ & $+2.55^\ast$ \\
DreamShaper-8 & $-5.09^\ast$ & $-5.33^\ast$ & $-4.06^\ast$ & $-3.30^\ast$ & $-1.40^\ast$ & $-0.84$ \\
RV-5.1 & $-2.84^\ast$ & $-2.50^\ast$ & $-1.86^\ast$ & $-1.45$ & $+0.30$ & $+0.86$ \\
\bottomrule
\end{tabular}
\end{table}

\begin{table}[ht]
\centering\small
\caption{Pre-registered predictors against observed equal-cost winners ($B=40$, KID). P1: exact strided ELBO
(\cref{thm:t1}) of each linear-$t$ schedule; P2 (sigmoid-weighted, not shown) makes the same calls as P1. P4 (post
hoc, frozen before step 2): FP16 wins iff $c_o\,r_o(t_{\max})>c_{\rm fp}$. P1 gets 6/12 on PixArt-$\alpha$/SDXL,
P4 9/12; on the UNets P4 predicted the option in all 24 cases and is therefore uninformative.}
\label{tab:predictors}
\resizebox{\linewidth}{!}{
\begin{tabular}{@{}lll rl rrl l@{}}
\toprule
Backbone & $W$ & Option & $\Delta J/J$ (P1) & P1 & $r_o(t_{\max})$ & P4 score & P4 & Observed \\
\midrule
PixArt-$\alpha$ & W4 & A8 (Chameleon) & $-$0.47 & o \checkmark & 13.80 & 9.20 & FP $\times$ & o \\
PixArt-$\alpha$ & W4 & MXFP6 & $-$0.48 & o $\times$ & 13.52 & 9.01 & FP \checkmark & FP \\
PixArt-$\alpha$ & W4 & MXFP4 & $-$0.56 & o $\times$ & 357.74 & 178.87 & FP \checkmark & FP \\
PixArt-$\alpha$ & W8 & A8 (Chameleon) & $-$0.47 & o \checkmark & 11.10 & 7.40 & FP $\times$ & o \\
PixArt-$\alpha$ & W8 & MXFP6 & $-$0.48 & o $\times$ & 11.75 & 7.83 & FP \checkmark & FP \\
PixArt-$\alpha$ & W8 & MXFP4 & $-$0.38 & o $\times$ & 333.28 & 222.18 & FP \checkmark & FP \\
SDXL & W4 & A8 (Chameleon) & $-$0.50 & o \checkmark & 1.18 & 0.79 & o \checkmark & o \\
SDXL & W4 & MXFP6 & $-$0.51 & o \checkmark & 1.02 & 0.68 & o \checkmark & o \\
SDXL & W4 & MXFP4 & $-$0.65 & o $\times$ & 1.92 & 0.96 & o $\times$ & FP \\
SDXL & W8 & A8 (Chameleon) & $-$0.51 & o \checkmark & 1.18 & 0.78 & o \checkmark & o \\
SDXL & W8 & MXFP6 & $-$0.51 & o \checkmark & 1.01 & 0.67 & o \checkmark & o \\
SDXL & W8 & MXFP4 & $-$0.49 & o $\times$ & 1.87 & 1.25 & FP \checkmark & FP \\
SD1.5 & W4 & A8 (Chameleon) & $-$0.47 & o \checkmark & 1.11 & 0.64 & o \checkmark & o \\
SD1.5 & W4 & MXFP6 & $-$0.47 & o \checkmark & 1.04 & 0.60 & o \checkmark & o \\
SD1.5 & W4 & MXFP4 & $-$0.56 & o $\times$ & 1.46 & 0.63 & o $\times$ & FP \\
SD1.5 & W8 & A8 (Chameleon) & $-$0.47 & o \checkmark & 1.09 & 0.62 & o \checkmark & o \\
SD1.5 & W8 & MXFP6 & $-$0.48 & o \checkmark & 1.02 & 0.58 & o \checkmark & o \\
SD1.5 & W8 & MXFP4 & $-$0.45 & o $\times$ & 1.46 & 0.84 & o $\times$ & FP \\
SD2.1-base & W4 & A8 (Chameleon) & $-$0.47 & o \checkmark & 1.09 & 0.63 & o \checkmark & o \\
SD2.1-base & W4 & MXFP6 & $-$0.47 & o \checkmark & 1.04 & 0.60 & o \checkmark & o \\
SD2.1-base & W4 & MXFP4 & $-$0.56 & o -- & 1.59 & 0.68 & o -- & tie \\
SD2.1-base & W8 & A8 (Chameleon) & $-$0.47 & o \checkmark & 1.08 & 0.61 & o \checkmark & o \\
SD2.1-base & W8 & MXFP6 & $-$0.48 & o \checkmark & 1.03 & 0.59 & o \checkmark & o \\
SD2.1-base & W8 & MXFP4 & $-$0.45 & o $\times$ & 1.52 & 0.87 & o $\times$ & FP \\
DreamShaper-8 & W4 & A8 (Chameleon) & $-$0.47 & o \checkmark & 1.12 & 0.64 & o \checkmark & o \\
DreamShaper-8 & W4 & MXFP6 & $-$0.47 & o \checkmark & 1.06 & 0.61 & o \checkmark & o \\
DreamShaper-8 & W4 & MXFP4 & $-$0.56 & o \checkmark & 1.54 & 0.66 & o \checkmark & o \\
DreamShaper-8 & W8 & A8 (Chameleon) & $-$0.48 & o \checkmark & 1.08 & 0.62 & o \checkmark & o \\
DreamShaper-8 & W8 & MXFP6 & $-$0.48 & o \checkmark & 1.02 & 0.58 & o \checkmark & o \\
DreamShaper-8 & W8 & MXFP4 & $-$0.46 & o -- & 1.49 & 0.85 & o -- & tie \\
RV-5.1 & W4 & A8 (Chameleon) & $-$0.47 & o \checkmark & 1.06 & 0.61 & o \checkmark & o \\
RV-5.1 & W4 & MXFP6 & $-$0.47 & o \checkmark & 1.06 & 0.60 & o \checkmark & o \\
RV-5.1 & W4 & MXFP4 & $-$0.56 & o -- & 1.62 & 0.69 & o -- & tie \\
RV-5.1 & W8 & A8 (Chameleon) & $-$0.48 & o \checkmark & 1.07 & 0.61 & o \checkmark & o \\
RV-5.1 & W8 & MXFP6 & $-$0.48 & o -- & 1.01 & 0.58 & o -- & tie \\
RV-5.1 & W8 & MXFP4 & $-$0.46 & o -- & 1.59 & 0.91 & o -- & tie \\
\bottomrule
\end{tabular}
}
\end{table}

\begin{figure}[ht]
\centering
\includegraphics[width=\linewidth]{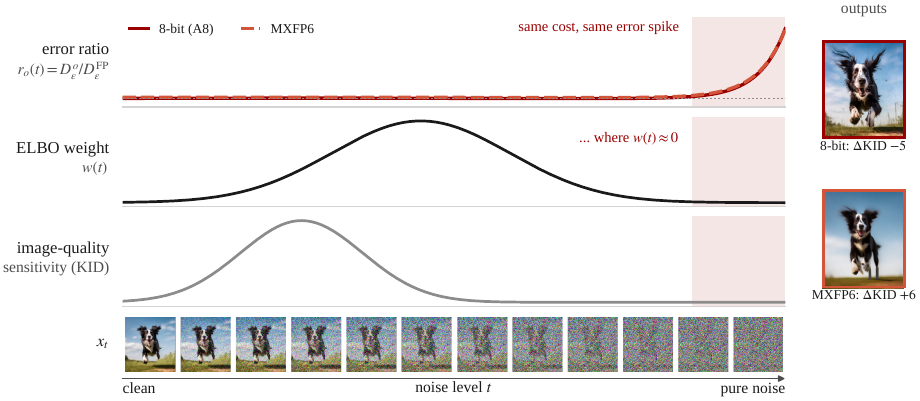}
\caption{\textbf{Why the predictors fail (schematic).} The quantization error concentrates where the ELBO
weighting has no mass, and two options with the same error spike end up with different image quality: on
PixArt-$\alpha$ W4, A8 and MXFP6 both cost 4 units and both reach $r_o(t_{\max})\approx13.8$
(\cref{fig:error-ratio}), yet A8 wins on KID and MXFP6 loses. Top-row curves are stylized; the $x_t$ strip is a real
sample noised with the model's schedule.}
\label{fig:concept-pred}
\end{figure}

\begin{figure}[ht]
\centering
\includegraphics[width=\linewidth]{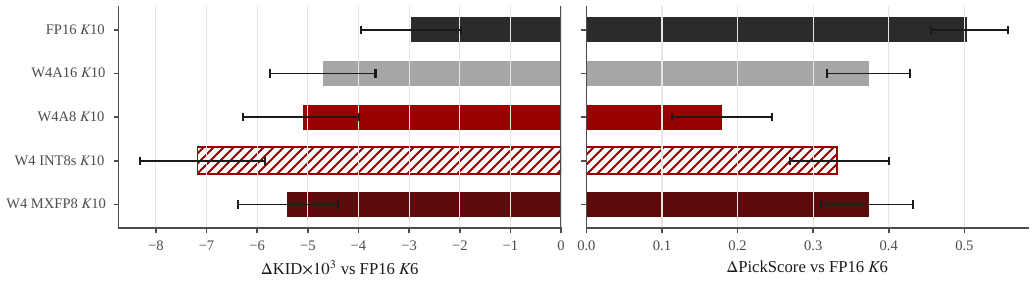}
\caption{\textbf{KID rewards a quantization-induced style shift} (PixArt-$\alpha$, all arms against FP16 with $K=6$).
FP16 at $K=10$ (cost 60, not equal-cost) gives the best images on PickScore but not on KID; W4 weights and then
8-bit activations move the images towards an illustrated style that KID prefers. The equal-cost winner (8-bit over
FP16 at $K=6$) is the same under both metrics.}
\label{fig:confound}
\end{figure}

\paragraph{Confound check (2026-11-24).} On PixArt-$\alpha$ seed 1001, both 8-bit arms ($K=10$) took on a flat,
illustrated style that FP16 $K=6$ did not have (\cref{fig:style}). Two diagnostic arms at $K=10$: full FP16 (cost 60, not equal-cost) and W4
weights with FP16 activations. FP16 $K=10$ keeps the FP16 style, so the shift comes from quantization (W4 weights,
more with 8-bit activations), not from the extra steps. KID rewards this shift: it ranks every 8-bit arm at $K=10$
above FP16 at $K=10$ (A8 10.1, MXFP8 9.8, static INT8 8.0 against 12.2), but PickScore ranks them in the opposite
order (FP16 $K=10$ $+0.51$ over FP16 $K=6$; 8-bit $+0.18$ to $+0.38$). Of A8's KID gain of $-5.1$, the steps account
for about $-3.0$, the W4 weights $-1.8$ and the A8 activations $-0.4$ (\cref{tab:confound,fig:confound}). The equal-cost
\emph{winner} is unchanged under PickScore: every 8-bit arm still beats FP16 $K=6$ (CI excludes 0), and MXFP6/MXFP4
still lose on PixArt-$\alpha$. On SDXL W4, PickScore agrees in sign with KID for all options (A8 $+0.15$, static INT8
$+0.59$, MXFP6 $+0.62$, MXFP4 $-0.42$). PickScore therefore becomes co-primary, and KID magnitudes carry this caveat.

\begin{table}[ht]
\centering\small
\caption{Confound check (diagnostic arms, not equal-cost). Of A8's KID gain ($-5.1$), about $-3.0$ comes from the
extra steps, $-1.8$ from the W4 weights and $-0.4$ from the A8 activations.}
\label{tab:confound}
\resizebox{\linewidth}{!}{
\begin{tabular}{@{}lr r ll@{}}
\toprule
Arm (PixArt-$\alpha$) & Cost & KID & $\Delta$KID vs FP16 $K{=}6$ & $\Delta$PickScore vs FP16 $K{=}6$ \\
\midrule
FP16, $K{=}6$ (reference) & 36 & 15.20 & -- & -- \\
FP16, $K{=}10$ & 60 & 12.23 & $-$2.98 [$-$3.95, $-$1.98] & $+$0.505 [$+$0.456, $+$0.557] \\
W4A16, $K{=}10$ & -- & 10.47 & $-$4.73 [$-$5.75, $-$3.66] & $+$0.375 [$+$0.318, $+$0.428] \\
W4A8 (Chameleon), $K{=}10$ & 40 & 10.10 & $-$5.11 [$-$6.28, $-$3.98] & $+$0.181 [$+$0.114, $+$0.245] \\
W4 INT8 static, $K{=}10$ & 40 & 8.03 & $-$7.18 [$-$8.32, $-$5.84] & $+$0.332 [$+$0.269, $+$0.400] \\
W4 MXFP8, $K{=}10$ & 40 & 9.78 & $-$5.42 [$-$6.38, $-$4.40] & $+$0.375 [$+$0.310, $+$0.432] \\
\bottomrule
\end{tabular}
}
\end{table}

\paragraph{DPM-Solver++ (H7, 2026-11-24).} DPM-Solver++(2M) with the same $K$ and schedules: PixArt-$\alpha$ W4 A8
$-6.44$ (wins), MXFP4 $+110$ (loses); SDXL W4 A8 $+0.21$ (tie), MXFP4 $+11.1$ (loses). H7 holds (no decisive case
against). The SDXL A8 gain under DDIM ($-2.3$) disappears because the stronger solver helps few-step FP16 most
(FP16 $K=6$ KID 5.36 against 7.06 with DDIM).

\begin{table}[ht]
\centering\small
\caption{\textbf{Second solver (H7, pre-registered).} DPM-Solver++(2M)~\citep{lu2022dpmsolverpp}, same $K$ and
schedule, W4, $B=40$. The signs never flip (H7 holds); the stronger solver helps few-step FP16 most (SDXL FP16 KID
$7.06\to5.36$), which erases SDXL's A8 margin (tie).}
\label{tab:solver}
\resizebox{\linewidth}{!}{
\begin{tabular}{@{}ll rl rll@{}}
\toprule
 & & \multicolumn{2}{c}{DDIM} & \multicolumn{3}{c}{DPM-Solver++(2M)} \\
\cmidrule(lr){3-4}\cmidrule(lr){5-7}
Backbone & Option & FP16 KID & $\Delta$KID [95\% CI] & FP16 KID & $\Delta$KID [95\% CI] & $\Delta$Pick \\
\midrule
PixArt-$\alpha$ & A8 (Chameleon) & 15.20 & $-$5.11 [$-$6.28, $-$3.98] & 14.54 & $-$6.44 [$-$7.60, $-$5.29] & $+$0.27$^\ast$ \\
 & MXFP4 & 15.20 & $+$111.25 [$+$105.27, $+$116.85] & 14.54 & $+$110.18 [$+$103.70, $+$116.45] & $-$2.98$^\ast$ \\
SDXL & A8 (Chameleon) & 7.06 & $-$2.30 [$-$3.23, $-$1.39] & 5.36 & $+$0.21 [$-$0.66, $+$1.19] & $-$0.04 \\
 & MXFP4 & 7.06 & $+$11.76 [$+$9.93, $+$13.96] & 5.36 & $+$11.08 [$+$9.14, $+$13.38] & $-$0.45$^\ast$ \\
\bottomrule
\end{tabular}
}
\end{table}

\begin{figure}[ht]
\centering
\includegraphics[width=\linewidth]{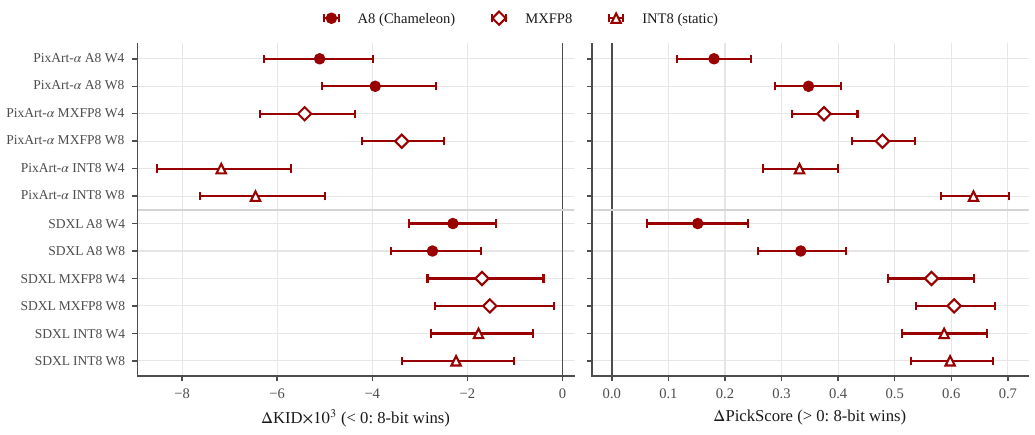}
\caption{\textbf{Any 8-bit activation format pays at $B=40$.} Chameleon's per-timestep A8, MXFP8 and a naive
static per-tensor INT8 all beat FP16 at equal cost on both backbones and both weight widths, on KID (left) and
PickScore (right). H4 (MXFP8 wins) holds; H5 (static INT8 does \emph{not} win on PixArt-$\alpha$) fails: the
8-bit gain is not a property of per-timestep calibration.}
\label{fig:robust8}
\end{figure}

\begin{figure}[ht]
\centering
\includegraphics[width=\linewidth]{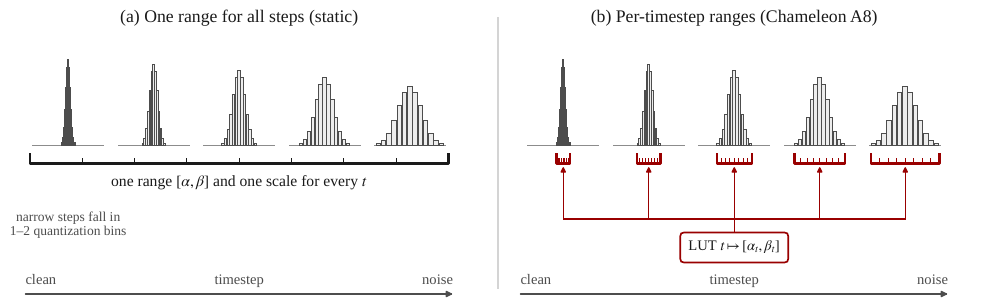}
\caption{\textbf{Static against per-timestep activation calibration.} Chameleon A8 fits one range per timestep
bucket; static INT8 uses one range for all steps. \Cref{fig:robust8} shows that the difference does not matter for
the equal-cost verdict.}
\label{fig:concept-calib}
\end{figure}

\paragraph{Robustness runs (2026-11-24).} Pre-registered 2026-11-23 22:43 CST, before generation
(\texttt{scripts/bvs\_rob\_eval.py}, \texttt{results/bvs\_report\_rob.json}). Same protocol; FP16 KID is
$25.17/15.20/12.31$ (PixArt-$\alpha$) and $16.59/7.06/5.91$ (SDXL) at $B=28/40/60$; \cref{tab:robust} gives every
contrast with its CI and PickScore. H4 (MXFP8 beats FP16 in all 4 cases) holds. H5 fails: naive static per-tensor
INT8 also beats FP16 on PixArt-$\alpha$, and with a lower KID than Chameleon A8, so ``8-bit pays'' is not a property
of per-timestep calibration (\cref{fig:robust8,fig:concept-calib}). Any 8-bit activation format we tried pays. H6
($B=28$ keeps the $B=40$ signs) holds, with PixArt-$\alpha$ MXFP6 a tie. At $B=60$ the 8-bit gain shrinks
(PixArt-$\alpha$ A8 $-5.1\to-3.0$) and SDXL MXFP6 becomes a tie: the extra steps help FP16 more as the budget grows,
as expected.

\begin{figure}[ht]
\centering
\includegraphics[width=\linewidth]{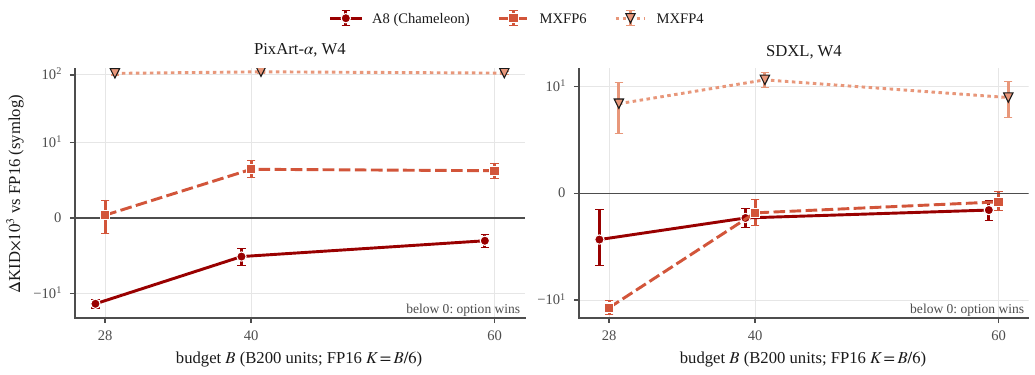}
\caption{\textbf{The verdict across budgets} (W4, linear-$t$, DDIM; $B=28/40/60$ gives FP16 $K=4/6/10$). Error bars
are 95\% CIs on a symmetric-log axis. The 8-bit gain shrinks as the budget grows, because extra steps help FP16 more
once it has enough of them; at $B=60$ PickScore already prefers FP16 over A8 on both backbones
(\cref{tab:robust}). MXFP4 loses at every budget.}
\label{fig:budget}
\end{figure}

\begin{table}[ht]
\centering\small
\caption{\textbf{FID~\citep{heusel2017fid} on 5{,}000 prompts (H8, pre-registered).}
Prompts 1000--5999, $B=40$, W4, reference COCO val2014. $\Delta$ is option minus FP16 on the same prompts, with 95\% CIs
from 500 paired prompt-bootstrap resamples. KID is $\times10^3$ (FP16: 15.9 for PixArt-$\alpha$, 7.3 for SDXL).
H8 holds: FID picks KID's winner in all six contrasts, and every CI excludes 0.}
\label{tab:fid5k}
\resizebox{\linewidth}{!}{%
\begin{tabular}{@{}lcccccc@{}}
\toprule
 & \multicolumn{3}{c}{PixArt-$\alpha$} & \multicolumn{3}{c}{SDXL} \\
\cmidrule(lr){2-4}\cmidrule(lr){5-7}
 & FID-5k & $\Delta$FID [95\% CI] & $\Delta$KID [95\% CI] & FID-5k & $\Delta$FID [95\% CI] & $\Delta$KID [95\% CI] \\
\midrule
FP16 ($K=6$) & 39.2 & -- & -- & 25.0 & -- & -- \\
A8 ($K=10$) & 30.9 & $-8.3$ [$-8.6, -7.5$] & $-5.7$ [$-6.1, -5.4$] & 21.1 & $-3.9$ [$-4.3, -3.1$] & $-2.8$ [$-3.0, -2.5$] \\
MXFP6 ($K=10$) & 47.9 & $+8.7$ [$+8.0, +9.2$] & $+5.9$ [$+5.6, +6.3$] & 19.6 & $-5.3$ [$-5.9, -4.8$] & $-2.4$ [$-2.7, -2.0$] \\
MXFP4 ($K=13$) & 185.5 & $+146.3$ [$+143.9, +146.9$] & $+110.4$ [$+108.7, +112.4$] & 46.2 & $+21.3$ [$+20.5, +22.3$] & $+11.6$ [$+11.0, +12.2$] \\
\midrule
H8 agreement & \multicolumn{6}{c}{6/6 same winner (6/6 decisive on both metrics)} \\
\bottomrule
\end{tabular}}
\end{table}

\subsection{Quadratic Spacing in Every Setting}
\label{sec:exp-quad}

\paragraph{Question.} Every equal-cost arm in this paper uses linear-$t$, the DDIM default.
\Citet{song2021ddim} used quadratic spacing, with timesteps proportional to $i^2$ and therefore dense near the data,
for CIFAR-10, and linear spacing for CelebA and LSUN; each was slightly better in FID on its own datasets. Two things
could change because of this:
\begin{itemize}[leftmargin=1.2em,itemsep=1pt]
\item If FP16 preferred quadratic spacing while the 8-bit models preferred linear-$t$, the linear-only map would
overstate the 8-bit advantage.
\item The mechanism of \cref{sec:sched} puts the quantization damage at the noisiest steps, so it predicts that a
schedule that is sparse at high noise widens the quantization gap.
\end{itemize}
We therefore repeated every image experiment of the paper with quadratic spacing.

\paragraph{Pre-registration} (code-repository commit f8c162a, \texttt{docs/prereg\_quadratic\_schedule.md}).
\begin{itemize}[leftmargin=1.2em,itemsep=1pt]
\item \emph{Timing.} The pre-registration was written on 2026-12-05 and committed at 19:41 CST, before any image with
quadratic spacing existed; the first batch was generated at 19:42. The commit also contains the schedules, the job
lists and the evaluation script with its decision rules.
\item \emph{Testing the analysis first.} The analysis was run on the published arms with every quadratic arm replaced
by its comparator; all 1{,}232 quadratic-minus-reference values then came out exactly 0, and the reference contrasts
reproduced the published ones.
\item \emph{What the predictions rested on.} The predictions came from published data only. Schedules whose first step
is larger had hurt FP16 moderately and the quantized models severely in the ELBO-DP tests. For example, on SDXL W8 at
$K=10$, FP16 KID went from 6.2 to 11.9 to 34.4, and A8 from 4.9 to 122.8, as the first step grew from
$\Delta\lambda=0.56$ (linear-$t$) to 1.07, 1.44 and 1.76. Quadratic spacing's first step at $K=10$ is 1.01 on SDXL.
\end{itemize}
\Cref{tab:quad-verdicts} lists the hypotheses, their predictions and outcomes. All of them use the sign rule of
\cref{sec:setup}: a hypothesis holds iff at least one case is decisive and every decisive case has the predicted sign.
Our predictions were right for 11 of the 15 lines and wrong for four: Q2, Q4a, Q4b and Q9.

\begin{table}[ht]
\centering\small
\caption{\textbf{Quadratic spacing: pre-registered hypotheses and outcomes} (KID unless stated; best-of
re-selects each arm's better schedule in every bootstrap resample; prompts as in the original experiment, $n=500$;
\texttt{results/quad\_report.json}).}
\label{tab:quad-verdicts}
\resizebox{\linewidth}{!}{
\begin{tabular}{@{}lp{0.37\linewidth}lp{0.43\linewidth}@{}}
\toprule
& Pre-registered claim & Predicted & Outcome \\
\midrule
Q1 & FP16: quadratic beats linear-$t$ on KID (the conjecture under test) & fails & \textbf{fails}: 9 of 17 settings decisively worse on quadratic, 4 better (all PixArt-$\alpha$, $K\ge10$) \\
Q1 & FP16: quadratic beats linear-$t$ on FID & fails & \textbf{fails}: 9 of 17 settings decisively worse on quadratic, 1 better (all PixArt-$\alpha$, $K\ge10$) \\
Q1 & FP16: PickScore prefers linear-$t$ in every decisive case & holds & \textbf{holds}: linear-$t$ better in 16 of 17, none opposite \\
Q2 & Quadratic widens the quantization gap at matched $K$ & holds & \textbf{fails}: 10 of 20 cells wider (7 PixArt-$\alpha$, 3 SDXL), 4 narrower (all SDXL) \\
Q3 & $B{=}40$, each arm on its better schedule: no sign flips; A8 wins all 12 & holds & \textbf{holds}: 0 of 72 contrasts flip; A8 wins all 12 on both metrics \\
Q4a & All arms on quadratic: PixArt-$\alpha$ A8 no longer wins & holds & \textbf{fails}: A8 still wins (W4 $-3.9$, W8 $-10.7$ KID) \\
Q4b & All arms on quadratic: MXFP4 still loses (PixArt-$\alpha$, SDXL) & holds & \textbf{fails}: loses on PixArt-$\alpha$ (2 of 2), not on SDXL (0 of 2 decisive) \\
Q5 & $B{=}28$ and 60, best-of: no sign flips & holds & \textbf{holds}: 0 of 24 contrasts flip \\
Q6 & DPM-Solver++, best-of: no sign flips & holds & \textbf{holds}: 0 of 8 contrasts flip \\
Q6 & DPM-Solver++: FP16 worse on quadratic at $K{=}6$ & holds & \textbf{holds}: 2 of 2 ($+4.9$, $+11.9$ KID) \\
Q7 & MXFP8 and static INT8, best-of: all 8 win on KID & holds & \textbf{holds}: 8 of 8 decisive wins \\
Q8a & $K{=}10$: quadratic beats the ELBO-DP schedules & holds & \textbf{holds}: 8 of 8 decisive as predicted, 0 opposite \\
Q8b & $K{=}10$: the trajectory DP beats quadratic (PixArt-$\alpha$) & holds & \textbf{holds}: 7 of 8 decisive as predicted, 0 opposite \\
H8-Q & FID at 5{,}000 prompts agrees with KID & holds & \textbf{holds}: 0 disagreements in 6 cases \\
Q9 & LLaDA: same quadratic penalty for FP and every perturbation ($\pm0.01$ bits/token) & holds & \textbf{fails}: 3 of 8 outside; largest $-0.13$ for 50\% pruning at $K{=}4$ \\
\bottomrule
\end{tabular}
}
\end{table}

\paragraph{The schedule.} Quadratic spacing is $t_k=999(1-k/K)^2$ for $k=0,\dots,K-1$, followed by the clean terminal.
Linear-$t$ is $t_k=999(1-k/K)$.
\begin{itemize}[leftmargin=1.2em,itemsep=1pt]
\item Both spacings use the same continuous-$t$ convention and solver.
\item DDIM's implementation stops at $0.8T=800$. On these models $t=800$ still carries signal ($\bar\alpha\approx0.04$
under the scaled-linear schedule), so both spacings here start at $t=999$ and differ only in where the steps go.
\item \Cref{tab:quad-sched} lists the quadratic timesteps for every $K$ we use. At every $K$, quadratic spacing's first
step is about 1.8 times linear-$t$'s in $\lambda=\log(\alpha/\sigma)$. It also puts fewer steps in the noisiest third of
the $\lambda$ range and ends much closer to the data ($t=999/K^2$).
\end{itemize}

\begin{table}[ht]
\centering\small
\caption{\textbf{Where the two spacings put their steps.} Quadratic timesteps for every step count used, and for each
noise schedule the first-step size in $\lambda=\log(\alpha/\sigma)$ and the number of steps in the noisiest third of
the $\lambda$ range (linear-$t$ / quadratic).}
\label{tab:quad-sched}
\resizebox{\linewidth}{!}{
\begin{tabular}{@{}r l cc cc@{}}
\toprule
 & & \multicolumn{2}{c}{PixArt-$\alpha$ (linear $\beta$)} & \multicolumn{2}{c}{SDXL, UNets (scaled-linear $\beta$)} \\
\cmidrule(lr){3-4}\cmidrule(lr){5-6}
$K$ & quadratic $t_k$ (rounded) & first step $\Delta\lambda$ & steps in noisiest third & first step $\Delta\lambda$ & steps in noisiest third \\
\midrule
4 & {\scriptsize 999, 562, 250, 62} & 2.21 / 3.47 & 2 / 1 & 1.27 / 1.99 & 2 / 2 \\
5 & {\scriptsize 999, 639, 360, 160, 40} & 1.82 / 2.99 & 2 / 2 & 1.05 / 1.71 & 3 / 2 \\
6 & {\scriptsize 999, 694, 444, 250, 111, 28} & 1.54 / 2.62 & 3 / 2 & 0.90 / 1.50 & 3 / 2 \\
7 & {\scriptsize 999, 734, 510, 326, 183, 82, 20} & 1.34 / 2.32 & 3 / 2 & 0.78 / 1.34 & 4 / 2 \\
9 & {\scriptsize 999, 789, 604, 444, 308, 197, 111, 49, 12} & 1.06 / 1.90 & 4 / 3 & 0.62 / 1.10 & 5 / 3 \\
10 & {\scriptsize 999, 809, 639, 490, 360, 250, 160, 90, 40, 10} & 0.96 / 1.74 & 4 / 3 & 0.56 / 1.01 & 5 / 3 \\
13 & {\scriptsize 999, 851, 715, 591, 479, 378, 290, 213, 148, 95, 53, 24, 6} & 0.75 / 1.38 & 6 / 3 & 0.44 / 0.81 & 6 / 4 \\
15 & {\scriptsize 999, 870, 750, 639, 537, 444, 360, 284, 218, 160, 111, 71, 40, 18, 4} & 0.65 / 1.22 & 6 / 4 & 0.39 / 0.71 & 7 / 4 \\
16 & {\scriptsize 999, 878, 765, 659, 562, 472, 390, 316, 250, 191, 140, 98, 62, 35, 16, 4} & 0.61 / 1.15 & 7 / 4 & 0.36 / 0.67 & 8 / 5 \\
20 & {\scriptsize 999, 902, 809, 722, 639, 562, 490, 422, 360, 302, 250, 202, 160, 122, 90, 62, 40, 22, 10, 2} & 0.49 / 0.94 & 8 / 5 & 0.29 / 0.55 & 10 / 6 \\
\bottomrule
\end{tabular}
}
\end{table}

\paragraph{Arms and generation.} Each quadratic arm copies a published arm and changes only its schedule. Backbone,
weights, activation option, $K$, solver, CFG, prompts and seeds are all unchanged, so every contrast is paired. There
are 102 arms and 87{,}000 images:
\begin{itemize}[leftmargin=1.2em,itemsep=1pt]
\item the confirmation cells (PixArt-$\alpha$ and SDXL W8 at $K=10,16$; MXFP6, MXFP4 and FP16; 12 arms, prompts
500--999);
\item the SDXL own-schedule cells (W8, $K=10,20$; A8, MXFP6, MXFP4 and FP16; 8 arms, prompts 6000--6499);
\item the PixArt-$\alpha$ pilot cells (W8, $K=10,20$; A8, MXFP6, MXFP4 and FP16; 8 arms, prompts 0--499);
\item the $B=40$ map (six backbones; FP16 and W4/W8 A8, MXFP6, MXFP4; 42 arms, prompts 1000--1499);
\item $B=28$ and 60 (W4 PixArt-$\alpha$ and SDXL; 16 arms);
\item MXFP8 and static INT8 at $B=40$ (8 arms);
\item DPM-Solver++(2M) at $B=40$ (6 arms);
\item the two confound diagnostics;
\item the eight $B=40$ W4 PixArt-$\alpha$ and SDXL arms extended to prompts 1500--5999 for FID at 5{,}000 prompts.
\end{itemize}

How the images were made and scored:
\begin{itemize}[leftmargin=1.2em,itemsep=1pt]
\item \emph{Arm names.} The names follow the originals with \texttt{quad} in place of \texttt{lin} or \texttt{bvs}:
for example, \texttt{sdxl\_w4\_quad\_chameleon\_a8\_B40}, \texttt{sdxl\_w8\_conf\_quad\_mxfp4\_K10},
\texttt{pixart\_alpha\_w4\_dpmquad\_fp\_B40}.
\item \emph{Hardware.} The arms were generated by 20 workers on five A100 80GB and fifteen RTX A5000 GPUs, the two
GPU types that made every comparator image, in about eight hours.
\item \emph{Completeness.} All 696 prompt shards completed and none failed.
\item \emph{Scoring.} Features and scores were computed as for every other arm. The analysis
(\texttt{scripts/quad\_eval.py}) uses a paired bootstrap over prompts with 500 resamples, all arms of a cell
resampled jointly, on each experiment's own prompt range. FID is computed through an exact $n\times n$ Gram form that
agrees with the paper's implementation to $10^{-4}$.
\item \emph{Best-of.} The ``best-of'' contrasts choose, separately for each arm and metric, the better of linear-$t$
and quadratic spacing in every bootstrap resample, so the selection is part of the interval.
\end{itemize}

\begin{figure}[ht]
\centering
\includegraphics[width=\linewidth]{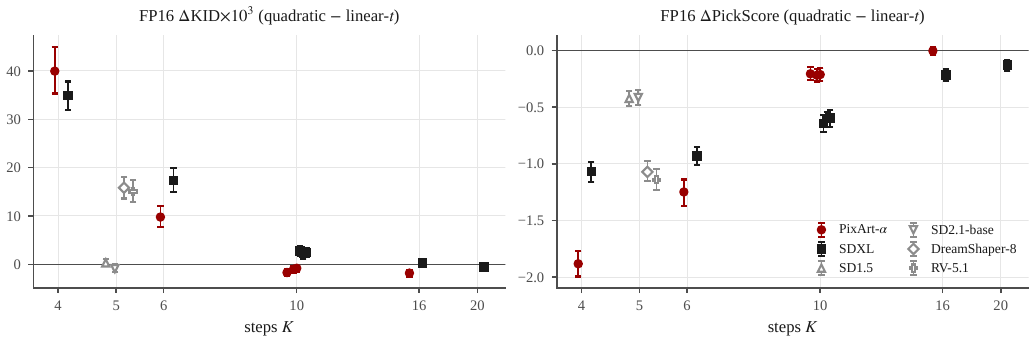}
\caption{\textbf{FP16, quadratic minus linear-$t$ spacing} at matched $K$ (95\% CIs; the 17 DDIM settings of Q1).
Quadratic spacing costs FP16 a lot at four to six steps and helps only PixArt-$\alpha$ at $K\ge10$, and only on KID.
PickScore prefers linear-$t$ everywhere.}
\label{fig:quad-fp16}
\end{figure}

\paragraph{FP16 (Q1).} The conjecture that quadratic spacing gives FP16 a lower KID or FID fails
(\cref{fig:quad-fp16,tab:quad-fp16}).
\begin{itemize}[leftmargin=1.2em,itemsep=1pt]
\item \emph{Equal-cost step counts.} Quadratic spacing is much worse on four of the six backbones. KID rises by
$+9.8$ (PixArt-$\alpha$) and $+17.3$ (SDXL) at $K=6$, by $+15.8$ and $+15.1$ (DreamShaper-8 and RV-5.1) at $K=5$, and
by $+40.0$ and $+34.9$ at $K=4$ ($B=28$). SD1.5 and SD2.1-base tie on KID and FID.
\item \emph{$K\ge10$.} It helps PixArt-$\alpha$, by $-0.8$ to $-1.8$ KID in all four settings; FID improves
decisively only at $K=16$ ($-2.8$). On SDXL it is worse at $K=10$ ($+2.3$ to $+2.7$ in three settings) and ties at
$K=16$ and 20.
\item \emph{PickScore} prefers linear-$t$ in 16 of the 17 settings and ties in the last.
\item \emph{Other references.} Against the uniform grid, quadratic spacing is slightly better on PixArt-$\alpha$
(KID $-0.7$ and $-0.6$ at $K=10$ and 20). Under DPM-Solver++ it is worse at $K=6$ ($+4.9$ and $+11.9$).
\end{itemize}
DDIM's preference for quadratic spacing on CIFAR-10 therefore reaches these models only as a small KID and FID gain
for PixArt-$\alpha$ at ten or more steps.

\begin{table}[ht]
\centering\scriptsize
\caption{\textbf{Every FP16 contrast}: FP16 on quadratic spacing minus FP16 on the reference schedule at the same $K$
and prompts (KID$\times10^3$; 95\% paired-bootstrap CIs). Top: the 17 settings of Q1. Middle: against the uniform grid
(pilot prompts). Bottom: DPM-Solver++(2M).}
\label{tab:quad-fp16}
\resizebox{\linewidth}{!}{
\begin{tabular}{@{}lllr cc ccc@{}}
\toprule
Experiment & Backbone & Ref. & $K$ & KID ref. & KID quad & $\Delta$KID & $\Delta$FID & $\Delta$PickScore \\
\midrule
confirmation (500--999) & PixArt-$\alpha$ & linear-$t$ & 10 & 13.16 & 11.46 & $-1.71$ [$-2.34,-0.97$] & $-1.4$ [$-2.8,+1.2$] & $-0.20$ [$-0.26,-0.15$] \\
confirmation (500--999) & PixArt-$\alpha$ & linear-$t$ & 16 & 12.49 & 10.67 & $-1.82$ [$-2.53,-1.14$] & $-2.8$ [$-4.1,-0.6$] & $-0.00$ [$-0.04,+0.03$] \\
confirmation (500--999) & SDXL & linear-$t$ & 10 & 5.64 & 8.36 & $+2.72$ [$+1.75,+3.71$] & $+6.0$ [$+4.4,+9.8$] & $-0.64$ [$-0.72,-0.57$] \\
confirmation (500--999) & SDXL & linear-$t$ & 16 & 6.03 & 6.33 & $+0.30$ [$-0.45,+0.96$] & $+0.2$ [$-2.1,+2.5$] & $-0.21$ [$-0.26,-0.16$] \\
SDXL own-schedule (6000--6499) & SDXL & linear-$t$ & 10 & 6.18 & 8.52 & $+2.34$ [$+1.12,+3.40$] & $+6.0$ [$+4.7,+9.5$] & $-0.60$ [$-0.67,-0.54$] \\
SDXL own-schedule (6000--6499) & SDXL & linear-$t$ & 20 & 6.99 & 6.46 & $-0.53$ [$-1.44,+0.33$] & $-1.0$ [$-2.6,+0.8$] & $-0.13$ [$-0.18,-0.08$] \\
equal cost, $B=40$ (1000--1499) & PixArt-$\alpha$ & linear-$t$ & 6 & 15.20 & 24.98 & $+9.78$ [$+7.73,+12.13$] & $+17.6$ [$+15.0,+22.7$] & $-1.25$ [$-1.37,-1.14$] \\
equal cost, $B=40$ (1000--1499) & SDXL & linear-$t$ & 6 & 7.06 & 24.39 & $+17.33$ [$+15.03,+19.91$] & $+27.0$ [$+24.4,+31.9$] & $-0.93$ [$-1.01,-0.85$] \\
equal cost, $B=40$ (1000--1499) & SD1.5 & linear-$t$ & 5 & 8.12 & 8.42 & $+0.30$ [$-0.40,+1.06$] & $+1.4$ [$-0.9,+4.7$] & $-0.42$ [$-0.49,-0.35$] \\
equal cost, $B=40$ (1000--1499) & SD2.1-base & linear-$t$ & 5 & 9.42 & 8.53 & $-0.89$ [$-1.66,+0.02$] & $+1.1$ [$-0.3,+4.9$] & $-0.41$ [$-0.48,-0.34$] \\
equal cost, $B=40$ (1000--1499) & DreamShaper-8 & linear-$t$ & 5 & 10.66 & 26.50 & $+15.84$ [$+13.62,+17.99$] & $+27.4$ [$+24.1,+31.4$] & $-1.07$ [$-1.15,-0.97$] \\
equal cost, $B=40$ (1000--1499) & RV-5.1 & linear-$t$ & 5 & 9.27 & 24.33 & $+15.05$ [$+12.87,+17.43$] & $+29.4$ [$+25.8,+33.4$] & $-1.14$ [$-1.23,-1.04$] \\
equal cost, $B=28$ (1000--1499) & PixArt-$\alpha$ & linear-$t$ & 4 & 25.17 & 65.14 & $+39.97$ [$+35.33,+44.98$] & $+57.0$ [$+49.9,+61.3$] & $-1.88$ [$-2.00,-1.77$] \\
equal cost, $B=28$ (1000--1499) & SDXL & linear-$t$ & 4 & 16.59 & 51.47 & $+34.89$ [$+31.86,+37.81$] & $+47.2$ [$+42.0,+49.8$] & $-1.07$ [$-1.16,-0.98$] \\
equal cost, $B=60$ (1000--1499) & PixArt-$\alpha$ & linear-$t$ & 10 & 12.31 & 11.27 & $-1.04$ [$-1.84,-0.30$] & $-2.5$ [$-3.9,+0.2$] & $-0.22$ [$-0.27,-0.17$] \\
equal cost, $B=60$ (1000--1499) & SDXL & linear-$t$ & 10 & 5.91 & 8.41 & $+2.50$ [$+1.47,+3.37$] & $+4.8$ [$+3.2,+8.3$] & $-0.60$ [$-0.67,-0.53$] \\
diagnostic (1000--1499) & PixArt-$\alpha$ & linear-$t$ & 10 & 12.23 & 11.41 & $-0.81$ [$-1.63,-0.05$] & $-2.3$ [$-3.8,+0.2$] & $-0.21$ [$-0.27,-0.15$] \\
\midrule
pilot (0--499) & PixArt-$\alpha$ & uniform & 10 & 12.57 & 11.84 & $-0.73$ [$-1.44,-0.00$] & $-1.7$ [$-3.6,+0.4$] & $+0.10$ [$+0.04,+0.16$] \\
pilot (0--499) & PixArt-$\alpha$ & uniform & 20 & 11.21 & 10.59 & $-0.62$ [$-1.17,-0.08$] & $-0.1$ [$-1.1,+1.5$] & $+0.05$ [$+0.03,+0.08$] \\
\midrule
DPM-Solver++, $B=40$ & PixArt-$\alpha$ & linear-$t$ & 6 & 14.54 & 19.41 & $+4.87$ [$+3.02,+7.01$] & $+10.2$ [$+8.3,+16.0$] & $-1.08$ [$-1.20,-0.99$] \\
DPM-Solver++, $B=40$ & SDXL & linear-$t$ & 6 & 5.36 & 17.22 & $+11.86$ [$+9.99,+14.19$] & $+18.8$ [$+16.6,+23.9$] & $-0.92$ [$-1.01,-0.84$] \\
\bottomrule
\end{tabular}
}
\end{table}

\paragraph{Quantization gap (Q2).} The gap is option minus FP16 at the same $K$ and schedule (\cref{tab:quad-gap}).
\begin{itemize}[leftmargin=1.2em,itemsep=1pt]
\item \emph{PixArt-$\alpha$.} Quadratic spacing widens the gap in seven of ten cells and narrows it in none. Against
linear-$t$ at $K=10$ it widens it by $+16.3$ (MXFP6) and $+99.5$ (MXFP4). Against the uniform grid it widens it by
$+2.1$, $+5.1$ and $+65.8$ for A8, MXFP6 and MXFP4.
\item \emph{SDXL.} It widens the gap for A8 and MXFP4 at $K=10$ (by $+16.2$, and by $+5.4$ and $+2.8$). It narrows it
for MXFP6 at $K=10$ ($-2.2$ and $-3.2$) and for MXFP4 at $K\ge16$ ($-2.9$ and $-2.4$).
\end{itemize}
Q2 therefore fails as stated. The gap widens where the damage concentrates at the noisiest step (PixArt-$\alpha$,
\cref{fig:error-ratio}), not in general.

\begin{table}[ht]
\centering\small
\caption{\textbf{Quantization gap on quadratic spacing and on the reference schedule} at matched $K$ (KID$\times10^3$;
gap $=$ option $-$ FP16; $I$ with 95\% CI). The reference is linear-$t$ for the confirmation and SDXL own-schedule
cells, and the uniform log-SNR grid for the PixArt-$\alpha$ pilot cells.}
\label{tab:quad-gap}
\resizebox{\linewidth}{!}{
\begin{tabular}{@{}lllc cc c c@{}}
\toprule
Test & Backbone & Option & $K$ & gap$_{\rm ref}$ & gap$_{\rm quad}$ & $I$ = gap$_{\rm quad}-$gap$_{\rm ref}$ & FP16: quad $-$ ref \\
\midrule
conf (ref.\ linear-$t$) & PixArt-$\alpha$ & MXFP6 & 10 & $+10.0$ & $+26.3$ & $+16.3$ [$+13.9,+18.4$] & $-1.7$ [$-2.3,-1.0$] \\
conf (ref.\ linear-$t$) & PixArt-$\alpha$ & MXFP4 & 10 & $+114.7$ & $+214.2$ & $+99.5$ [$+89.4,+109.1$] & $-1.7$ [$-2.3,-1.0$] \\
conf (ref.\ linear-$t$) & PixArt-$\alpha$ & MXFP6 & 16 & $+8.1$ & $+13.1$ & $+5.1$ [$+3.9,+6.3$] & $-1.8$ [$-2.5,-1.1$] \\
conf (ref.\ linear-$t$) & PixArt-$\alpha$ & MXFP4 & 16 & $+106.5$ & $+110.8$ & $+4.3$ [$-1.5,+10.5$] & $-1.8$ [$-2.5,-1.1$] \\
conf (ref.\ linear-$t$) & SDXL & MXFP6 & 10 & $-0.9$ & $-3.1$ & $-2.2$ [$-3.0,-1.4$] & $+2.7$ [$+1.7,+3.7$] \\
conf (ref.\ linear-$t$) & SDXL & MXFP4 & 10 & $+12.9$ & $+18.3$ & $+5.4$ [$+2.6,+8.1$] & $+2.7$ [$+1.7,+3.7$] \\
conf (ref.\ linear-$t$) & SDXL & MXFP6 & 16 & $-1.2$ & $-1.7$ & $-0.4$ [$-1.4,+0.4$] & $+0.3$ [$-0.5,+1.0$] \\
conf (ref.\ linear-$t$) & SDXL & MXFP4 & 16 & $+7.9$ & $+5.0$ & $-2.9$ [$-4.2,-1.5$] & $+0.3$ [$-0.5,+1.0$] \\
own (ref.\ linear-$t$) & SDXL & A8 & 10 & $-1.3$ & $+14.9$ & $+16.2$ [$+12.5,+20.5$] & $+2.3$ [$+1.1,+3.4$] \\
own (ref.\ linear-$t$) & SDXL & MXFP6 & 10 & $-0.4$ & $-3.6$ & $-3.2$ [$-4.1,-2.2$] & $+2.3$ [$+1.1,+3.4$] \\
own (ref.\ linear-$t$) & SDXL & MXFP4 & 10 & $+12.5$ & $+15.3$ & $+2.8$ [$+0.2,+5.4$] & $+2.3$ [$+1.1,+3.4$] \\
own (ref.\ linear-$t$) & SDXL & A8 & 20 & $-1.6$ & $-1.9$ & $-0.3$ [$-1.5,+0.8$] & $-0.5$ [$-1.4,+0.3$] \\
own (ref.\ linear-$t$) & SDXL & MXFP6 & 20 & $-1.0$ & $-0.8$ & $+0.3$ [$-0.9,+1.3$] & $-0.5$ [$-1.4,+0.3$] \\
own (ref.\ linear-$t$) & SDXL & MXFP4 & 20 & $+5.9$ & $+3.5$ & $-2.4$ [$-3.8,-1.1$] & $-0.5$ [$-1.4,+0.3$] \\
pilot (ref.\ uniform) & PixArt-$\alpha$ & A8 & 10 & $-0.7$ & $+1.4$ & $+2.1$ [$+0.8,+3.5$] & $-0.7$ [$-1.4,-0.0$] \\
pilot (ref.\ uniform) & PixArt-$\alpha$ & MXFP6 & 10 & $+21.4$ & $+26.5$ & $+5.1$ [$+2.5,+6.9$] & $-0.7$ [$-1.4,-0.0$] \\
pilot (ref.\ uniform) & PixArt-$\alpha$ & MXFP4 & 10 & $+146.2$ & $+211.9$ & $+65.8$ [$+56.7,+74.2$] & $-0.7$ [$-1.4,-0.0$] \\
pilot (ref.\ uniform) & PixArt-$\alpha$ & A8 & 20 & $-0.5$ & $-0.5$ & $-0.0$ [$-0.8,+0.8$] & $-0.6$ [$-1.2,-0.1$] \\
pilot (ref.\ uniform) & PixArt-$\alpha$ & MXFP6 & 20 & $+9.3$ & $+12.2$ & $+2.8$ [$+1.7,+3.9$] & $-0.6$ [$-1.2,-0.1$] \\
pilot (ref.\ uniform) & PixArt-$\alpha$ & MXFP4 & 20 & $+98.8$ & $+97.1$ & $-1.7$ [$-6.9,+4.5$] & $-0.6$ [$-1.2,-0.1$] \\
\bottomrule
\end{tabular}
}
\end{table}

\paragraph{How each option reacts.} \Cref{tab:quad-armkid} gives the KID of every $B=40$ arm on both spacings.
\begin{itemize}[leftmargin=1.2em,itemsep=1pt]
\item \emph{8-bit formats.} Chameleon's A8, which fits one activation range per timestep bucket, is the most sensitive
to the schedule: SDXL W4 goes from 4.8 to 44.0, SDXL W8 from 4.3 to 28.4 and PixArt-$\alpha$ W4 from 10.1 to 21.1.
MXFP8, whose block scales follow the data, moves by less than 3 on both backbones and both weight widths. Static INT8
degrades only on PixArt-$\alpha$ W4 (8.0 to 15.1).
\item \emph{MX formats.} MXFP6 and MXFP4 lose a lot on PixArt-$\alpha$ (W8 MXFP4: 134.5 to 225.0).
\item \emph{UNets.} MXFP4 gains from quadratic spacing in six of the eight UNet arms (for example RV-5.1 W4, 9.6 to
5.1), as do several A8 and MXFP6 arms. SD2.1-base W8 MXFP4 is the exception (12.0 to 24.5).
\end{itemize}

\begin{table}[ht]
\centering\scriptsize
\caption{\textbf{KID of every $B=40$ arm on linear-$t$ / quadratic spacing} (KID$\times10^3$, prompts 1000--1499;
$^\ast$: the quadratic-minus-linear difference is decisive). FP16 runs $K=6$ on PixArt-$\alpha$ and SDXL and $K=5$ on
the UNets; A8, MXFP8, INT8 and MXFP6 run $K=10$; MXFP4 runs $K=13$ at W4 and $K=10$ at W8.}
\label{tab:quad-armkid}
\resizebox{\linewidth}{!}{
\begin{tabular}{@{}llcccccc@{}}
\toprule
Backbone & $W$ & FP16 ($K_{
m fp}$) & A8 & MXFP8 & INT8 & MXFP6 & MXFP4 \\
\midrule
PixArt-$\alpha$ & 4 & 15.2 / 25.0$^\ast$ & 10.1 / 21.1$^\ast$ & 9.8 / 9.6 & 8.0 / 15.1$^\ast$ & 21.7 / 34.9$^\ast$ & 126.4 / 133.4 \\
 & 8 & 15.2 / 25.0$^\ast$ & 11.3 / 14.2$^\ast$ & 11.8 / 9.1$^\ast$ & 8.7 / 8.0 & 24.0 / 41.4$^\ast$ & 134.5 / 225.0$^\ast$ \\
SDXL & 4 & 7.1 / 24.4$^\ast$ & 4.8 / 44.0$^\ast$ & 5.4 / 5.7 & 5.3 / 5.8 & 5.2 / 5.1 & 18.8 / 21.5$^\ast$ \\
 & 8 & 7.1 / 24.4$^\ast$ & 4.3 / 28.4$^\ast$ & 5.5 / 6.3 & 4.8 / 4.7 & 5.2 / 4.9 & 19.6 / 28.1$^\ast$ \\
SD1.5 & 4 & 8.1 / 8.4 & 4.0 / 2.9$^\ast$ & -- & -- & 5.0 / 3.7$^\ast$ & 11.4 / 8.1$^\ast$ \\
 & 8 & 8.1 / 8.4 & 4.5 / 3.7 & -- & -- & 5.3 / 4.4$^\ast$ & 9.9 / 9.7 \\
SD2.1-base & 4 & 9.4 / 8.5 & 5.5 / 4.6$^\ast$ & -- & -- & 5.9 / 5.9 & 10.6 / 9.4$^\ast$ \\
 & 8 & 9.4 / 8.5 & 5.8 / 4.8$^\ast$ & -- & -- & 6.1 / 5.3 & 12.0 / 24.5$^\ast$ \\
DreamShaper-8 & 4 & 10.7 / 26.5$^\ast$ & 5.6 / 5.7 & -- & -- & 6.6 / 7.0 & 9.3 / 5.5$^\ast$ \\
 & 8 & 10.7 / 26.5$^\ast$ & 5.3 / 6.4$^\ast$ & -- & -- & 7.4 / 7.7 & 9.8 / 6.5$^\ast$ \\
RV-5.1 & 4 & 9.3 / 24.3$^\ast$ & 6.4 / 6.3 & -- & -- & 7.4 / 6.2 & 9.6 / 5.1$^\ast$ \\
 & 8 & 9.3 / 24.3$^\ast$ & 6.8 / 6.4 & -- & -- & 7.8 / 7.7 & 10.1 / 5.1$^\ast$ \\
\bottomrule
\end{tabular}
}
\end{table}

\begin{figure}[ht]
\centering
\includegraphics[width=\linewidth]{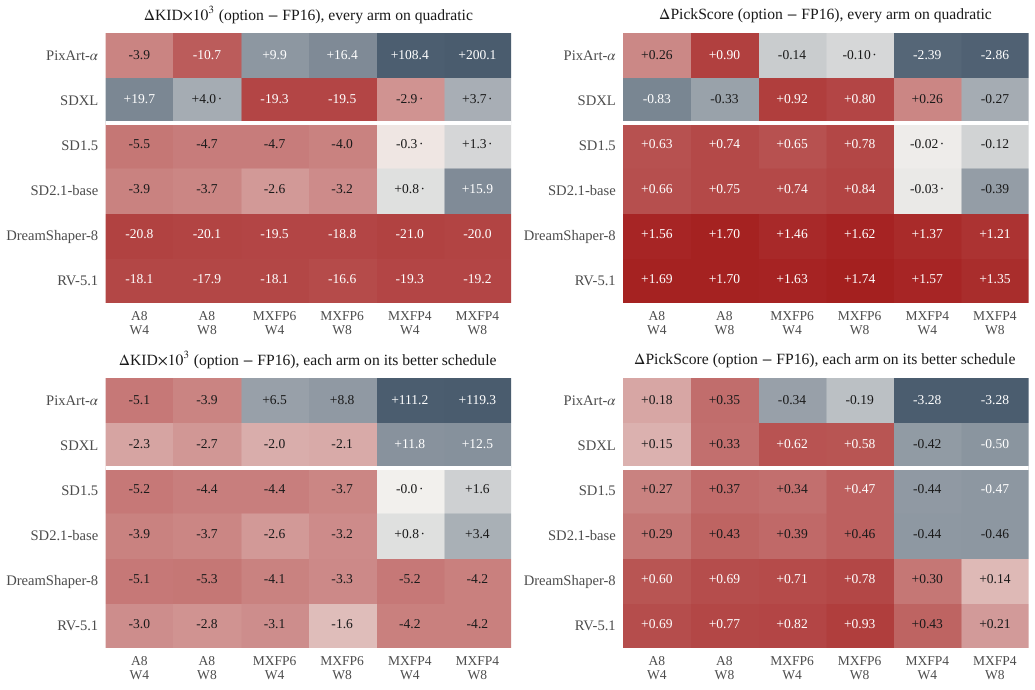}
\caption{\textbf{The equal-cost map under quadratic spacing} ($B=40$; compare \cref{fig:map}). Top: every arm on
quadratic spacing; FP16 at five or six steps degrades most, and SDXL A8 now loses. Bottom: each arm on the better of
linear-$t$ and quadratic spacing, re-selected in every bootstrap resample. No decisive sign changes from the linear-$t$
map; MXFP4 wins on DreamShaper-8 and RV-5.1, where it gains from quadratic spacing. A dot marks a CI that contains
0.}
\label{fig:quad-map}
\end{figure}

\paragraph{Equal-cost map (Q3, Q4).} \Cref{fig:quad-map,tab:quad-map} give the cases.
\begin{itemize}[leftmargin=1.2em,itemsep=1pt]
\item \emph{Each arm on its better schedule.} No decisive contrast changes sign (0 of 72), and A8 wins all 12 cases on
both metrics, so Q3 holds. The best-of map differs from the linear-$t$ map only where an option gains from quadratic
spacing: three MXFP4 ties on DreamShaper-8 and RV-5.1 become decisive wins on both metrics. SD1.5 W4 MXFP4's KID loss
becomes a tie, although PickScore still prefers FP16.
\item \emph{Every arm on quadratic spacing.} FP16 at five or six steps degrades so much that most options win by more.
The exceptions:
\begin{itemize}[leftmargin=1.2em,itemsep=0pt]
\item SDXL A8 loses at W4 ($+19.7$ KID, $-0.83$ PickScore) and loses on PickScore at W8.
\item MXFP4 ties FP16 on SDXL by KID and wins by PickScore at W4.
\item SD2.1-base W8 MXFP4 loses by more ($+15.9$).
\end{itemize}
\item \emph{The failed predictions.} Q4a fails: PixArt-$\alpha$ A8 still wins under all-quadratic ($-3.9$ and
$-10.7$), because FP16 loses more than A8 does. Q4b fails because MXFP4 no longer loses on SDXL.
\end{itemize}

\begin{table}[ht]
\centering\scriptsize
\caption{$B=40$ equal-cost map under linear-$t$ (the paper's arms), quadratic spacing for every arm, and each arm on
its better schedule. $^\ast$: CI excludes 0. Negative $\Delta$KID and positive $\Delta$PickScore favour the option.}
\label{tab:quad-map}
\resizebox{\linewidth}{!}{
\begin{tabular}{@{}llll ccc ccc@{}}
\toprule
 & & & & \multicolumn{3}{c}{$\Delta$KID$\times10^3$ (option $-$ FP16)} & \multicolumn{3}{c}{$\Delta$PickScore} \\
\cmidrule(lr){5-7}\cmidrule(lr){8-10}
$B$ & Backbone & $W$ & Option & linear-$t$ & quadratic & best-of & linear-$t$ & quadratic & best-of \\
\midrule
40 & PixArt-$\alpha$ & 4 & A8 & $-5.1$$^\ast$ & $-3.9$$^\ast$ & $-5.1$$^\ast$ & $+0.18$$^\ast$ & $+0.26$$^\ast$ & $+0.18$$^\ast$ \\
40 & PixArt-$\alpha$ & 4 & MXFP6 & $+6.5$$^\ast$ & $+9.9$$^\ast$ & $+6.5$$^\ast$ & $-0.34$$^\ast$ & $-0.14$$^\ast$ & $-0.34$$^\ast$ \\
40 & PixArt-$\alpha$ & 4 & MXFP4 & $+111.2$$^\ast$ & $+108.4$$^\ast$ & $+111.2$$^\ast$ & $-3.28$$^\ast$ & $-2.39$$^\ast$ & $-3.28$$^\ast$ \\
40 & PixArt-$\alpha$ & 8 & A8 & $-3.9$$^\ast$ & $-10.7$$^\ast$ & $-3.9$$^\ast$ & $+0.35$$^\ast$ & $+0.90$$^\ast$ & $+0.35$$^\ast$ \\
40 & PixArt-$\alpha$ & 8 & MXFP6 & $+8.8$$^\ast$ & $+16.4$$^\ast$ & $+8.8$$^\ast$ & $-0.19$$^\ast$ & $-0.10$ & $-0.19$$^\ast$ \\
40 & PixArt-$\alpha$ & 8 & MXFP4 & $+119.3$$^\ast$ & $+200.1$$^\ast$ & $+119.3$$^\ast$ & $-3.28$$^\ast$ & $-2.86$$^\ast$ & $-3.28$$^\ast$ \\
40 & SDXL & 4 & A8 & $-2.3$$^\ast$ & $+19.7$$^\ast$ & $-2.3$$^\ast$ & $+0.15$$^\ast$ & $-0.83$$^\ast$ & $+0.15$$^\ast$ \\
40 & SDXL & 4 & MXFP6 & $-1.8$$^\ast$ & $-19.3$$^\ast$ & $-2.0$$^\ast$ & $+0.62$$^\ast$ & $+0.92$$^\ast$ & $+0.62$$^\ast$ \\
40 & SDXL & 4 & MXFP4 & $+11.8$$^\ast$ & $-2.9$ & $+11.8$$^\ast$ & $-0.42$$^\ast$ & $+0.26$$^\ast$ & $-0.42$$^\ast$ \\
40 & SDXL & 8 & A8 & $-2.7$$^\ast$ & $+4.0$ & $-2.7$$^\ast$ & $+0.33$$^\ast$ & $-0.33$$^\ast$ & $+0.33$$^\ast$ \\
40 & SDXL & 8 & MXFP6 & $-1.9$$^\ast$ & $-19.5$$^\ast$ & $-2.1$$^\ast$ & $+0.58$$^\ast$ & $+0.80$$^\ast$ & $+0.58$$^\ast$ \\
40 & SDXL & 8 & MXFP4 & $+12.5$$^\ast$ & $+3.7$ & $+12.5$$^\ast$ & $-0.50$$^\ast$ & $-0.27$$^\ast$ & $-0.50$$^\ast$ \\
40 & SD1.5 & 4 & A8 & $-4.1$$^\ast$ & $-5.5$$^\ast$ & $-5.2$$^\ast$ & $+0.27$$^\ast$ & $+0.63$$^\ast$ & $+0.27$$^\ast$ \\
40 & SD1.5 & 4 & MXFP6 & $-3.1$$^\ast$ & $-4.7$$^\ast$ & $-4.4$$^\ast$ & $+0.34$$^\ast$ & $+0.65$$^\ast$ & $+0.34$$^\ast$ \\
40 & SD1.5 & 4 & MXFP4 & $+3.3$$^\ast$ & $-0.3$ & $-0.0$ & $-0.48$$^\ast$ & $-0.02$ & $-0.44$$^\ast$ \\
40 & SD1.5 & 8 & A8 & $-3.7$$^\ast$ & $-4.7$$^\ast$ & $-4.4$$^\ast$ & $+0.37$$^\ast$ & $+0.74$$^\ast$ & $+0.37$$^\ast$ \\
40 & SD1.5 & 8 & MXFP6 & $-2.8$$^\ast$ & $-4.0$$^\ast$ & $-3.7$$^\ast$ & $+0.47$$^\ast$ & $+0.78$$^\ast$ & $+0.47$$^\ast$ \\
40 & SD1.5 & 8 & MXFP4 & $+1.8$$^\ast$ & $+1.3$ & $+1.6$$^\ast$ & $-0.47$$^\ast$ & $-0.12$$^\ast$ & $-0.47$$^\ast$ \\
40 & SD2.1-base & 4 & A8 & $-3.9$$^\ast$ & $-3.9$$^\ast$ & $-3.9$$^\ast$ & $+0.29$$^\ast$ & $+0.66$$^\ast$ & $+0.29$$^\ast$ \\
40 & SD2.1-base & 4 & MXFP6 & $-3.5$$^\ast$ & $-2.6$$^\ast$ & $-2.6$$^\ast$ & $+0.39$$^\ast$ & $+0.74$$^\ast$ & $+0.39$$^\ast$ \\
40 & SD2.1-base & 4 & MXFP4 & $+1.1$ & $+0.8$ & $+0.8$ & $-0.44$$^\ast$ & $-0.03$ & $-0.44$$^\ast$ \\
40 & SD2.1-base & 8 & A8 & $-3.6$$^\ast$ & $-3.7$$^\ast$ & $-3.7$$^\ast$ & $+0.43$$^\ast$ & $+0.75$$^\ast$ & $+0.43$$^\ast$ \\
40 & SD2.1-base & 8 & MXFP6 & $-3.4$$^\ast$ & $-3.2$$^\ast$ & $-3.2$$^\ast$ & $+0.46$$^\ast$ & $+0.84$$^\ast$ & $+0.46$$^\ast$ \\
40 & SD2.1-base & 8 & MXFP4 & $+2.6$$^\ast$ & $+15.9$$^\ast$ & $+3.4$$^\ast$ & $-0.46$$^\ast$ & $-0.39$$^\ast$ & $-0.46$$^\ast$ \\
40 & DreamShaper-8 & 4 & A8 & $-5.1$$^\ast$ & $-20.8$$^\ast$ & $-5.1$$^\ast$ & $+0.60$$^\ast$ & $+1.56$$^\ast$ & $+0.60$$^\ast$ \\
40 & DreamShaper-8 & 4 & MXFP6 & $-4.1$$^\ast$ & $-19.5$$^\ast$ & $-4.1$$^\ast$ & $+0.71$$^\ast$ & $+1.46$$^\ast$ & $+0.71$$^\ast$ \\
40 & DreamShaper-8 & 4 & MXFP4 & $-1.4$$^\ast$ & $-21.0$$^\ast$ & $-5.2$$^\ast$ & $+0.00$ & $+1.37$$^\ast$ & $+0.30$$^\ast$ \\
40 & DreamShaper-8 & 8 & A8 & $-5.3$$^\ast$ & $-20.1$$^\ast$ & $-5.3$$^\ast$ & $+0.69$$^\ast$ & $+1.70$$^\ast$ & $+0.69$$^\ast$ \\
40 & DreamShaper-8 & 8 & MXFP6 & $-3.3$$^\ast$ & $-18.8$$^\ast$ & $-3.3$$^\ast$ & $+0.78$$^\ast$ & $+1.62$$^\ast$ & $+0.78$$^\ast$ \\
40 & DreamShaper-8 & 8 & MXFP4 & $-0.8$ & $-20.0$$^\ast$ & $-4.2$$^\ast$ & $-0.03$ & $+1.21$$^\ast$ & $+0.14$$^\ast$ \\
40 & RV-5.1 & 4 & A8 & $-2.8$$^\ast$ & $-18.1$$^\ast$ & $-3.0$$^\ast$ & $+0.69$$^\ast$ & $+1.69$$^\ast$ & $+0.69$$^\ast$ \\
40 & RV-5.1 & 4 & MXFP6 & $-1.9$$^\ast$ & $-18.1$$^\ast$ & $-3.1$$^\ast$ & $+0.82$$^\ast$ & $+1.63$$^\ast$ & $+0.82$$^\ast$ \\
40 & RV-5.1 & 4 & MXFP4 & $+0.3$ & $-19.3$$^\ast$ & $-4.2$$^\ast$ & $+0.06$ & $+1.57$$^\ast$ & $+0.43$$^\ast$ \\
40 & RV-5.1 & 8 & A8 & $-2.5$$^\ast$ & $-17.9$$^\ast$ & $-2.8$$^\ast$ & $+0.77$$^\ast$ & $+1.70$$^\ast$ & $+0.77$$^\ast$ \\
40 & RV-5.1 & 8 & MXFP6 & $-1.4$ & $-16.6$$^\ast$ & $-1.6$$^\ast$ & $+0.93$$^\ast$ & $+1.74$$^\ast$ & $+0.93$$^\ast$ \\
40 & RV-5.1 & 8 & MXFP4 & $+0.9$ & $-19.2$$^\ast$ & $-4.2$$^\ast$ & $-0.04$ & $+1.35$$^\ast$ & $+0.21$$^\ast$ \\
\bottomrule
\end{tabular}
}
\end{table}

\paragraph{Budgets, other 8-bit formats and a second solver (Q5--Q7).} With each arm on its better schedule no decisive
contrast changes sign at $B=28$ and 60 (0 of 24) or under DPM-Solver++ (0 of 8), and MXFP8 and static INT8 win all 8
cases (\cref{tab:quad-rob}).
\begin{itemize}[leftmargin=1.2em,itemsep=1pt]
\item \emph{$B=28$.} Quadratic spacing fails badly at the smallest budget. FP16 at $K=4$ goes from KID 25.2 to 65.1
(PixArt-$\alpha$) and from 16.6 to 51.5 (SDXL), and A8 at $K=7$ collapses to 206 and 159.
\item \emph{$B=60$.} FP16 at $K=10$ gains slightly on PixArt-$\alpha$ (12.3 to 11.3), so PixArt-$\alpha$ A8's best-of
margin narrows from $-3.0$ to $-2.1$ but stays decisive. SDXL MXFP6 gains (5.1 to 4.2) and now wins decisively
($-1.7$).
\item \emph{DPM-Solver++.} Quadratic spacing is again worse for FP16 (14.5 to 19.4 and 5.4 to 17.2), and SDXL A8 is
the most sensitive arm (5.6 to 38.9).
\end{itemize}

\begin{table}[ht]
\centering\scriptsize
\caption{Robustness cases under the three schedule regimes ($B=28$ and 60, W4; MXFP8 and static INT8 at $B=40$;
$^\dagger$DPM-Solver++(2M) at $B=40$, W4). Notation as in \cref{tab:quad-map}.}
\label{tab:quad-rob}
\resizebox{\linewidth}{!}{
\begin{tabular}{@{}llll ccc ccc@{}}
\toprule
 & & & & \multicolumn{3}{c}{$\Delta$KID$\times10^3$ (option $-$ FP16)} & \multicolumn{3}{c}{$\Delta$PickScore} \\
\cmidrule(lr){5-7}\cmidrule(lr){8-10}
$B$ & Backbone & $W$ & Option & linear-$t$ & quadratic & best-of & linear-$t$ & quadratic & best-of \\
\midrule
28 & PixArt-$\alpha$ & 4 & A8 & $-14.2$$^\ast$ & $+141.0$$^\ast$ & $-14.2$$^\ast$ & $+0.74$$^\ast$ & $-1.23$$^\ast$ & $+0.74$$^\ast$ \\
28 & PixArt-$\alpha$ & 4 & MXFP6 & $+0.4$ & $-0.1$ & $+0.4$ & $+0.16$$^\ast$ & $+0.20$$^\ast$ & $+0.16$$^\ast$ \\
28 & PixArt-$\alpha$ & 4 & MXFP4 & $+105.5$$^\ast$ & $+171.6$$^\ast$ & $+105.5$$^\ast$ & $-2.56$$^\ast$ & $-1.26$$^\ast$ & $-2.56$$^\ast$ \\
28 & SDXL & 4 & A8 & $-4.3$$^\ast$ & $+107.2$$^\ast$ & $-4.3$$^\ast$ & $+0.21$$^\ast$ & $-1.29$$^\ast$ & $+0.21$$^\ast$ \\
28 & SDXL & 4 & MXFP6 & $-12.0$$^\ast$ & $-40.1$$^\ast$ & $-12.0$$^\ast$ & $+1.08$$^\ast$ & $+1.06$$^\ast$ & $+1.08$$^\ast$ \\
28 & SDXL & 4 & MXFP4 & $+8.4$$^\ast$ & $-9.8$$^\ast$ & $+8.4$$^\ast$ & $+0.16$$^\ast$ & $+0.12$ & $+0.16$$^\ast$ \\
60 & PixArt-$\alpha$ & 4 & A8 & $-3.0$$^\ast$ & $-2.1$$^\ast$ & $-2.1$$^\ast$ & $-0.09$$^\ast$ & $-0.06$$^\ast$ & $-0.09$$^\ast$ \\
60 & PixArt-$\alpha$ & 4 & MXFP6 & $+6.3$$^\ast$ & $+10.2$$^\ast$ & $+7.3$$^\ast$ & $-0.48$$^\ast$ & $-0.65$$^\ast$ & $-0.48$$^\ast$ \\
60 & PixArt-$\alpha$ & 4 & MXFP4 & $+106.4$$^\ast$ & $+103.7$$^\ast$ & $+103.7$$^\ast$ & $-3.62$$^\ast$ & $-3.58$$^\ast$ & $-3.62$$^\ast$ \\
60 & SDXL & 4 & A8 & $-1.6$$^\ast$ & $-2.5$$^\ast$ & $-1.6$$^\ast$ & $-0.10$$^\ast$ & $-0.13$$^\ast$ & $-0.10$$^\ast$ \\
60 & SDXL & 4 & MXFP6 & $-0.8$ & $-4.2$$^\ast$ & $-1.7$$^\ast$ & $+0.16$$^\ast$ & $+0.53$$^\ast$ & $+0.16$$^\ast$ \\
60 & SDXL & 4 & MXFP4 & $+9.0$$^\ast$ & $+5.9$$^\ast$ & $+8.4$$^\ast$ & $-0.88$$^\ast$ & $-0.36$$^\ast$ & $-0.88$$^\ast$ \\
\midrule
40 & PixArt-$\alpha$ & 4 & MXFP8 & $-5.4$$^\ast$ & $-15.4$$^\ast$ & $-5.6$$^\ast$ & $+0.37$$^\ast$ & $+0.98$$^\ast$ & $+0.37$$^\ast$ \\
40 & PixArt-$\alpha$ & 4 & INT8 & $-7.2$$^\ast$ & $-9.8$$^\ast$ & $-7.2$$^\ast$ & $+0.33$$^\ast$ & $+0.58$$^\ast$ & $+0.33$$^\ast$ \\
40 & PixArt-$\alpha$ & 8 & MXFP8 & $-3.4$$^\ast$ & $-15.9$$^\ast$ & $-6.1$$^\ast$ & $+0.48$$^\ast$ & $+1.40$$^\ast$ & $+0.48$$^\ast$ \\
40 & PixArt-$\alpha$ & 8 & INT8 & $-6.5$$^\ast$ & $-17.0$$^\ast$ & $-7.2$$^\ast$ & $+0.64$$^\ast$ & $+1.54$$^\ast$ & $+0.64$$^\ast$ \\
40 & SDXL & 4 & MXFP8 & $-1.7$$^\ast$ & $-18.7$$^\ast$ & $-1.7$$^\ast$ & $+0.57$$^\ast$ & $+0.96$$^\ast$ & $+0.57$$^\ast$ \\
40 & SDXL & 4 & INT8 & $-1.8$$^\ast$ & $-18.6$$^\ast$ & $-1.8$$^\ast$ & $+0.59$$^\ast$ & $+0.91$$^\ast$ & $+0.59$$^\ast$ \\
40 & SDXL & 8 & MXFP8 & $-1.5$$^\ast$ & $-18.1$$^\ast$ & $-1.5$$^\ast$ & $+0.60$$^\ast$ & $+1.00$$^\ast$ & $+0.60$$^\ast$ \\
40 & SDXL & 8 & INT8 & $-2.2$$^\ast$ & $-19.7$$^\ast$ & $-2.4$$^\ast$ & $+0.60$$^\ast$ & $+0.84$$^\ast$ & $+0.60$$^\ast$ \\
\midrule
40$^\dagger$ & PixArt-$\alpha$ & 4 & A8 & $-6.4$$^\ast$ & $-6.7$$^\ast$ & $-6.4$$^\ast$ & $+0.27$$^\ast$ & $+0.54$$^\ast$ & $+0.27$$^\ast$ \\
40$^\dagger$ & PixArt-$\alpha$ & 4 & MXFP4 & $+110.2$$^\ast$ & $+98.4$$^\ast$ & $+103.3$$^\ast$ & $-2.98$$^\ast$ & $-2.12$$^\ast$ & $-2.98$$^\ast$ \\
40$^\dagger$ & SDXL & 4 & A8 & $+0.2$ & $+21.7$$^\ast$ & $+0.2$ & $-0.04$ & $-0.86$$^\ast$ & $-0.04$ \\
40$^\dagger$ & SDXL & 4 & MXFP4 & $+11.1$$^\ast$ & $+3.3$$^\ast$ & $+11.1$$^\ast$ & $-0.45$$^\ast$ & $+0.17$$^\ast$ & $-0.45$$^\ast$ \\
\bottomrule
\end{tabular}
}
\end{table}

\paragraph{Confound diagnostics (exploratory).} On linear-$t$, the KID gain of PixArt-$\alpha$ W4 A8 split into the
extra steps ($-3.0$), the W4 weights ($-1.8$) and the A8 activations ($-0.4$) (\cref{sec:res-confound}). On quadratic
spacing the same arms split differently (\cref{tab:quad-diag}): the steps give $-13.6$ because FP16 at $K=6$ is poor,
the W4 weights give $-0.1$, and the A8 activations cost $+9.8$. The style shift that KID rewarded on linear-$t$ does not
appear in the same way, and PickScore again ranks FP16 at $K=10$ first.

\begin{table}[ht]
\centering\small
\caption{\textbf{Confound diagnostics on both spacings} (PixArt-$\alpha$ W4, prompts 1000--1499). The lower block
splits the change from FP16 at $K=6$ to W4 A8 at $K=10$ into steps, weights and activations.}
\label{tab:quad-diag}
\begin{tabular}{@{}l cc cc@{}}
\toprule
 & \multicolumn{2}{c}{KID$\times10^3$} & \multicolumn{2}{c}{PickScore} \\
\cmidrule(lr){2-3}\cmidrule(lr){4-5}
Arm & linear-$t$ & quadratic & linear-$t$ & quadratic \\
\midrule
FP16, $K=6$ (cost 36) & 15.20 & 24.98 & 21.54 & 20.29 \\
FP16, $K=10$ (cost 60) & 12.23 & 11.41 & 22.05 & 21.84 \\
W4 weights, FP16 activations, $K=10$ & 10.47 & 11.30 & 21.92 & 21.45 \\
W4 A8, $K=10$ (cost 40) & 10.10 & 21.07 & 21.72 & 20.55 \\
\midrule
KID change from steps ($K=6\to10$, FP16) & $-2.98$ & $-13.56$ & &  \\
KID change from W4 weights & $-1.75$ & $-0.12$ & &  \\
KID change from A8 activations & $-0.38$ & $+9.78$ & &  \\
\bottomrule
\end{tabular}

\end{table}

\paragraph{Hand-designed against tuned schedules (Q8).} \Cref{tab:quad-tuned} compares the quantized model on
quadratic spacing with the tuned schedules at the same $K$.
\begin{itemize}[leftmargin=1.2em,itemsep=1pt]
\item \emph{ELBO-DP.} At $K=10$ quadratic spacing beats every ELBO-DP schedule, own and FP-chosen, in all eight cells.
For SDXL A8 the KIDs are 23.4 against 122.8 and 188.8; for PixArt-$\alpha$ MXFP6 they are 38.3 against 72.6 and
424.2.
\item \emph{Trajectory DP.} The trajectory DP, the schedule densest at high noise, beats quadratic spacing for
quantized PixArt-$\alpha$ in seven of eight contrasts, with none opposite. For MXFP6 in the confirmation cells it
scores 22.6 against 37.7.
\item \emph{Order.} For the quantized PixArt-$\alpha$ models at $K=10$ the order follows the density of steps at high
noise: the trajectory DP and linear-$t$, then the uniform grid, then quadratic spacing, then the ELBO-DP schedules.
\item \emph{SDXL.} At $K\ge16$ quadratic spacing ties or beats the trajectory DP and the ELBO-DP schedules, except
MXFP4 at $K=16$, where the DP is better by 1.2.
\end{itemize}

\begin{table}[ht]
\centering\scriptsize
\caption{\textbf{The quantized model on quadratic spacing against tuned schedules} (KID$\times10^3$; same $K$, prompts
and option; the reference column is the hand-designed schedule of that experiment; last column with 95\% CI).}
\label{tab:quad-tuned}
\resizebox{\linewidth}{!}{
\begin{tabular}{@{}lllr c ccc@{}}
\toprule
Cells & Backbone & Option & $K$ & quadratic & reference & tuned schedule & quad $-$ tuned \\
\midrule
confirmation & PixArt-$\alpha$ & MXFP6 & 10 & 37.7 & lin.\ 23.1 & traj.\ DP (FP-chosen) 22.6 & $+15.1$ [$+12.7,+17.4$] \\
confirmation & PixArt-$\alpha$ & MXFP4 & 10 & 225.6 & lin.\ 127.8 & traj.\ DP (FP-chosen) 138.4 & $+87.2$ [$+77.1,+96.6$] \\
confirmation & PixArt-$\alpha$ & MXFP6 & 16 & 23.8 & lin.\ 20.6 & traj.\ DP (FP-chosen) 20.2 & $+3.6$ [$+2.5,+4.7$] \\
confirmation & PixArt-$\alpha$ & MXFP4 & 16 & 121.5 & lin.\ 119.0 & traj.\ DP (FP-chosen) 112.6 & $+8.9$ [$+2.5,+15.6$] \\
confirmation & SDXL & MXFP6 & 10 & 5.2 & lin.\ 4.7 & traj.\ DP (FP-chosen) 5.4 & $-0.2$ [$-1.1,+0.8$] \\
confirmation & SDXL & MXFP4 & 10 & 26.6 & lin.\ 18.5 & traj.\ DP (FP-chosen) 19.3 & $+7.3$ [$+4.7,+10.0$] \\
confirmation & SDXL & MXFP6 & 16 & 4.6 & lin.\ 4.8 & traj.\ DP (FP-chosen) 5.1 & $-0.5$ [$-1.4,+0.3$] \\
confirmation & SDXL & MXFP4 & 16 & 11.3 & lin.\ 13.9 & traj.\ DP (FP-chosen) 10.1 & $+1.2$ [$+0.2,+2.5$] \\
SDXL own-sched. & SDXL & A8 & 10 & 23.4 & lin.\ 4.9 & own ELBO-DP 122.8 & $-99.4$ [$-109.6,-89.7$] \\
SDXL own-sched. & SDXL & A8 & 10 & 23.4 & lin.\ 4.9 & FP-chosen ELBO-DP 188.8 & $-165.4$ [$-176.8,-153.9$] \\
SDXL own-sched. & SDXL & MXFP4 & 10 & 23.8 & lin.\ 18.7 & own ELBO-DP 62.2 & $-38.3$ [$-43.0,-34.0$] \\
SDXL own-sched. & SDXL & MXFP4 & 10 & 23.8 & lin.\ 18.7 & FP-chosen ELBO-DP 320.1 & $-296.2$ [$-304.4,-286.3$] \\
SDXL own-sched. & SDXL & A8 & 20 & 4.6 & lin.\ 5.4 & own ELBO-DP 24.1 & $-19.5$ [$-24.0,-15.9$] \\
SDXL own-sched. & SDXL & A8 & 20 & 4.6 & lin.\ 5.4 & FP-chosen ELBO-DP 45.8 & $-41.2$ [$-47.5,-34.7$] \\
SDXL own-sched. & SDXL & MXFP6 & 20 & 5.7 & lin.\ 6.0 & own ELBO-DP 5.4 & $+0.3$ [$-1.4,+1.9$] \\
SDXL own-sched. & SDXL & MXFP6 & 20 & 5.7 & lin.\ 6.0 & FP-chosen ELBO-DP 6.2 & $-0.5$ [$-2.4,+1.2$] \\
SDXL own-sched. & SDXL & MXFP4 & 20 & 9.9 & lin.\ 12.9 & own ELBO-DP 15.0 & $-5.1$ [$-6.3,-4.0$] \\
SDXL own-sched. & SDXL & MXFP4 & 20 & 9.9 & lin.\ 12.9 & FP-chosen ELBO-DP 53.3 & $-43.4$ [$-48.7,-37.9$] \\
pilot & PixArt-$\alpha$ & A8 & 10 & 13.2 & unif.\ 11.9 & own ELBO-DP 136.6 & $-123.3$ [$-131.8,-115.7$] \\
pilot & PixArt-$\alpha$ & A8 & 10 & 13.2 & unif.\ 11.9 & FP-chosen ELBO-DP 552.8 & $-539.6$ [$-547.0,-530.1$] \\
pilot & PixArt-$\alpha$ & A8 & 10 & 13.2 & unif.\ 11.9 & own traj.\ DP 11.7 & $+1.6$ [$+0.2,+3.3$] \\
pilot & PixArt-$\alpha$ & A8 & 10 & 13.2 & unif.\ 11.9 & FP-chosen traj.\ DP 13.1 & $+0.2$ [$-1.0,+1.6$] \\
pilot & PixArt-$\alpha$ & MXFP6 & 10 & 38.3 & unif.\ 33.9 & own ELBO-DP 72.6 & $-34.3$ [$-38.1,-30.8$] \\
pilot & PixArt-$\alpha$ & MXFP6 & 10 & 38.3 & unif.\ 33.9 & FP-chosen ELBO-DP 424.2 & $-385.9$ [$-397.0,-373.8$] \\
pilot & PixArt-$\alpha$ & MXFP6 & 10 & 38.3 & unif.\ 33.9 & own traj.\ DP 23.0 & $+15.3$ [$+12.7,+17.7$] \\
pilot & PixArt-$\alpha$ & MXFP6 & 10 & 38.3 & unif.\ 33.9 & FP-chosen traj.\ DP 22.3 & $+16.1$ [$+13.5,+18.4$] \\
pilot & PixArt-$\alpha$ & MXFP4 & 10 & 223.8 & unif.\ 158.8 & own traj.\ DP 135.0 & $+88.8$ [$+79.5,+98.7$] \\
pilot & PixArt-$\alpha$ & MXFP4 & 10 & 223.8 & unif.\ 158.8 & FP-chosen traj.\ DP 138.5 & $+85.3$ [$+75.9,+93.3$] \\
pilot & PixArt-$\alpha$ & A8 & 20 & 10.1 & unif.\ 10.7 & own ELBO-DP 11.1 & $-1.0$ [$-2.7,+0.3$] \\
pilot & PixArt-$\alpha$ & A8 & 20 & 10.1 & unif.\ 10.7 & FP-chosen ELBO-DP 269.9 & $-259.8$ [$-269.5,-250.1$] \\
pilot & PixArt-$\alpha$ & A8 & 20 & 10.1 & unif.\ 10.7 & own traj.\ DP 11.0 & $-0.9$ [$-1.7,-0.2$] \\
pilot & PixArt-$\alpha$ & A8 & 20 & 10.1 & unif.\ 10.7 & FP-chosen traj.\ DP 10.6 & $-0.5$ [$-1.2,+0.2$] \\
pilot & PixArt-$\alpha$ & MXFP6 & 20 & 22.7 & unif.\ 20.5 & own ELBO-DP 36.4 & $-13.7$ [$-16.1,-11.4$] \\
pilot & PixArt-$\alpha$ & MXFP6 & 20 & 22.7 & unif.\ 20.5 & FP-chosen ELBO-DP 59.9 & $-37.2$ [$-42.7,-32.0$] \\
pilot & PixArt-$\alpha$ & MXFP6 & 20 & 22.7 & unif.\ 20.5 & own traj.\ DP 19.5 & $+3.3$ [$+2.4,+4.3$] \\
pilot & PixArt-$\alpha$ & MXFP6 & 20 & 22.7 & unif.\ 20.5 & FP-chosen traj.\ DP 19.5 & $+3.3$ [$+2.4,+4.3$] \\
pilot & PixArt-$\alpha$ & MXFP4 & 20 & 107.7 & unif.\ 110.0 & own traj.\ DP 108.8 & $-1.2$ [$-7.2,+4.7$] \\
pilot & PixArt-$\alpha$ & MXFP4 & 20 & 107.7 & unif.\ 110.0 & FP-chosen traj.\ DP 103.8 & $+3.8$ [$-1.5,+9.2$] \\
\bottomrule
\end{tabular}
}
\end{table}

\paragraph{LLaDA (Q9).} On the 32-rate grid, the quadratic mask schedule $\beta_k=(1-k/K)^2$, at node
$\lfloor32(1-\beta_k)\rfloor$, costs FP $+1.10$ bits per token at $K=4$ and $+0.50$ at $K=8$, against the linear
schedule (\cref{tab:quad-llada}). The grid cannot hold $K=16$, because two steps would share a node. Every
perturbation pays the same within $\pm0.01$, except 50\% pruning ($-0.13$ and $-0.04$) and A4-MX at $K=4$ ($-0.02$).
Q9 therefore fails, and the interaction has the opposite sign from the images: quadratic spacing costs the perturbed
model less than the FP model.

\begin{table}[ht]
\centering\small
\caption{\textbf{LLaDA-8B: linear and quadratic mask schedules} (held-out bound in bits per token on 64 C4 blocks; 95\%
paired-bootstrap CIs over blocks; the interaction is the perturbation's quadratic-minus-linear change minus FP's).}
\label{tab:quad-llada}
\resizebox{\linewidth}{!}{
\begin{tabular}{@{}rl ccc cc@{}}
\toprule
$K$ & Model & linear & quadratic & own DP & quadratic $-$ linear & interaction (vs FP) \\
\midrule
4 & FP & 5.697 & 6.793 & 5.368 & $+1.096$ [$+1.037,+1.155$] & -- \\
4 & W4g128 & 5.748 & 6.838 & 5.425 & $+1.090$ [$+1.031,+1.149$] & $-0.006$ [$-0.010,-0.001$] \\
4 & A4-MX & 5.824 & 6.902 & 5.522 & $+1.077$ [$+1.017,+1.138$] & $-0.019$ [$-0.027,-0.010$] \\
4 & A6-MX & 5.703 & 6.799 & 5.378 & $+1.097$ [$+1.039,+1.156$] & $+0.001$ [$-0.002,+0.003$] \\
4 & 50\% pruning & 6.271 & 7.237 & 6.052 & $+0.966$ [$+0.908,+1.023$] & $-0.131$ [$-0.145,-0.116$] \\
\midrule
8 & FP & 4.813 & 5.314 & 4.632 & $+0.502$ [$+0.465,+0.536$] & -- \\
8 & W4g128 & 4.865 & 5.366 & 4.689 & $+0.501$ [$+0.466,+0.535$] & $-0.001$ [$-0.005,+0.004$] \\
8 & A4-MX & 4.947 & 5.445 & 4.780 & $+0.498$ [$+0.460,+0.532$] & $-0.004$ [$-0.012,+0.004$] \\
8 & A6-MX & 4.820 & 5.322 & 4.640 & $+0.502$ [$+0.466,+0.536$] & $+0.000$ [$-0.002,+0.003$] \\
8 & 50\% pruning & 5.427 & 5.886 & 5.313 & $+0.459$ [$+0.422,+0.495$] & $-0.043$ [$-0.057,-0.029$] \\
\bottomrule
\end{tabular}
}
\end{table}

\paragraph{FID at 5{,}000 prompts (H8-Q).} The eight $B=40$ W4 PixArt-$\alpha$ and SDXL arms were extended to
prompts 1000--5999 (\cref{tab:quad-fid5k}), and H8-Q holds on both conditions.
\begin{itemize}[leftmargin=1.2em,itemsep=1pt]
\item \emph{FID agrees with KID.} Under all-quadratic, FID at $n=5{,}000$ and KID at $n=500$ never disagree in sign
where both are decisive.
\item \emph{Best-of equals linear-$t$.} The best-of FID contrasts equal the linear-$t$ ones, because by FID
linear-$t$ is the better spacing for every one of these arms.
\item \emph{Reproduction.} The linear-$t$ column reproduces \cref{tab:fid5k}.
\item \emph{FP16.} At 5{,}000 prompts FP16 at $K=6$ loses 13.0 FID on PixArt-$\alpha$ and 25.6 on SDXL to
quadratic spacing.
\item \emph{All-quadratic.} SDXL A8 loses ($+28.3$ FID) and SDXL MXFP4 now wins ($-2.1$ FID, $-5.9$ KID), while
PixArt-$\alpha$ A8 still wins ($-3.2$).
\end{itemize}

\begin{table}[ht]
\centering\small
\caption{\textbf{FID at 5{,}000 prompts under both spacings} (prompts 1000--5999, $B=40$, W4; $\Delta$ is option minus
FP16 on the same prompts with 95\% paired-bootstrap CIs; KID$\times10^3$ also at $n=5{,}000$). The linear-$t$
columns reproduce \cref{tab:fid5k}.}
\label{tab:quad-fid5k}
\resizebox{\linewidth}{!}{
\begin{tabular}{@{}ll cc ccc c@{}}
\toprule
 & & \multicolumn{2}{c}{FID-5k of the option} & \multicolumn{3}{c}{$\Delta$FID (option $-$ FP16)} & $\Delta$KID, quadratic \\
\cmidrule(lr){3-4}\cmidrule(lr){5-7}
Backbone & Option & linear-$t$ & quadratic & linear-$t$ & quadratic & best-of & ($n=5{,}000$) \\
\midrule
PixArt-$\alpha$ & FP16 ($K=6$) & 39.2 & 52.2 & -- & -- & -- & -- \\
 & A8 & 30.9 & 49.0 & $-8.3$ [$-8.6,-7.5$] & $-3.2$ [$-4.3,-1.9$] & $-8.3$ [$-8.6,-7.5$] & $-3.25$ [$-4.08,-2.44$] \\
 & MXFP6 & 47.9 & 65.4 & $+8.7$ [$+7.9,+9.1$] & $+13.2$ [$+11.6,+14.0$] & $+8.7$ [$+7.9,+9.1$] & $+10.46$ [$+9.62,+11.33$] \\
 & MXFP4 & 185.5 & 187.6 & $+146.3$ [$+143.7,+147.0$] & $+135.4$ [$+132.3,+135.9$] & $+146.3$ [$+143.7,+146.9$] & $+109.80$ [$+107.80,+111.83$] \\
\midrule
SDXL & FP16 ($K=6$) & 25.0 & 50.6 & -- & -- & -- & -- \\
 & A8 & 21.1 & 78.9 & $-3.9$ [$-4.3,-3.1$] & $+28.3$ [$+26.1,+31.2$] & $-3.9$ [$-4.3,-3.1$] & $+13.60$ [$+11.64,+15.68$] \\
 & MXFP6 & 19.6 & 20.5 & $-5.3$ [$-5.8,-4.8$] & $-30.1$ [$-31.0,-29.1$] & $-5.3$ [$-5.8,-4.8$] & $-20.52$ [$-21.32,-19.78$] \\
 & MXFP4 & 46.2 & 48.5 & $+21.3$ [$+20.5,+22.3$] & $-2.1$ [$-3.3,-0.7$] & $+21.3$ [$+20.5,+22.3$] & $-5.90$ [$-6.81,-4.93$] \\
\bottomrule
\end{tabular}
}
\end{table}

\paragraph{Reading.}
\begin{itemize}[leftmargin=1.2em,itemsep=1pt]
\item Quadratic spacing is not a better default for these models. It helps FP16 only on PixArt-$\alpha$ with ten
or more steps, only on KID and FID. At few steps it is much worse for every model.
\item It hurts the quantized PixArt-$\alpha$ models most, as the damage-at-high-noise mechanism predicts.
\item For PixArt-$\alpha$ at $K=10$ the two kinds of model disagree (post hoc reading). By KID, FP16 prefers
quadratic spacing ($-1.7$), but MXFP6 and MXFP4 lose 14.6 and 97.8 on it. Choosing the spacing by the FP16 model's KID
would therefore cost the quantized model far more than FP16 gains.
\item On SDXL at $K=10$ every model prefers linear-$t$ or is indifferent. This contrast matches \cref{tab:t17}, which
predicts that re-tuning matters on PixArt-$\alpha$ and not on SDXL. PickScore prefers linear-$t$ for every model.
\item The equal-cost verdict holds whenever each arm uses the spacing that suits it. A single spacing forced on both
arms can decide the winner, so an equal-cost comparison should use a schedule that is good for each arm.
\end{itemize}

\paragraph{Deviations and controls.} The decision rules, the analysis code and the arms are those of commit f8c162a.
\begin{itemize}[leftmargin=1.2em,itemsep=1pt]
\item \emph{Added after the commit.} Two tools were added later, and neither changes an analysis or a decision: an
option that computes features only for finished prompt shards, and the script that draws these tables and figures
(\texttt{scripts/quad\_figs.py}).
\item \emph{Hardware gate.} The pre-registered hardware gate for GPUs other than the A100 and A5000 never applied,
because none were used.
\item \emph{Stale local copies.} The first full run of the report read local copies of three linear-$t$ FID-5k
comparator files that held only prompts 1000--1499, and of three $B=28$ and 60 files whose features differed from the
published ones by at most 0.02. The report was then rerun on the published copies. This put the FID-5k cells at
$n=5{,}000$ and moved the $B=28$ and 60 cells by at most 0.005; no verdict changed.
\item \emph{Newly published references.} The two PixArt-$\alpha$ MXFP4 uniform-grid arms used as references in
the pilot cells had not been published before; they are now.
\item \emph{Reproducibility.} The report is deterministic: re-running it reproduces every number above.
\end{itemize}

\subsection{Equal-Cost Samples}
\label{app:samples}
\begin{figure}[ht]
\centering
\includegraphics[width=\linewidth]{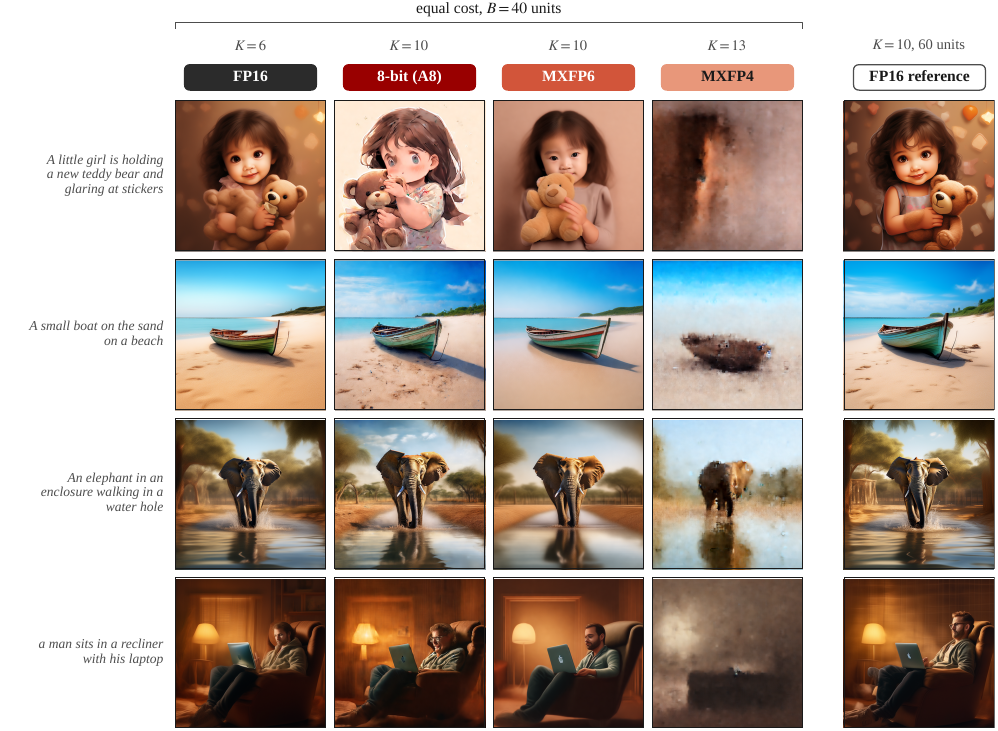}
\caption{\textbf{Equal-cost samples} (PixArt-$\alpha$, W4, $B=40$, same seed and prompt per row; the prompts are
evaluation-split captions 1001, 1005, 1000 and 1014, picked from the first 16 evaluation prompts for subject
variety). The rightmost column (FP16 at $K=10$) costs 60 units and is shown for reference only. MXFP4 at 13 steps
loses the subject; the 8-bit column is sharper than FP16 at 6 steps but sometimes shifts toward an illustrated
style (row 1; \cref{sec:res-confound}).}
\label{fig:samples}
\end{figure}

\Cref{fig:samples} shows equal-cost samples for PixArt-$\alpha$ W4 at $B=40$.

\subsection{The Earlier Bits-or-Steps Allocator and Lessons}
\label{sec:exp-bos}
An earlier allocator project traded bit-width against step count with a linear error model. Its G2 check failed:
the linear model over-predicts the error by 5--20$\times$ because quantization damage saturates. A real
bits-for-steps trade appeared only for W4+MXFP4 under B200 cost rules; A8 and SDXL-MXFP6 showed no gap to trade.
It was not viable as a standalone paper. Its two usable findings are that quantization gaps shrink with $K$ and
that the damage concentrates at high noise.

\paragraph{Lessons.}
\begin{enumerate}[leftmargin=1.4em,itemsep=1pt]
\item Own-schedule effects are second order (\cref{thm:t17}) and were small or zero in every test: LLaDA,
PixArt-$\alpha$, SDXL; W4, MX, A8 and pruning.
\item ELBO-optimal schedules are poor for samples, so FID-type metrics need a sample-fidelity cost.
\item A schedule \emph{family} can change the quantization gap a lot (PixArt-$\alpha$), but the effect is
backbone-dependent (none on SDXL) and simple hand schedules capture it.
\item Pre-registration with a hand-made baseline was decisive: without the linear-$t$ arm, the pilot would have
looked like a DP result.
\end{enumerate}

\subsection{Extended Discussion and Open Directions}
\label{app:status}

\paragraph{Where the own-schedule claim stands.} The claim that approximate denoisers need their own schedules is
not supported empirically as a standalone contribution: every test of the \emph{own} schedule came out small or
null, as \cref{thm:t17} predicts (\cref{tab:sched-summary}). What remains from that line is the theory
(\cref{thm:t1,thm:t2,thm:t3,thm:t17,thm:t18}), with \cref{thm:t17} explaining the negative results quantitatively; a
replicated PixArt-$\alpha$ observation that uniform log-SNR inflates the MXFP6/MXFP4 quantization gap by
2--3$\times$ at $K=10$ while linear-$t$ does not, which does not hold on SDXL; and negative results with
pre-registered rules, which support the ``when does it (not) matter'' analysis in \cref{sec:sched}.

\paragraph{Schedule-transfer test.} \Cref{thm:t17} gives a sampling-free test of whether a model change warrants
re-tuning the schedule (\cref{sec:theory}). \Cref{tab:t17} has three observed cases. On LLaDA it
predicts ``no'' ($\mathrm{CV}^2\le7\times10^{-3}$) and the observed regret is 0; on PixArt-$\alpha$ A8/MXFP6 under
the ELBO objective it predicts a large regret and the ELBO-DP test shows a large observed one; and on SDXL it
predicts ``no'' (regret $\le1.09$) but fails a pre-registered test, because the own and FP-chosen schedules differ in
the first step, which the weighted bound barely sees (\cref{sec:exp-a1}). The test therefore predicts the bound,
not sample quality, and it does not transfer to the trajectory-matching objective either. Still needed is a
sampling-free test that predicts when re-tuning improves the samples; candidate settings are guidance-scale changes, caching (although \cref{thm:t17} does not cover the second-order
edges of caching) and step-distilled students. The estimator computes $\widehat{\mathrm{CV}^2}$ from the tables,
bootstraps over table samples, and reports the finite-$K$ regret from the exact DP on the same tables, because
\cref{thm:t17} is asymptotic (\cref{eq:t17}).

\paragraph{Open theory items.} Feature caching makes $\Delta$ depend on the previous evaluation, which gives a
second-order DP; \cref{thm:t17} does not apply there, and this is not yet written up.

\paragraph{Candidate directions considered.} The following angles were considered when the own-schedule claim
failed; the bits-or-steps map in this paper is the one that was pursued.
\begin{enumerate}[leftmargin=1.4em,itemsep=1pt]
\item \textbf{Analysis paper:} ``Compression rarely changes the optimal diffusion clock'', with \cref{thm:t17} as
the predictor, LLaDA, PixArt-$\alpha$ and SDXL as evidence, and schedule-family fragility as a practical caution.
\item \textbf{Why PixArt-$\alpha$ and not SDXL?} Measure $\reff(\lambda)$ for both backbones and test whether
\cref{thm:t17} ranks the schedule-family sensitivity correctly, which would turn the post-hoc observation into a
prediction (\cref{tab:t17} does this for the ELBO objective).
\item \textbf{Perturbations with strongly non-constant $\reff$:} feature caching (second-order DP), aggressive
pruning and step-distilled students, the regime where \cref{thm:t17} says that an own schedule should matter.
\item \textbf{Fold into a quantization paper} as a section on schedule choice under quantization.
\end{enumerate}

\paragraph{Uses of the timestep DP that were considered (2026-11-22).} Choosing timesteps by DP or search alone is
crowded (\cref{app:related}). Ranked by expected value, the candidate uses were:
\begin{enumerate}[leftmargin=1.4em,itemsep=1pt]
\item \textbf{A joint ``when and how precisely'' DP.} Extend the trajectory DP state to (step $k$, node $j$, cost
spent) and let each edge also choose the evaluation option (FP, A8, MXFP6, MXFP4, possibly skip/cache) under a
hardware cost model (MX formats, B200 rules from the bits-or-steps project). The evidence that it could win where
the schedule-only DP lost was that damage concentrates and saturates at high noise (Q3), and that the DP had beaten
both hand schedules for MXFP4 at $K=16$. The infrastructure existed (\texttt{options\_per\_bucket} in Chameleon and
\texttt{oss\_dp.py}), and the planned go/no-go was PixArt-$\alpha$ at $K=10$, with the DP at matched cost against
(a) uniform precision on linear-$t$, (b) the ``FP for the first $m$ steps'' heuristic and (c) the best single
format, pre-registered on fresh prompts. This is the joint DP of \cref{sec:exp-joint}, which ties FP16 on
linear-$t$.
\item \textbf{A schedule-transfer predictor} (analysis paper), as described above.
\item \textbf{Masked-LM unmasking schedules.} The DP of \cref{thm:t18} gave $-0.30/-0.18/-0.06$ bits per token over
linear at $K=4/8/16$. This is real but not specific to the perturbation, and the area has prior work, so it has
the lowest novelty.
\end{enumerate}

\paragraph{Status of the final runs.} The SDXL $K$=16 confirmation arms were completed and evaluated
(\cref{tab:conf}); the trajectory-DP pilot MXFP4 cells were refreshed at $n=500$ (\cref{sec:exp-o1}); the FID-5k
check is done and H8 holds (\cref{tab:fid5k}); the \cref{thm:t17} table is computed (\cref{tab:t17}). Latency was
measured on H100 SXM, GH200 and GB200, and an H100 PCIe copy was cancelled as redundant (\cref{tab:latency}).

\newpage
\section{Statements}
\label{app:statements}

\subsection{AI Use Statement}
\label{stat:ai}
In this work, we used generative AI tools to implement methods and to run experiments. We have not used generative
AI tools to generate synthetic data sets, to clean or reformat datasets, or for translation. We used generative AI
tools to create and edit software code, to launch and monitor the generation and evaluation jobs, to compute the statistics reported in the tables, to create and modify scientific figures, to draft and
edit the text of this paper, including its conversion from our research log, to check the authors' proofs in
\cref{sec:proofs} numerically, to draft the pre-registration documents, to suggest a structure for
the supplementary material, to identify relevant literature, to format references, and to search for information. We
have reviewed all AI-assisted work.

To elaborate: the research contributions of this paper are the authors'. The research questions, the choice of
every direction pursued or abandoned, the decision
to pre-register every hypothesis with a hand-designed baseline, the acceptance of each pre-registration before its
images were generated, and the interpretation of every result reported here were carried out by the authors.
Generative AI assistance was confined to implementation, execution and exposition. On the implementation side, it
was used to write and debug the schedule DPs, the joint time--precision DP, the generation and evaluation harness,
the bootstrap analysis, the latency benchmark and the figure-generation scripts. The theoretical results of \cref{sec:theory} and their
mathematical proofs in \cref{sec:proofs} were derived by the authors; generative AI was used only to check them
numerically (\cref{sec:proofs-checks}). On the exposition side, it was used to draft and edit the text. Each AI-assisted code change was
validated against generated artifacts before use, and every claim in AI-drafted text was checked by the authors
against the result files on disk, with a number of claims corrected or weakened as a result. Literature identified
with AI assistance was verified against primary sources. We take responsibility for the final content of this work,
including all text, claims, proofs and artifacts produced with the aid of generative AI.

\subsection{Ethics Statement}
\label{stat:ethics}
This work studies sampling schedules and reduced-precision inference for existing, publicly released diffusion
models. It involves no human subjects, no personally identifying information and no new data collection: image
evaluation uses captions and images from the public COCO-2014 dataset~\citep{lin2014coco}, the language experiments
use the public C4 validation split~\citep{raffel2020c4}, and all models (PixArt-$\alpha$, SDXL, SD1.5, SD2.1-base,
DreamShaper-8, Realistic-Vision-5.1 and LLaDA-8B-Base) are publicly released checkpoints used under their respective
licenses.

Our findings inherit the characteristics of the models they are measured on. Text-to-image diffusion models are known
to reproduce social biases present in their training data and can be used to generate misleading or harmful
imagery, and two of our backbones are community fine-tunes whose training data are less documented. Reducing the
precision or changing the schedule does not introduce these properties, but neither does it remove them, and we did
not evaluate whether a reduced-precision configuration shifts a model's behavior on safety-relevant prompts: our
evaluation measures distributional fidelity and human-preference proxies only. We also found that quantization can
shift the visual style of the outputs (\cref{sec:res-confound}), which a deployment should check. A practitioner
deploying a quantized model should not assume that safety evaluations performed on the full-precision model
transfer unchanged.

The intended benefit of this work is to help practitioners spend a fixed inference budget well, which lowers the
compute and energy cost of deployment. We note the dual-use character of that benefit: cheaper inference also makes
generative models easier to deploy for misuse. We judge the efficiency benefits to outweigh this risk for a study
that adds no capability beyond what the underlying models already have.

\subsection{Reproducibility Statement}
\label{stat:repro}
\ifanonymous We will release\else We release\fi{} the code, the forward tables, the schedules and the per-case result
files\ifanonymous\else{} at \url{https://github.com/arnabsanyal/stork}\fi, so that every table in
\cref{sec:sched,sec:results} can be recomputed from the released results without regenerating images, and every
image arm can be regenerated with one call. Paths below are relative to the repository root.

\paragraph{Code and result files.} Each item names the scripts and, in parentheses, the files they write.
\begingroup\raggedright
\begin{itemize}[leftmargin=1.2em,itemsep=1pt]
\item Theory (\cref{sec:theory}): \texttt{verify.py} checks the theorems numerically; \texttt{scripts/t17\_table.py}
and \texttt{scripts/mdlm\_cv2.py} compute \cref{tab:t17} from the forward tables in \texttt{tables/}
(\texttt{results/t17\_table.json}, \texttt{results/mdlm\_cv2\_*.json}).
\item Masked diffusion (\cref{sec:exp-b}): \texttt{scripts/mdlm\_table.py} and \texttt{scripts/mdlm\_dp.py}, run by
\texttt{scripts/mdlm\_quick\_local.sh} (\texttt{tables/mdlm\_quick/}, \texttt{results/mdlm\_dp\_*.json}).
\item ELBO-DP (\cref{sec:exp-a1}): \texttt{scripts/allocate.py -{}-method elbo\_dp}, scored by
\texttt{scripts/chi\_eval.py -{}-family elbo} (\texttt{results/chi\_report.json}); for SDXL,
\texttt{-{}-family sdxl\_elbo} (\texttt{results/chi\_report\_sdxl\_elbo.json}; pre-registration and post-hoc
plan in \texttt{docs/prereg\_sdxl\_own\_schedule.md} and \texttt{docs/posthoc\_sdxl\_own\_schedule.md}).
\item Trajectory-matching DP and its confirmation (\cref{sec:exp-o1,sec:exp-conf}): \texttt{scripts/oss\_dp.py},
scored by \texttt{scripts/chi\_eval.py -{}-family oss} and \texttt{scripts/confirm\_eval.py}
(\texttt{results/oss\_dp\_*.json}, \texttt{results/chi\_report\_oss.json}, \texttt{results/confirm\_report.json}).
\item Joint DP (\cref{sec:exp-joint}): \texttt{scripts/joint\_dp.py} and \texttt{scripts/joint\_eval.py}
(\texttt{results/joint\_dp\_*.json}, \texttt{results/joint\_report*.json}).
\item Equal-cost map and its robustness checks (\cref{sec:results}): \texttt{scripts/bvs\_eval.py},
\texttt{scripts/bvs\_rob\_eval.py} and \texttt{scripts/fid5k\_eval.py} (\texttt{results/bvs\_report\_*.json},
\texttt{results/fid5k\_report.json}); predictors (\cref{sec:exp-predA}): \texttt{scripts/predict\_bvs.py}
(\texttt{results/predict\_bvs*.json}).
\item Quadratic spacing (\cref{sec:exp-quad}): \texttt{scripts/quad\_allocs.py} writes the arms and job lists,
\texttt{scripts/quad\_eval.py} scores them with the pre-registered verdicts, and \texttt{scripts/quad\_figs.py} draws
\cref{fig:quad-fp16,fig:quad-map} (\texttt{results/quad\_report.json}; pre-registration in
\texttt{docs/prereg\_quadratic\_schedule.md}); for LLaDA, \texttt{scripts/mdlm\_dp.py -{}-with-quad}.
\item Cost model and latency (\cref{app:cost}, \cref{tab:latency}): \texttt{scripts/cost\_table.py},
\texttt{scripts/bench\_latency.py} and \texttt{scripts/stork\_latency\_table.py} (\texttt{results/latency\_*.json}).
\item Images: \texttt{scripts/generate.py}, run per arm and prompt shard by \texttt{scripts/chi\_worker.sh} from the
job lists in \texttt{configs/}; every schedule is in \texttt{allocations/}. Figures and tables:
\texttt{scripts/stork\_figs.py} and \texttt{scripts/stork\_concept\_figs.py}.
\end{itemize}
\endgroup

\paragraph{Environment.} Image generation and evaluation run on NVIDIA A100 80GB PCIe GPUs (driver 580.159.03) and
RTX A5000 GPUs under Python 3.12, PyTorch 2.11 with CUDA 13.0, diffusers 0.37.1, transformers 5.5.4, clean-fid
0.1.35, torchmetrics 1.9.0, lpips 0.1.4, NumPy 2.4 and SciPy 1.17. The latency measurements use H100 SXM, GH200
and GB200 nodes with PyTorch 2.11 (\cref{tab:latency}). All backbones are public checkpoints used without
fine-tuning: PixArt-$\alpha$ XL-2 1024, SDXL base 1.0, SD1.5, SD2.1-base, DreamShaper-8, Realistic-Vision-5.1 and
LLaDA-8B-Base.

\paragraph{Prompts and seeds.} Evaluation uses COCO-2014 captions~\citep{lin2014coco}. Each experiment draws its
evaluation prompts from a pool that no earlier choice used (\cref{sec:setup}), and schedules are chosen on disjoint
search and validation pools. The latent seed is tied to the prompt index, so a given index selects the same caption
and the same initial noise under every configuration, and all comparisons are paired.

\paragraph{Quantization and calibration.} Weights are quantized by Chameleon~\citep{sanyal2026chameleon} to W4 or
W8 with 128 calibration prompts and no gradient updates; A8 uses Chameleon's per-timestep activation look-up table;
the MX formats follow the OCP block structure (32 elements, one 8-bit scale) and are emulated by round-trip casts
inside FP16; static INT8 uses one per-tensor range for all steps. Forward tables are measured with the conditional
output, without classifier-free guidance, on 128 calibration prompts.

\paragraph{Scoring.} FID and KID are computed from Inception features extracted with clean-fid~\citep{parmar2022cleanfid}
(clean mode) against all COCO val2014 images, with the KID polynomial kernel of clean-fid. PickScore uses the
released PickScore\_v1 model with the CLIP-ViT-H-14 processor~\citep{kirstain2023pickscore}, the CLIP score uses
CLIP ViT-L/14~\citep{radford2021clip,hessel2021clipscore}, and LPIPS~\citep{zhang2018lpips} is measured to the
same-seed FP image. All CIs are 95\% paired prompt-bootstrap intervals with 500 resamples.

\paragraph{Known deviations.} Three properties of the implementation should be noted by anyone reproducing or
extending this work. All quality results for the MX formats use fake-quantization rather than low-precision kernels.
The equal-cost comparisons use a modelled B200 roofline cost (\cref{app:cost}), not measured time; \cref{tab:latency}
reports what current kernels deliver. And the masked-diffusion experiment is the quick run with 64 selection and 64
evaluation blocks, not the planned 256+256.

\ifanonymous\else
\subsection{Acknowledgments}
\label{stat:ack}
The authors acknowledge the Texas Advanced Computing Center (TACC) at The University of Texas at Austin for
providing computational resources that have contributed to the research results reported within this paper. URL:
\url{http://www.tacc.utexas.edu}
\fi

\end{document}